\documentclass[10pt,a4paper]{article}
\providecommand{\reportsubtitle}{}
\usepackage{v3/report-layout}
\usepackage{needspace}
\hypersetup{bookmarksdepth=3}
\newenvironment{benchmarklist}{\begin{itemize}}{\end{itemize}}

\begin{document}
\thispagestyle{reportfirst}
\begingroup
\setlength{\parskip}{0pt}
\linespread{1}\selectfont
{\centering\sffamily\bfseries
\vspace*{6pt}
{\fontsize{17pt}{21pt}\selectfont \reporttitle\\\reportsubtitle\par}}
\vspace{12pt}
{\centering\sffamily\small\hyperref[sec:contributions]{Author Contributions}\par}
\vspace{12pt}
\noindent\begin{minipage}{\linewidth}
\captionsetup{type=figure,font=small,skip=6pt}
\centering
\includegraphics[width=\linewidth]{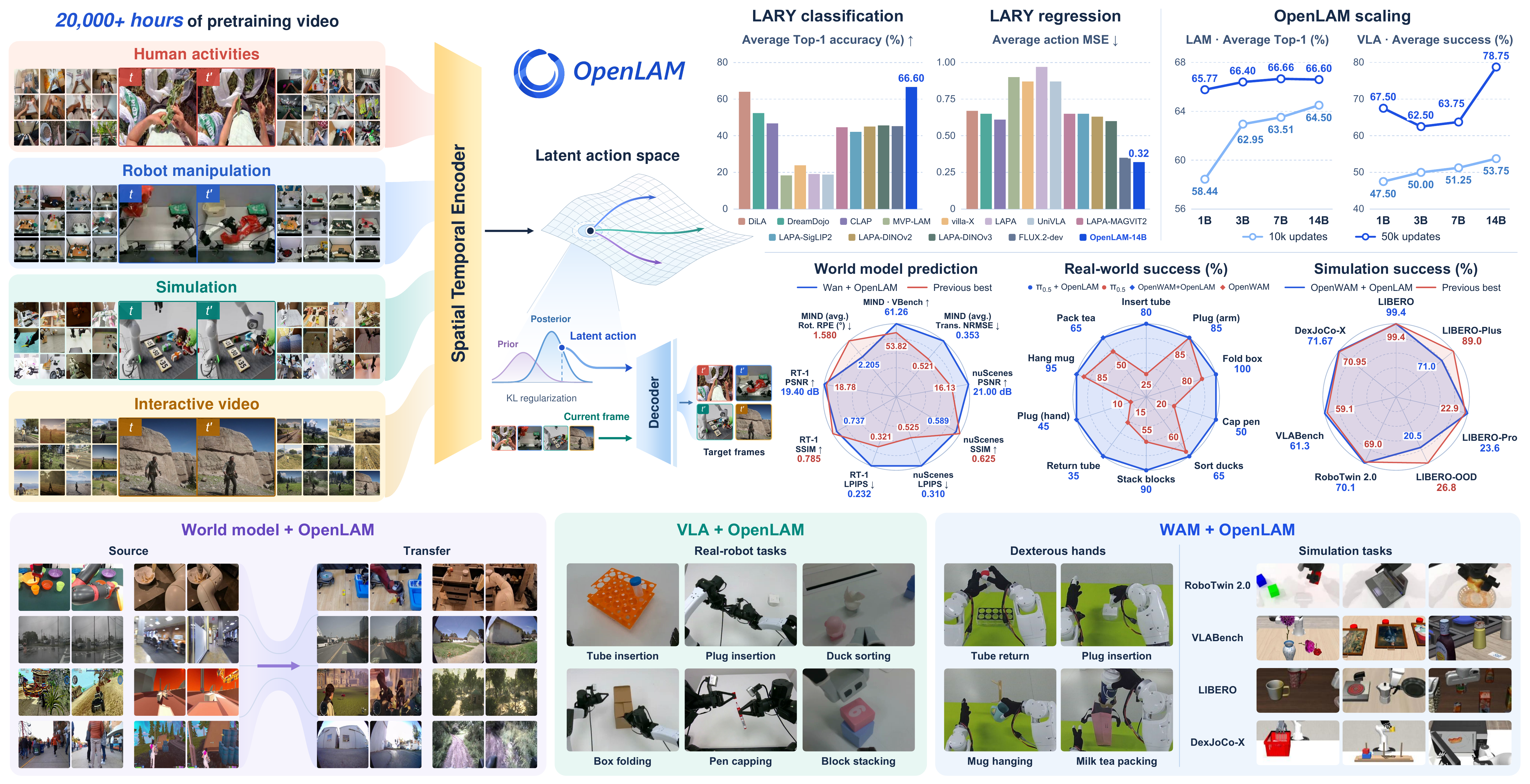}
\caption{\textbf{Overview of OpenLAM.} Latent actions support video prediction and robot control. OpenLAM is pretrained on over 20,000 hours of videos. ``Previous best'' refers to the baselines listed for each task.}
\label{fig:overview}
\end{minipage}\par
\vspace{9pt}
{\centering\bfseries\large Abstract\par}
\vspace{5pt}
\setlength{\parskip}{2pt}
\fontsize{10.5pt}{14pt}\selectfont

Latent action models (LAMs) infer actions from the visual changes between video frames, which offers a way to make use of unlabeled video for robot learning. To realize this potential, however, we need a representation that can be shared across embodiments and reused by different downstream models. To this end, we introduce \lam{}, a family of foundation models that learn a unified latent action space from video. We pretrain \lam{} on approximately 21,968~hours of egocentric human video, robot demonstrations, and simulated interactions, without using any action labels. Given two frames, a shared encoder infers a continuous latent action, which a decoder then uses to reconstruct the second frame from the first. To study the effect of scaling, we train four models of different sizes on the same sequence of frame pairs while keeping the latent dimension fixed. Early in pretraining, every increase in model size leads to better action regression and classification. Later, the gaps narrow and different sizes lead on each metric, while the largest model yields the highest mean success rate in real-world control. Finally, we use the same frozen encoder to annotate videos offline. Its latent actions allow a world model (WM) to reproduce demonstrated motion in new scenes, and training with them also improves command-conditioned video prediction. In closed-loop control, policies learn to predict latent actions together with embodiment-specific commands. With this additional supervision, a world action model (WAM) achieves a higher average success rate in simulation, especially on unseen goals, while a vision-language-action (VLA) policy performs better on physical robots under both standard and out-of-distribution conditions. We also observe encouraging initial results in dexterous manipulation. Overall, \lam{} offers a shared source of motion supervision for both world modeling and robot control.

\par
\vspace{6pt}
{\small\noindent\textbf{Project page}\quad
\href{https://primotion-ai.github.io/OpenLAM/}{https://primotion-ai.github.io/OpenLAM/}\par}
{\small\noindent\textbf{Code}\quad
\href{https://github.com/primotion-ai/OpenLAM}{https://github.com/primotion-ai/OpenLAM}\par}
\endgroup

\clearpage
\begingroup
\fontsize{10pt}{13pt}\selectfont
\setlength{\parskip}{0pt}
\setcounter{tocdepth}{2}
\tableofcontents
\endgroup
\setcounter{tocdepth}{2}

\clearpage
\section{Introduction}
\label{sec:introduction}

Latent action models (LAMs) infer actions from the changes between video frames, so that robots can learn from videos without action labels~\citep{lapa,adaworld,bu2025univla,alam,li2026rotvla,tang2026dlam}. In contrast, current vision-language-action (VLA) models~\citep{openvla,pi05,team2026xiaomi,qwenrobotmanip} and world action models (WAMs)~\citep{ye2026world,yuan2026fast,chen2026abot} usually rely on videos that are synchronized with robot commands. Collecting such data is costly, since it often requires people to teleoperate a robot and reset the workspace between trials. The collected labels are also hard to share across embodiments. Even for the same task, one dataset may record target joint positions, while another records changes in end-effector pose.

Although robot commands differ from one platform to another, the effects of actions can often be seen in both human and robot videos. For example, a person may lift a cup by its handle while a robot grasps it from the sides, yet the cup can move along a similar path. Everyday human videos contain many such interactions with diverse objects and environments~\citep{zheng2026egoscale,nvidia2026human1m}. If actions are described by their effects, we can therefore learn from human and robot videos together, without first translating human motion into robot commands.

However, not every change in a video is caused by an action. LAMs are typically trained to reconstruct a later frame from an earlier one and an inferred latent action. This objective needs no action labels, but it may also encourage the model to encode changes that are unrelated to the task~\citep{zhang2026latent}. A slight camera movement, for instance, can shift the whole image, whereas a cup slipping in the gripper may change only a small region. For manipulation, what matters is how objects move during the interaction. A latent action that captures such motion can guide a world model in video generation~\citep{genie,onela}, and can also help a policy predict the effects of its commands~\citep{wla3}. This leads us to two questions: \emph{1.How well can robot commands be recovered from latent actions at different model sizes and stages of pretraining?} \emph{2.Can a single latent action space learned from video support both world modeling and robot control across embodiments?}

To answer these questions, we introduce \lam{}, a family of foundation models that learn a unified latent action space from about 21,968~hours of egocentric human video, robot demonstrations and simulated interactions. We pretrain \lam{} on 72 million frame pairs without action labels. For each pair, a shared encoder infers a continuous latent action, and a decoder uses it to reconstruct the second frame from the first. After pretraining, we freeze the encoder and use it to label videos from different sources in the same space. In this way, datasets can share motion supervision without converting their robot commands into a common format.

We first examine how much information about robot commands the latent actions retain by training probes on LARYBench~\citep{lary}, and also evaluate how well they support human and robot action classification. To understand the role of model size, we compare models at the same stages of pretraining, keeping the latent dimension and the sequence of training pairs fixed. Longer pretraining improves real-world task success at every model size, most of all for the largest encoder. We further study how the slot layout and the choice between continuous and vector-quantized latent actions affect performance.

We then apply the same frozen encoder to world modeling and robot control. In world modeling, given an image of a new scene, we use latent actions from a demonstration to guide a world model~\citep{wan22} in reproducing the observed motion, and we also evaluate video prediction conditioned on robot commands or on changes in vehicle pose~\citep{brohan2022rt,caesar2020nuscenes}. In closed-loop control, the latent actions instead serve as prediction targets. We train WAM and VLA policies with flow matching~\citep{flowmatching} to predict motion in the shared space together with commands in each robot's control space, so that neither policy needs the encoder at deployment. We evaluate the WAM in simulation~\citep{libero,liberoplus,robotwin2,vlabench} and the VLA policy on physical robots. Finally, we extend the WAM to dexterous manipulation. Videos of human hands show how fingers move together during a grasp~\citep{zheng2026egoscale}, but robotic hands differ in which joints they can move independently~\citep{jiang2026dexjoco}. We therefore let the policies share the same motion prediction objective, while each learns the controls of its own hand.

In summary, our contributions are as follows.
\begin{itemize}
  \item We introduce \lam{}, a family of latent action foundation models that learn a unified action space from human and robot videos without action labels.
  \item We analyze how action prediction varies with model size, training duration and the design of the latent action.
  \item We use the learned space to guide motion transfer in a world model and to supervise WAM and VLA policies.
  \item We extend latent action supervision to dexterous manipulation and evaluate it on both simulated and physical hands.
\end{itemize}
\section{Data Construction}
\label{sec:data}

\begin{figure}[!ht]
  \centering
  \includegraphics[width=\linewidth]{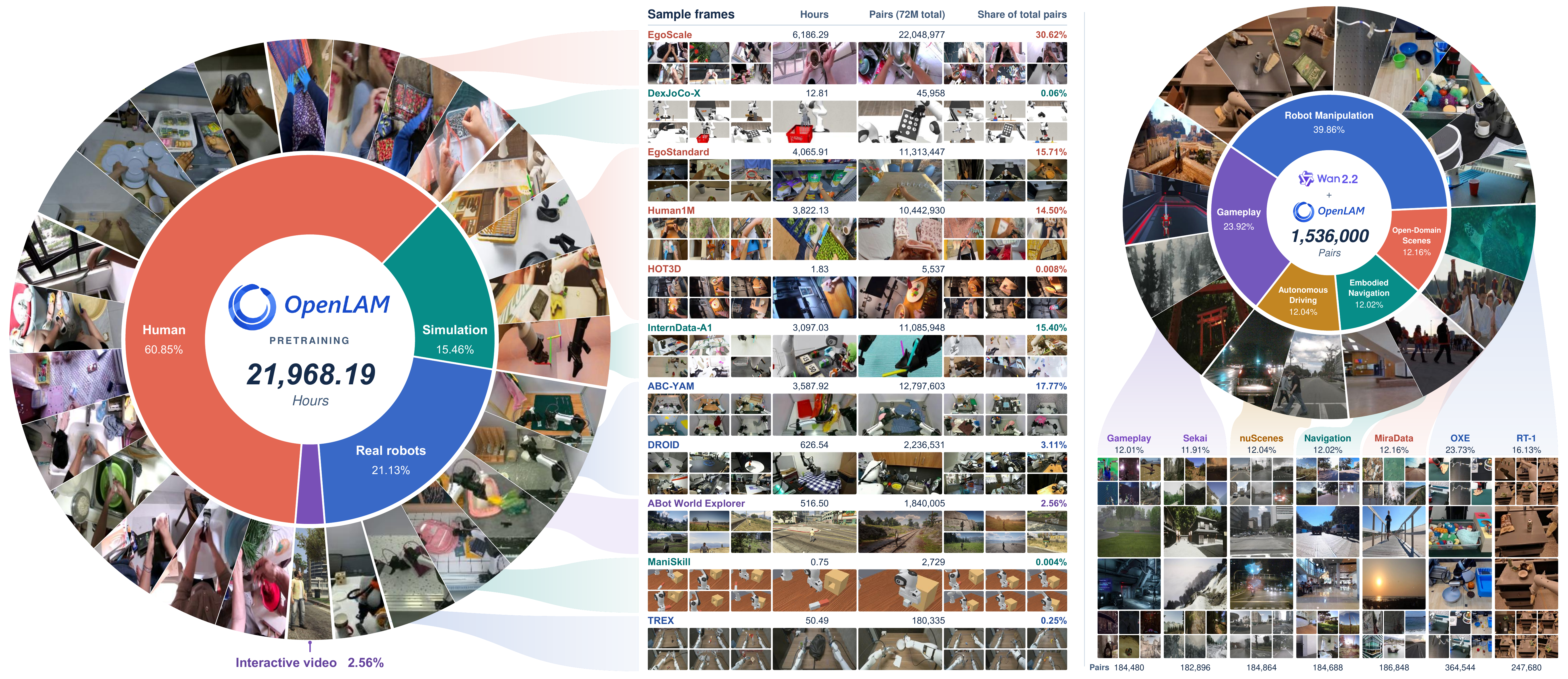}
  \caption{\textbf{Data composition and sample frames.} The rings show the proportion of frame pairs from each domain in OpenLAM pretraining (left) and world model fine-tuning (right). The examples illustrate the range of scenes and interactions in each source.}
  \label{fig:intro-data-composition}
\end{figure}

We pretrain \mbox{OpenLAM} on 72 million pairs of RGB frames, each capturing a single
transition, sampled from 21,968.19 hours of human, robot, and simulated videos.
For world model fine-tuning, we keep the transitions of each clip in temporal
order and condition Wan2.2 on the resulting latent action sequence (Figure~\ref{fig:intro-data-composition}).

\subsection{OpenLAM pretraining data}

Our pretraining corpus brings together 11 datasets, ranging from everyday human activities to real and simulated robot manipulation. These sources naturally differ in camera placement, frame rate, and available annotations (Table~\ref{tab:data-inventory}).
Action labels differ even more: robot commands are platform-specific,
while human videos rarely provide an equivalent signal. We therefore
pretrain on images alone, even when commands are available.

\topic{Constructing a transition.}\enspace
Each transition consists of two frames from the same recording and camera view.
Because frame rates vary, a fixed frame offset would span different durations
across sources. We instead target a time interval of $0.4$\,s, equivalent to
four frames at 10\,Hz or twelve at 30\,Hz, using timestamps when available and
the documented frame rate otherwise. The two frames then undergo the same RGB
conversion and resizing. To avoid duplicates, we map overlapping clips back to
the original timeline and deduplicate pairs by recording, camera, and frame indices.
Synchronized views of a transition count as separate pairs, but the duration of
each recording is counted only once, regardless of the number of cameras.

\topic{Human video (60.85\%).}\enspace
Most of the human video comes from EgoScale~\citep{zheng2026egoscale} and
EgoStandard~\citep{lightwheel2026egosuite}, which capture everyday tasks from a
first-person view. Human1M~\citep{nvidia2026human1m} complements them with manual
assembly, while HOT3D~\citep{banerjee2025hot3d} adds multi-camera recordings of
hand--object interactions.

\topic{Real robots (21.13\%).}\enspace
Real-robot pairs come mainly from the YAM subset of
ABC-130K~\citep{allshire2026scalable}, which includes bimanual tasks such as
loading a dish rack. DROID~\citep{khazatsky2024droid} adds scenes from homes and
workplaces, while TREX~\citep{niu2026t}
contributes examples of dexterous grasping.

\topic{Simulation (15.46\%).}\enspace
InternData-A1~\citep{tian2026interndata} supplies the bulk of the simulated data,
with 11.09 million pairs. We complement it with six tasks from
DexJoCo-X~\citep{jiang2026dexjoco}, including lifting a bucket, as well as side peg insertion from
ManiSkill~\citep{tao2025demonstrating}.

\topic{Interactive video (2.56\%).}
We sample 1,840,005 frame pairs from
ABot World Explorer\citep{jiang2026abot}.
As with the other sources, we use RGB frames alone
during pretraining.
\begin{table}[!htbp]
\centering
\small
\setlength{\tabcolsep}{2pt}
\renewcommand{\arraystretch}{1.11}
\caption{\textbf{OpenLAM pretraining data.} Share is the percentage of the 72 million frame pairs drawn from each source over 50,000 updates. We sum the durations of sampled trajectories before rounding to two decimal places.}
\label{tab:data-inventory}
\begin{tabular*}{\linewidth}{@{\extracolsep{\fill}}llrrr@{}}
\toprule
Domain & Source & Hours & Sampled pairs & Share (\%) \\
\midrule
Human video & EgoScale & 6,186.29 & 22,048,977 & 30.62 \\
 & EgoStandard & 4,065.91 & 11,313,447 & 15.71 \\
 & Human1M & 3,822.13 & 10,442,930 & 14.50 \\
 & HOT3D & 1.83 & 5,537 & 0.008 \\
\midrule
Real robots & ABC-YAM & 3,587.92 & 12,797,603 & 17.77 \\
 & DROID & 626.54 & 2,236,531 & 3.11 \\
 & TREX & 50.49 & 180,335 & 0.25 \\
\midrule
Simulation & InternData-A1 & 3,097.03 & 11,085,948 & 15.40 \\
 & DexJoCo-X & 12.81 & 45,958 & 0.06 \\
 & ManiSkill & 0.75 & 2,729 & 0.004 \\
\midrule
Interactive video & ABot World Explorer & 516.50 & 1,840,005 & 2.56 \\
\midrule
\multicolumn{2}{@{}l}{\textbf{All sources}} & \textbf{21,968.19} & \textbf{72,000,000} & \textbf{100.00} \\
\bottomrule
\end{tabular*}
\end{table}

\subsection{World model fine-tuning}

Each training window spans 17 frames. The first frame sets the initial scene, and
the frozen OpenLAM encoder turns each of the 16 transitions between consecutive
frames into a latent action.

\begin{table}[!ht]
  \centering
  \small
  \captionsetup{justification=justified,singlelinecheck=false}
  \setlength{\tabcolsep}{2.2pt}
  \renewcommand{\arraystretch}{1.15}
  \caption{\textbf{Wan2.2 fine-tuning data.}
      \emph{Used} counts the distinct training entries drawn at least once, whereas
  windows and pairs include repeated draws. Shares are the observed fractions of
  sampled pairs from each source.}
  \label{tab:stage-data}
  \begin{tabular*}{\linewidth}{@{\extracolsep{\fill}}llrrrrrr@{}}
    \toprule
    & & \multicolumn{3}{c}{Catalog entries} & \multicolumn{3}{c}{Training samples} \\
    \cmidrule(lr){3-5}\cmidrule(l){6-8}
    Domain & Source & Train & Held out & Used & Windows & Pairs & Share (\%) \\
    \midrule
    Robot manipulation & OXE         &  4,618 &    240 &  4,585 & 22,784 & 364,544 & 23.73 \\
                       & RT-1        & 67,918 & 16,930 & 13,801 & 15,480 & 247,680 & 16.13 \\
    Video games        & Gameplay    &    906 &    218 &    906 & 11,530 & 184,480 & 12.01 \\
                       & Sekai       &  1,920 &    630 &  1,915 & 11,431 & 182,896 & 11.91 \\
    Open-domain scenes & MiraData    & 10,381 &  2,627 &  7,016 & 11,678 & 186,848 & 12.16 \\
    Autonomous driving & nuScenes    &    686 &    164 &    686 & 11,554 & 184,864 & 12.04 \\
    Embodied navigation & Navigation &  2,554 &  1,538 &  2,527 & 11,543 & 184,688 & 12.02 \\
    \midrule
    \multicolumn{2}{@{}l}{\textbf{All sources}} &
    \textbf{88,983} & \textbf{22,347} & \textbf{31,436} &
    \textbf{96,000} & \textbf{1,536,000} & \textbf{100.00} \\
    \bottomrule
  \end{tabular*}
\end{table}

\topic{Window sampling.} We sample training windows from seven source groups spanning five domains,
choosing OXE with a probability of 24\%, RT-1 with 16\%, and each other group
with 12\%. Within a group, eligible training entries are drawn uniformly with
replacement. Over 3,000 updates of 32 windows each, this
yields 96,000 windows containing 1,536,000 adjacent frame pairs. Replaying the
sampling schedule shows that they come from 31,436 of the 88,983 training entries
(Table~\ref{tab:stage-data}).

\topic{Robot manipulation.} Our manipulation data, accounting for 39.86\% of all training windows, combine
RT-1~\citep{brohan2022rt} with the OXE group, which consists of five collections
from Open X-Embodiment~\citep{o2024open}: Berkeley Cable Routing, Jaco Play,
RoboTurk, TOTO, and VIOLA. Although this group has fewer training entries
than RT-1, its higher sampling weight gives it a larger share of the training
windows.

\topic{Motion beyond manipulation.} Beyond manipulation, navigation and driving videos capture how the viewpoint
changes as the camera moves through a scene. For navigation, we combine campus
routes from GO Stanford~\citep{hirose2018gonet}, outdoor exploration from
RECON~\citep{shah2021rapid}, and pedestrian interactions from
SCAND~\citep{karnan2022socially}; for driving, we use front-camera footage from
nuScenes~\citep{caesar2020nuscenes}. From games,
Sekai~\citep{li2026sekai} provides walking and aerial views, and the
\emph{Gameplay} group brings together GamePhysics~\citep{taesiri2022clip} and
Gaming-500-Hours~\citep{markovai2026gaming500}. Finally,
MiraData~\citep{ju2024miradata} contributes open-domain footage of people,
animals, and natural environments.


\section{Learning Latent Actions from Video}
\label{sec:model}

\begin{figure*}[!ht]
  \centering
  \includegraphics[width=\textwidth]{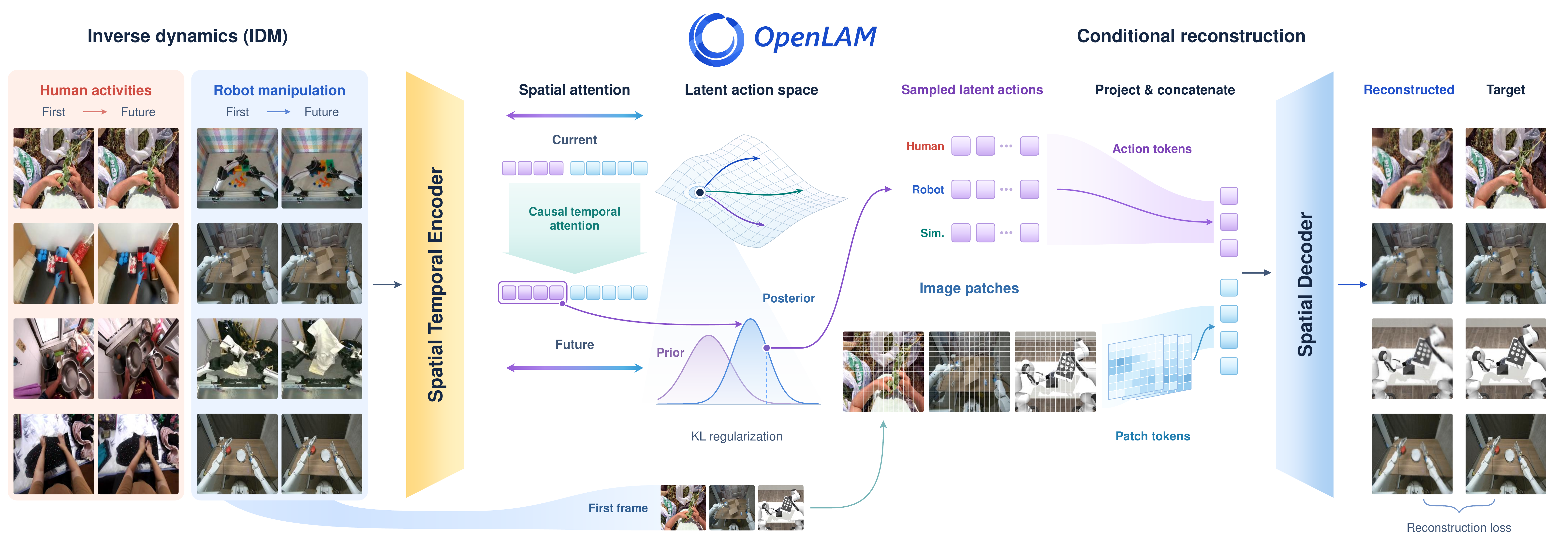}
  \caption{OpenLAM pretraining. The encoder extracts the action tokens of the later frame, and the decoder reconstructs that frame from a sampled latent action and the earlier frame.}
  \label{fig:model-architecture}
\end{figure*}
\begingroup
\setlength{\abovedisplayskip}{8pt plus 2pt minus 2pt}
\setlength{\belowdisplayskip}{8pt plus 2pt minus 2pt}
\setlength{\abovedisplayshortskip}{4pt plus 2pt minus 1pt}
\setlength{\belowdisplayshortskip}{6pt plus 2pt minus 2pt}
\setlength{\jot}{4pt}

To predict a later frame, a model must know how the scene will change. We therefore learn a latent action that captures this change directly from video, without action labels. We train \lam{} as a conditional variational autoencoder~\citep{vae} (Figure~\ref{fig:model-architecture}). Given an earlier frame $x_t$ and a later frame $x_{t+\Delta}$ from the same camera, where $\Delta$ is the time gap between the two frames, the encoder $E_\phi$ infers a distribution over latent actions, and the decoder $D_\theta$ reconstructs the later frame from the earlier frame and a sample from that distribution:
\begin{equation}
  (\mu_\phi,\ell_\phi)=E_\phi(x_t,x_{t+\Delta}),
  \qquad
  z\sim q_\phi(\,\cdot\mid x_t,x_{t+\Delta}),
  \qquad
  \hat{x}_{t+\Delta}=D_\theta(x_t,z).
  \label{eq:lam-pair-model}
\end{equation}
Here $\mu_\phi$ and $\ell_\phi$ are the mean and log variance of the posterior, $q_\phi$ is the resulting posterior distribution over the latent action $z$, and $\hat{x}_{t+\Delta}$ is the reconstructed later frame.

\subsection{Latent Action Model architecture}
\label{sec:lam-architecture}

The encoder turns the frame pair into a short sequence of continuous latent actions. Each frame is cut into patches and embedded to a common width, and a set of $K$ learnable action tokens is prepended to each frame, where $K$ is the number of latent slots. A spatiotemporal Transformer then processes both frames jointly. Spatial attention operates within each frame, while causal temporal attention lets the later frame read the earlier one but not the reverse. As a result, the action tokens of the later frame summarize both observations and can compare where the cup was with where it is now. We read out these tokens and map each to a slot of the latent action $z=(z_1,\ldots,z_K)$, where each slot $z_k$ is a $d$-dimensional vector. Two shared linear heads give the posterior mean and log variance of each slot, and a sample is drawn with the reparameterization trick:
\begin{equation}
  z=\mu_\phi+\sigma_\phi\odot\varepsilon,
  \qquad
  \sigma_\phi=\exp\!\big(\tfrac{1}{2}\,\ell_\phi\big),
  \qquad
  \varepsilon\sim\mathcal N(0,I).
  \label{eq:reparameterization}
\end{equation}
Where $\sigma_\phi$ is the standard deviation of the posterior, $\varepsilon$ is standard Gaussian noise, and $\mathcal N(0,I)$ is the standard normal distribution. Sampling this way lets reconstruction gradients reach the encoder. No slot is assigned to a particular joint or object; all slots are learned jointly.

The decoder reconstructs the later frame from the sampled latent action and the patches of the earlier frame. Both inputs are projected to a common width and processed together by a spatial Transformer, so every patch can draw on the motion in $z$ and on the appearance in $x_t$. We keep the patch outputs and map them back to pixels, which gives
\begin{equation}
  \hat{x}_{t+\Delta}=D_\theta(x_t,z)=\mathcal P^{-1}\!\Big(g_D\big(f_D\big(f_{\mathit{concat}}(W_z z,\,W_x u_t)
\big)^{\mathrm{img}}\big)\Big).
  \label{eq:reconstruction}
\end{equation}
Where $u_t$ collects the patches of $x_t$, and $W_z$ and $W_x$ are projections that map the slots and the earlier-frame patches to a common width. Where $f_{\mathit{concat}}$ concatenates its arguments along the token dimension. $f_D$ is the decoder Transformer, and $g_D$ is the image head. The superscript $\mathrm{img}$ selects the visual outputs, and $\mathcal P^{-1}$ reassembles the patches into a frame.

\subsection{Latent Action Training}
\label{sec:lam-objective}

We train the encoder and decoder jointly from scratch on frame pairs. The objective uses no action labels, so the same loss applies to human videos, robot demonstrations, and simulation, even when commands are recorded. We sample frame pairs at a fixed target interval of $\Delta=0.4$\,s across datasets. Appendix~\ref{app:temporal-sampling} examines how frame spacing affects motion magnitude and temporal correspondence.

The training loss has two terms. The first is reconstruction error, the mean squared error between the predicted and true later frames over a batch of $B$ pairs. Here $b\in\{1,\ldots,B\}$ indexes the pairs in the batch, and $H\times W$ is the height and width of a frame:
\begin{equation}
  \mathcal L_{\mathrm{RGB}}
    =\frac{1}{B}\sum_{b=1}^{B}\frac{1}{3HW}
      \big\|\hat{x}^{(b)}_{t+\Delta}-x^{(b)}_{t+\Delta}\big\|_2^2 .
  \label{eq:lam-rgb-loss}
\end{equation}
The second term is a KL penalty that pulls each slot's posterior toward a standard normal prior $\mathcal N(0,I)$. Without it, the encoder would pass on any detail that helps reconstruction, including details unrelated to motion. For slot $k\in\{1,\ldots,K\}$ of pair $b$,
\begin{equation}
  \mathcal K^{(b)}_{k}
    =\frac{1}{2}\Big(\big\|\mu^{(b)}_{k}\big\|_2^2
      +\sum_{r=1}^{d}\big(\exp(\ell^{(b)}_{kr})-\ell^{(b)}_{kr}-1\big)\Big),
  \label{eq:lam-slot-kl}
\end{equation}
where $\mu^{(b)}_{k}\in\mathbb{R}^{d}$ is the posterior mean vector of slot $k$, $\ell^{(b)}_{kr}$ is the log variance of its $r$-th coordinate, and $r\in\{1,\ldots,d\}$ indexes these coordinates. The total objective is
\begin{equation}
  \mathcal L_{\mathrm{LAM}}
    =\mathcal L_{\mathrm{RGB}}+\beta\,\frac{1}{BK}\sum_{b=1}^{B}\sum_{k=1}^{K}\mathcal K^{(b)}_{k},
  \qquad \beta=2\times10^{-4},
  \label{eq:lam-pretraining-loss}
\end{equation}
where $\beta$ is the weight of the KL term.

We train models at several sizes, from 1B to 14B parameters. They differ in capacity but share the same latent format of $K=7$ slots of width $d=1{,}024$, so the downstream interface is identical across sizes. Models are compared at matched optimizer updates, and the full configurations and optimizer settings are given in Appendix~\ref{app:hyperparameters}. Reconstruction error alone does not show whether the latent actions carry control information, so we also train action probes on the frozen encoders (Section~\ref{scale-section}).

Once training is complete, we freeze the encoder and discard the decoder. For downstream use, the posterior mean replaces the sample, so every transition receives a fixed label. For view $v$, the label of the transition from $t$ to $t+\Delta$ is
\begin{equation}
  Z^{(v)}_{t}=\mu_\phi\big(x^{(v)}_{t},\,x^{(v)}_{t+\Delta}\big),
  \label{eq:label-tensor}
\end{equation}
where $Z^{(v)}_t$ is kept distinct from the sampled latent $z$. We compute these labels offline. Robot control and command-conditioned video prediction need neither future target frames nor the \lam{} encoder. For motion transfer, the encoder extracts actions from a reference video.
\par
\endgroup

\section{Latent Actions for World Modeling and Robot Control}
\label{sec:adaptation}
We introduce a unified approach to adapting OpenLAM
for world modeling and robot control.
As illustrated in Figures~\ref{fig:wan-conditioning}--\ref{fig:dex-interfaces}, the same frozen OpenLAM
encoder provides a shared motion representation across
different model architectures and robot embodiments.
In world models, latent actions serve as conditioning
signals for video generation, while in robot policies,
they provide additional supervision through joint
prediction with robot actions.
We first describe the adaptation of OpenLAM to world
models (Sec.~\ref{subsec:world-model-transfer}), followed by world action models
(Sec.~\ref{sec:adapt-openwam}) and vision-language-action models (Sec.~\ref{sec:adapt-pi05}).
Finally, we extend this approach to dexterous manipulation
across different hand morphologies (Sec.~\ref{sec:adapt-dexterous}).
\subsection{World Model Adaptation}
\label{subsec:world-model-transfer}

\begin{figure}[!t]
  \centering
  \includegraphics[width=\linewidth]{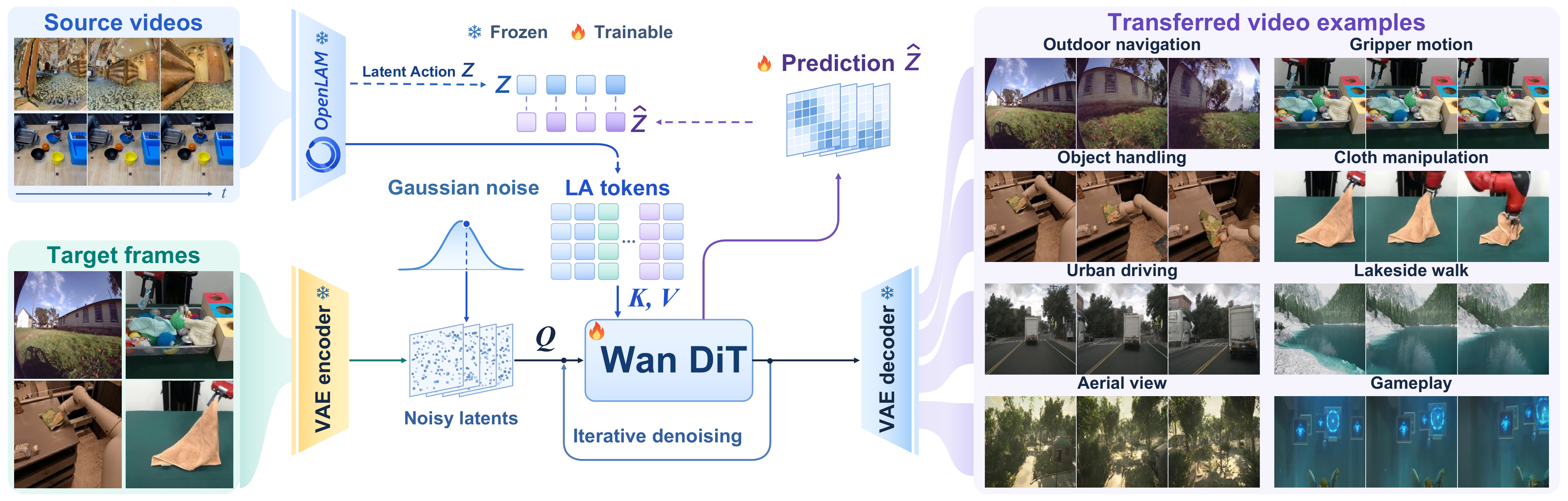}
  \caption{Latent action transfer from OpenLAM to the Wan world model.
  A frozen OpenLAM encoder extracts latent actions from a source video, and the frozen Wan VAE encodes the first frame of the target. The trainable Wan DiT then generates video conditioned on these actions through cross-attention. During training, an auxiliary motion head also predicts the original latent actions from DiT features. The examples on the right show action transfer across robotic manipulation, driving, real-world navigation, and gameplay.}
  \label{fig:wan-conditioning}
\end{figure}

Given a source clip and a target image, the goal is to reproduce the motion of the source clip in the target scene. The latent action is well suited to this task, since it describes how a scene changes and can be kept separate from how the scene looks. We therefore extract latent actions from the source clip and use them to condition a video model that starts from the target image. During training, action labels and video latents come from the same clip. At inference, the source and the target may differ in appearance, viewpoint, or embodiment (Figure~\ref{fig:wan-conditioning}).

\topic{Aligning actions with video latents.}
We build on Wan2.2-TI2V-5B~\citep{wan22} and first describe the source motion with the encoder of Section~\ref{sec:model}. For two consecutive frames $x^{(v)}_t$ and $x^{(v)}_{t+1}$ from view $v$, the frozen OpenLAM-14B teacher gives the label
\begin{equation}
  Z^{(v)}_t=\mu_\phi\big(x^{(v)}_t,\,x^{(v)}_{t+1}\big)\in\mathbb{R}^{K\times d}.
  \label{eq:wm-source-actions}
\end{equation}
Where $t$ indexes the transition, $\mu_\phi$ is the posterior mean, $K=7$ is the number of latent slots, and $d=1{,}024$ is the width of each slot. Each clip comes from a single view, so we omit the superscript $v$ in the rest of this subsection.

These labels are defined per transition, whereas the Wan video autoencoder compresses four consecutive transitions into one latent position in time. To bring the two onto the same time scale, we concatenate the labels of each slot $k$ within each temporal group $j$:
\begin{equation}
  R_{j,k}=f_{\mathit{concat}}\big(Z_{4j,k},\,Z_{4j+1,k},\,Z_{4j+2,k},\,Z_{4j+3,k}\big).
  \label{eq:wm-packed-actions}
\end{equation}
Here, $f_{\mathit{concat}}$ concatenates the four vectors along the feature dimension, yielding $R_{j,k}\in\mathbb{R}^{4d}$. $R_{j,k}$ collects the motion of slot $k$ within group $j$. Each grouped vector is then turned into a context token:
\begin{equation}
  c_{j,k}=\pi\big(R_{j,k}\big)+s_k+e_j.
  \label{eq:wm-action-projection}
\end{equation}
Where $\pi$ is a layer-normalized linear projection shared across slots and groups, and the slot embedding $s_k$ and temporal embedding $e_j$ tell the model which slot and time each token describes.

To deliver these tokens to the video model, we arrange them by group and then by slot into one conditioning sequence:
\begin{equation}
  \big[C(Z)\big]_{7j+k,:}=c_{j,k}^{\top},
  \qquad
  C(Z)\in\mathbb{R}^{28\times4096}.
  \label{eq:wm-action-context}
\end{equation}
Where $C(Z)$ is the conditioning sequence built from the labels $Z$, $j\in\{0,\ldots,3\}$, and $k\in\{1,\ldots,7\}$, since a 17-frame clip contains 16 transitions. This sequence takes the place of the text embeddings in the cross-attention of Wan, with video features as queries and action tokens as keys and values.

The same pathway can also carry recorded controls. A dataset-specific encoder maps them to the shape of $Z$, so that they can replace the latent actions without changing the video model. During training, we select this branch with probability $0.2$, and independently drop the selected condition with probability $0.1$, which makes classifier-free guidance possible at inference.

\topic{Learning the motion.}
With the conditioning in place, we train the model to generate the future of the clip with flow matching~\citep{flowmatching}. The first frame is given, so noise is added only to the latents that follow it:
\begin{equation}
  y_\tau=\big(y_0,\,(1-\tau)\,y_f+\tau\,\varepsilon\big).
  \label{eq:wm-noising}
\end{equation}
Where $y_0$ is the clean first video latent, $y_f$ denotes the future video latents, $\tau\sim\mathcal U(0,1)$ is the flow time, and $\varepsilon\sim\mathcal N(0,I)$ is Gaussian noise. The video model then predicts the velocity that separates the noise from the clean future, and we penalize its error at the future positions:
\begin{align}
  \hat F_f
  &=F_\omega\big(y_\tau,\,\tau,\,C(Z)\big)_f,
  \label{eq:wm-velocity}\\
  \mathcal L_y
  &=\mathbb{E}\!\left[\frac{1}{N_f}\big\|\hat F_f-(\varepsilon-y_f)\big\|_2^2\right].
  \label{eq:wm-flow}
\end{align}
Where $F_\omega$ is the Wan DiT with parameters $\omega$, $\hat F_f$ is the predicted velocity, the subscript $f$ selects the future positions, $N_f$ is the number of elements in $y_f$, and $\mathbb E$ is the expectation over clips, flow times, and noise.

A low video error does not by itself ensure that the features capture the motion. We therefore add an auxiliary motion head that predicts the teacher labels from the final DiT features, recovering the four transitions between each pair of adjacent latent positions. The target remains the teacher label even when the conditioning is masked or replaced by recorded controls, and the head is supervised in both magnitude and direction:
\begin{equation}
  \mathcal L_m=\mathbb{E}\!\left[\frac{1}{N_z}\sum_{i=1}^{N_z}\kappa_\delta\big(\hat Z_i-Z_i\big)+\gamma\,(1-\bar\rho)\right].
  \label{eq:wm-motion}
\end{equation}
Where $Z_i$ and $\hat Z_i$ are the $i$-th elements of the teacher and predicted labels, $N_z$ is the number of elements, $\kappa_\delta$ is the smooth L1 loss with threshold $\delta=1$, $\bar\rho$ is the mean cosine similarity between predicted and teacher action vectors, and $\gamma=0.1$ weights this term. We introduce latent action (LA) supervision into the original
world model (WM) training objective by augmenting the video
loss with a motion loss. The augmented training objective is
given by
\begin{equation}
  \mathcal{L}_{\mathrm{WM\text{-}LA}}
  = \mathcal{L}_y + \lambda\,\mathcal{L}_m,
  \label{eq:wm-training}
\end{equation}
Where $\lambda=0.05$ is the weight of the motion loss. During fine-tuning, the DiT, the action projection and embeddings, the command encoders, and the motion head are updated together, while the OpenLAM teacher and the Wan video autoencoder stay frozen.

\topic{Cross-scene inference.}
Once trained, the model transfers motion by pairing the first frame of a target scene with the latent actions of a source clip. Because the appearance of the target can easily dominate generation, we strengthen the influence of the actions with classifier-free guidance:
\begin{equation}
  \tilde F=F_0+w\,(F_Z-F_0).
  \label{eq:wm-cfg}
\end{equation}
Where $F_Z$ and $F_0$ are the velocities predicted with the source actions and with zero actions for the same noisy latent and flow time, $\tilde F$ is the guided velocity, and $w=3.0$ is the guidance scale. Using $\tilde F$, we denoise the future latents from Gaussian noise over 50 Euler steps while keeping the first latent fixed. The model never observes future target frames, and the motion head is not used at this stage.

\subsection{World Action Model Adaptation}
\label{sec:adapt-openwam}

World modeling uses latent actions as a condition. In closed-loop control, the future motion is unknown, so the policy has to predict it. We therefore extend OpenWAM~\citep{openwam}, which has a video stream and a robot action stream, with a latent action stream. This stream predicts one latent action per view at every action step and thereby gives the action stream motion cues between sampled video frames.

\begin{figure}[!t]
  \centering
  \graphicspath{{figures/}{../figures/}{../../figures/}}
  \includegraphics[width=\linewidth]{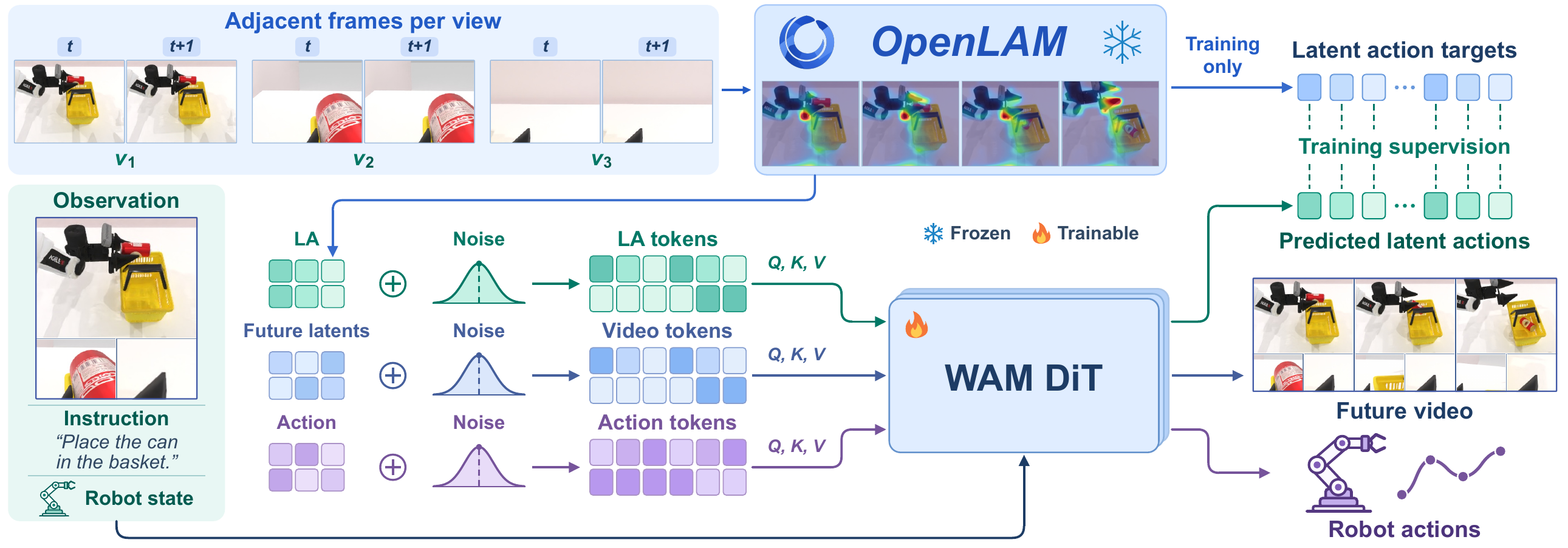}
  \caption{Adapting OpenWAM with \lam{}.
  The latent action stream (green) attends to video tokens (blue) and provides motion cues to the action stream (purple). While OpenWAM processes tiled multi-view frames, \lam{} extracts latent actions from each view independently.}
  \label{fig:openwam-ref}
\end{figure}

\topic{Latent action targets.}
The targets of the new stream come from the frozen encoder of the pretrained \lam{}, and both OpenWAM and \piFive{} compute them offline. For each view $v$ and action step $t$, we encode two consecutive frames and flatten the posterior means of the $K$ latent slots into one label:
\begin{equation}
  Z^{(v)}_t=\mu_\phi\big(x^{(v)}_t,\,x^{(v)}_{t+1}\big)\in\mathbb{R}^{Kd}.
  \label{eq:policy-la-target}
\end{equation}
Where $x^{(v)}_t$ is the frame of view $v$ at step $t$, $\mu_\phi$ is the posterior mean of the encoder, and $d$ is the slot width. Each label corresponds to one latent action token. With $T$ action steps and $V$ views, we arrange the $TV$ tokens first by step and then by view. In Figures~\ref{fig:openwam-ref} and~\ref{fig:pi05-ref}, $v_i$ denotes the $i$-th view, and the two triplets in each latent action row correspond to steps $t$ and $t+h$, each with one token per view in the order $v_1$, $v_2$, $v_3$.

In the three-view OpenWAM setup, synchronized views are tiled into a single video frame, whereas labels are computed for each view separately before temporal subsampling. For a horizon of 32 action steps, the video encoder therefore receives nine frames at steps $0,4,\ldots,32$, while the latent action stream receives $32\times3=96$ tokens. Tokens that describe the same transition share a temporal index for rotary position embeddings (RoPE).

\topic{Architecture and attention.}
The views share a latent action branch with view-specific input and output projections (Figure~\ref{fig:openwam-ref}). The video ($y$), latent action ($z$), and robot action ($a$) streams each project their tokens to queries, keys, and values of a common width. We concatenate each set of projections along the token dimension: \begin{equation} U=\operatorname{Concat}_{\mathrm{seq}}\big(U^{y},\,U^{z},\,U^{a}\big), \qquad U\in\{Q,K,V\}. \label{eq:wam-sequence} \end{equation} We split the output of joint masked self-attention by stream. Each stream then applies its own cross-attention to the language tokens and the robot state token.

The attention mask decides how information flows between the streams. The original OpenWAM allows future video tokens and action tokens to attend to each other. We instead restrict video tokens to the video stream. Latent action tokens attend to video tokens and to all valid latent action tokens across steps and views, whereas action tokens attend to all three streams. This design prevents the latent action stream from reading noisy actions, either directly or through video tokens across layers.

\topic{Training and inference.}
All three streams are trained with flow matching. For video, the first latent $y_0$ stays clean, and the video loss $\mathcal L_y$ is computed only on the future latents $y_f$. For latent actions, the labels of different views can differ in scale, so we first standardize them with per-view training statistics and then add noise:
\begin{equation}
  \bar Z^{(v)}_t=\frac{Z^{(v)}_t-M_v}{S_v},
  \qquad
  \bar Z^{(v)}_{t,\tau}=(1-\tau)\,\bar Z^{(v)}_t+\tau\,\varepsilon^{(v)}_t.
  \label{eq:wam-flow}
\end{equation}
Where $M_v$ and $S_v$ are the mean and standard deviation of the labels of view $v$, $\bar Z^{(v)}_t$ is the standardized label, $\bar Z^{(v)}_{t,\tau}$ is its noisy version at flow time $\tau\in[0,1]$, and $\varepsilon^{(v)}_t$ is standard Gaussian noise. The input projection of view $v$ maps the noisy label to a token, and the output projection predicts the velocity $\varepsilon^{(v)}_t-\bar Z^{(v)}_t$. The flow time and noise of this stream are sampled independently of those of the video and action streams.

We introduce latent action (LA) supervision into the original
world action model (WAM) training objective by augmenting
the video and action losses with a latent action loss,
averaged over the valid transition--view pairs within each
sample. The augmented training objective is given by
\begin{equation}
  \mathcal{L}_{\mathrm{WAM\text{-}LA}}
  = \mathcal{L}_y + \mathcal{L}_a
  + \frac{\lambda}{\max(1, |\Omega|)}
  \sum_{(t,v)\in\Omega} \mathcal{E}_{t,v},
  \label{eq:openwam-la-objective}
\end{equation}
Where $\mathcal L_a$ is the robot action loss, $\mathcal L_y$ is the video loss, $\Omega$ is the set of valid transition--view pairs, $\mathcal E_{t,v}$ is the timestep-weighted mean squared error of the predicted velocity, and $\lambda$ weights the latent action loss. Unless otherwise specified, we set $\lambda=0.1$.

At inference, we initialize the latent action tokens with independent Gaussian noise and synchronize their denoising schedule with that of the action stream. The policy then jointly denoises future video latents, latent actions, and robot actions, without access to future observations or the \lam{} teacher. Only the predicted robot actions are executed.
\subsection{Vision Language Action Adaptation}
\label{sec:adapt-pi05}

\begin{figure}[!t]
  \centering
  \graphicspath{{figures/}{../figures/}{../../figures/}}
  \includegraphics[width=\linewidth]{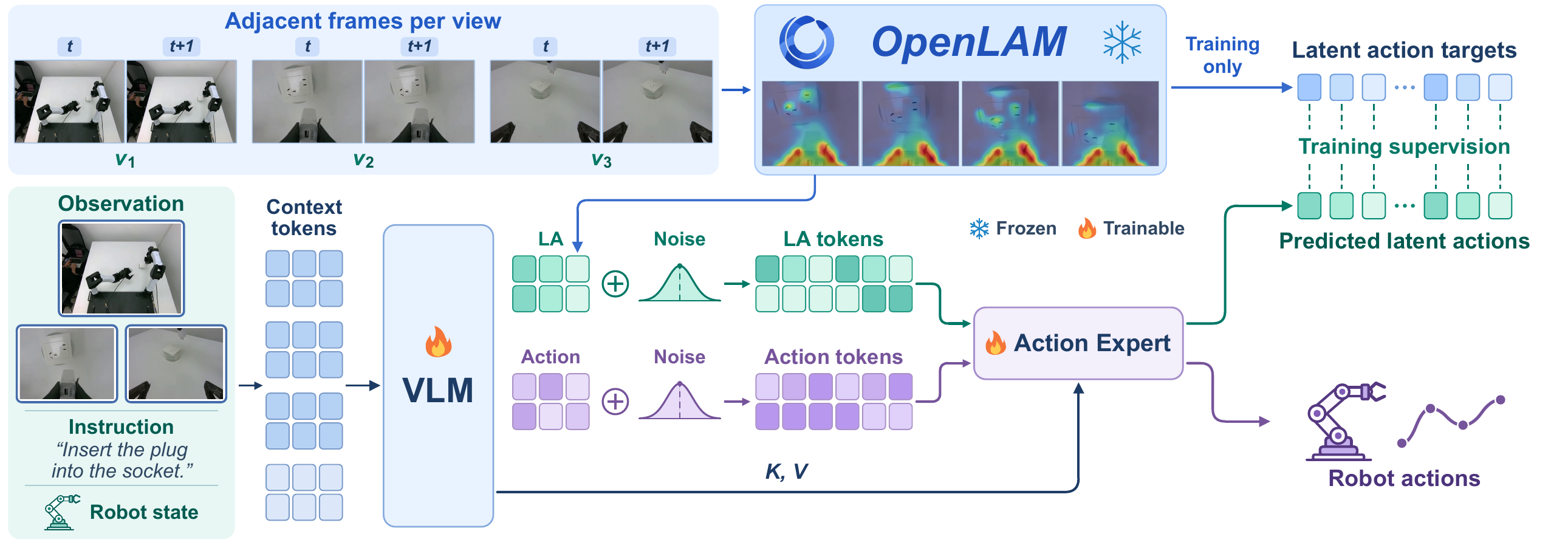}
  \caption{Adapting \piFive{} with \lam{}.
  Latent action tokens (green) and action tokens (purple) share the action expert and both attend to the context prefix (blue). During training, the frozen \lam{} encoder provides view-specific supervision.}
  \label{fig:pi05-ref}
\end{figure}

A vision-language-action policy has no video stream, but the same labels can still tell it how its commands change the scene. For \piFive{}~\citep{pi05}, we therefore place the latent action tokens directly in the existing action expert and add view-specific input and output projections. Latent action and robot action tokens share the expert's attention projections and feed-forward layers.

\topic{Architecture and attention.}
The action expert takes the two groups of tokens as one sequence:
\begin{equation}
  X=f_{\mathit{concat}}\big(X^{z},\,X^{a}\big).
  \label{eq:vla-sequence}
\end{equation}
Where $X^{z}$ contains the $TV$ latent action tokens and $X^{a}$ contains the $T$ robot action tokens, with $T$ action steps and $V$ views. As shown in Figure~\ref{fig:pi05-ref}, the vision-language model encodes the images of each view separately. The resulting visual tokens, together with the instruction and the discretized robot state, form a context prefix that both groups attend to, while the prefix attends only to itself. Between the two groups, action tokens attend to all valid latent action tokens across steps and views, whereas latent action tokens cannot attend to action tokens. Attention within each group is bidirectional.

\topic{Training and inference.}
The expert is narrower than the label, so we first map each cached label $Z^{(v)}_t$ of Eq.~\eqref{eq:policy-la-target} to a more compact target:
\begin{equation}
  \tilde Z^{(v)}_t=G_v\big(Z^{(v)}_t\big)\in\mathbb{R}^{2048}.
  \label{eq:vla-target}
\end{equation}
Where $G_v$ is the target projection of view $v$, trained jointly with the policy. By default, each view has its own target projection. Even when this projection is shared across views, the input and output projections of the latent action tokens remain view-specific.

The targets are then learned with the same flow matching as in Section~\ref{sec:adapt-openwam}. The input projection of view $v$ receives $(1-\tau)\,\tilde Z^{(v)}_t+\tau\,\varepsilon^{(v)}_t$, and the corresponding output projection predicts the velocity $\varepsilon^{(v)}_t-\tilde Z^{(v)}_t$. For each sample, all latent action and action tokens share the flow time $\tau$ but receive independent Gaussian noise. The loss of each view averages the squared velocity error over the feature dimensions and all $T$ steps, with the error set to zero at invalid steps. We train the vision--language--action (VLA) model by augmenting the original action objective with latent action (LA) supervision across all $V$ views. The resulting training objective is
\begin{equation}
  \mathcal{L}_{\mathrm{VLA\text{-}LA}} = \mathcal{L}_a
  + \lambda \sum_{v=1}^{V} \mathcal{L}_z^{(v)},
  \label{eq:pi05-la-objective}
\end{equation}
Where $\mathcal L_a$ is the robot action velocity loss, $\mathcal L^{(v)}_z$ is the latent action loss of view $v$, and $\lambda$ weights the latent action losses. Unless otherwise specified, we set $\lambda=0.1$.

At inference, we initialize latent actions and robot actions with independent Gaussian noise and jointly denoise them under a shared schedule, with each action update conditioned on the current latent action tokens. The policy outputs only robot actions and requires neither future frames, the \lam{} encoder, nor the target projections $G_v$.

\FloatBarrier
\subsection{Dexterous Hand Adaptation}
\label{sec:adapt-dexterous}

Dexterous hands differ from grippers, and from one another, in how many joints they can drive, yet the visual effect of their motion can be described in the same latent space. 
We therefore build on the OpenWAM adaptation described in Section~\ref{sec:adapt-openwam}.
We retain the modality-causal attention mask and the same training objective $\mathcal{L}_{\text{WAM-LA}}$ defined in Eq.~\eqref{eq:openwam-la-objective}, while adapting the state and action interfaces to accommodate different hand morphologies. In our main simulation and real-world experiments, the latent action branch has a width of 4{,}096, and the latent action loss weight is $\lambda=0.1$.

\begingroup
\setlength{\intextsep}{7pt}
\begin{figure}[!t]
    \centering
    \includegraphics[width=\linewidth]{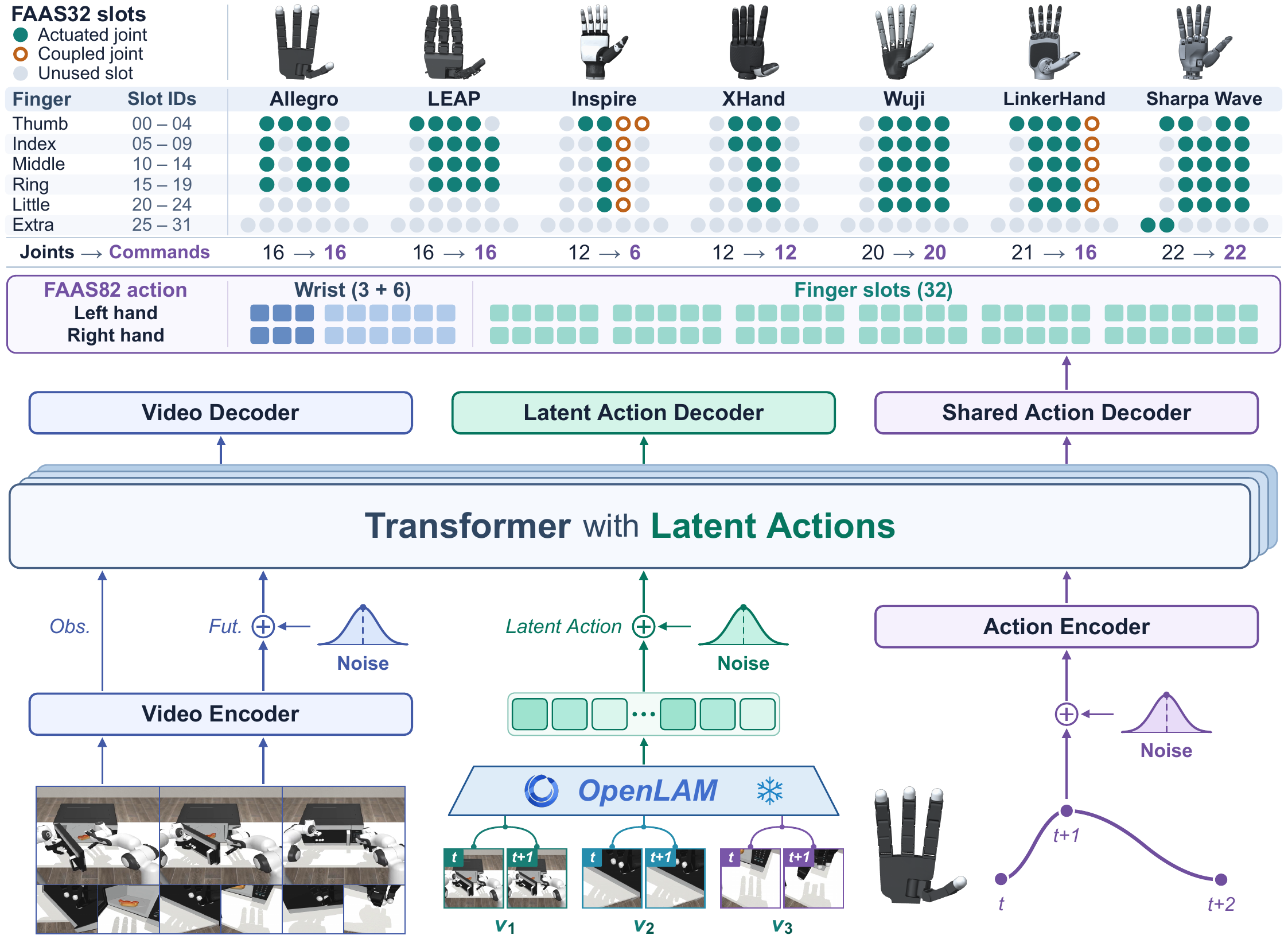}
    \setlength{\abovecaptionskip}{4pt}
    \caption{OpenWAM on DexJoCo-X.
    Teal dots denote actuated joints, orange rings denote coupled joints, and gray dots denote unused slots.
    The Allegro example shows the front ($v_1$), left wrist ($v_2$) and right wrist ($v_3$) views.
    The two groups of latent action labels are $h$ steps apart.}
    \label{fig:dex-interfaces}
\end{figure}
\endgroup

\topic{Simulation adaptation.}
On DexJoCo-X, a single OpenWAM action decoder is shared by seven hand models (Figure~\ref{fig:dex-interfaces}). These hands differ in actuation. Inspire and XHand, for instance, each have 12 finger joints, yet mechanical coupling lets Inspire use only six actuator commands, whereas XHand uses 12.

To represent states and actions consistently across all seven hands, we use FAAS82. Each hand contributes three wrist translation coordinates, a six-dimensional wrist rotation and 32 finger slots, which gives $2(3+6+32)=82$ coordinates for two hands. The finger layout, FAAS32, reserves five slots per digit and seven extra slots. States encode measured wrist poses and joint angles. Actions consist of wrist deltas and joint targets, obtained by expanding actuator commands with the coupling rules of each hand. We mask unused slots and specify the hand model in the instruction. At execution, native commands are recovered from the predicted targets of the actuated joints. For adaptation, we fine-tune the pretrained transformer, reinitialize the state and action input projections, and replace the original action decoder with a two-layer MLP.

With a common action interface in place, the latent action stream follows the same design for every hand. Each 32-step window reserves 96 latent action positions, ordered first by step and then by view (front, left wrist and right wrist). Single-hand tasks have no left-wrist view, so we mask the keys and values of its tokens and exclude its labels from the loss. As a result, up to 64 transition--view pairs are supervised for single-hand tasks and 96 for bimanual tasks. At episode boundaries, we pad each available view by repeating its last label. These padded positions remain visible to attention but do not contribute to the loss.

For all hand models, we follow the same per-view standardization and flow-matching procedure as in Section~\ref{sec:adapt-openwam}. View-specific input and output projections map between the 7,168-dimensional latent action space and the 4,096-dimensional hidden space of the latent action branch. At inference, we execute the first eight of the 32 predicted actions before replanning.

\topic{Real-world adaptation.}
For the Wuji hands, we adopt the native 80-dimensional interface of OpenWAM, of which 58 coordinates are active. Each hand contributes an absolute wrist pose (nine coordinates) and 20 finger joint angles. During training, per-view latent-action keys, values, and supervision require two available frames with strictly increasing source frame indices.

\section{Experiments}
We systematically evaluate the representation quality,
scaling behavior, and downstream transfer capabilities
of OpenLAM across world modeling and robot control.
We first introduce the experimental setup (Sec.~\ref{sec:setup})
and investigate how model scale and representation
design affect the quality of learned latent actions
(Sec.~\ref{scale-section}).
We then evaluate the world model adapted with OpenLAM
(Sec.~\ref{wm-evaluation}), followed by closed-loop manipulation with
world action models in simulation (Sec.~\ref{sec:eval-openwam}) and
vision-language-action models on physical robots
(Sec.~\ref{sec:eval-pi05}).
We further examine the applicability of OpenLAM to
dexterous manipulation across different hand embodiments
(Sec.~\ref{sec:wuji-real}).
Finally, we conduct ablation studies to examine the
key design choices in our adaptation framework
(Sec.~\ref{abl-section}).
\label{sec:experiments}

\subsection{Experimental setup}
\label{sec:setup}

\subsubsection{Benchmarks}

\topic{Latent actions.}
We use the \textbf{LARY} benchmark~\citep{lary} to evaluate how much
action information frozen representations encode. It covers both semantic
action classification and continuous control regression.

\begin{benchmarklist}
    \item \textbf{Composite Human} assesses whether latent actions
    capture task-level semantics across diverse human activities.

    \item \textbf{Composite Robot} assesses semantic action
    recognition in robot demonstrations.

    \item \textbf{CALVIN}~\citep{mees2022calvin} and \textbf{VLABench}~\citep{vlabench} focus on continuous
    control regression for simulated single-arm manipulation observed
    from external viewpoints.

    \item \textbf{RoboCOIN}~\citep{wu2025robocoin} and \textbf{AgiBot-Beta}~\citep{world2025agibot} focus on
    continuous control regression for real-world bimanual
    manipulation observed from egocentric viewpoints. For both datasets,
    we use the seen validation splits.
\end{benchmarklist}

\topic{World model.}
We evaluate action-conditioned video prediction in both robot
manipulation and autonomous driving, and further assess the visual
quality and temporal consistency of the generated videos.

\begin{benchmarklist}
    \item \textbf{RT-1}~\citep{brohan2022rt} consists of real-world
    mobile manipulation demonstrations of everyday tasks, such as
    picking and placing objects and opening drawers. Here, video
    prediction is conditioned on recorded robot controls.

    \item \textbf{nuScenes}~\citep{caesar2020nuscenes} provides
    urban driving sequences with diverse traffic conditions and
    vehicle trajectories. Here, video prediction is conditioned on
    relative ego poses.

    \item \textbf{VBench}~\citep{vbench} measures visual quality, temporal consistency and motion dynamics. We train a separate Wan model on five sources. For evaluation, we use 40 clips from RT-1 and 40 from nuScenes (Table~\ref{wm-vbench}).
\end{benchmarklist}

\topic{Closed-loop control.}
We evaluate manipulation policies both in simulation and on physical
robots. In simulation, we report task success rates (SR) on the
following benchmarks.

\begin{benchmarklist}
    \item \textbf{LIBERO}~\citep{libero} is a language-conditioned
    tabletop manipulation benchmark with four standard evaluation
    suites: Spatial, Object, Goal and Long. These suites assess
    spatial reasoning, object recognition, goal understanding
    and long-horizon task execution, respectively.
    \item \textbf{LIBERO-Pro}~\citep{liberopro} tests whether policies
    generalize beyond memorized manipulation trajectories.
    Following VPP2~\citep{vpp2}, we adopt the Position and
    Task perturbations, which measure robustness to changes in
    object positions and task specifications, respectively.
    \item \textbf{LIBERO-OOD}~\citep{vpp2} measures compositional
    generalization by recombining familiar objects, spatial
    layouts and goals into unseen task configurations.

    \item \textbf{LIBERO-Plus}~\citep{liberoplus} assesses policy
    robustness to seven types of perturbations of the original
    LIBERO tasks, namely camera viewpoints, robot initial states,
    language instructions, lighting conditions, background
    textures, sensor noise and object layouts.

    \item \textbf{RoboTwin~2.0}~\citep{robotwin2} is a multi-task
    bimanual manipulation benchmark with both clean and randomized
    environments. Under the Clean2Random protocol, we fine-tune
    policies on clean demonstrations and test them in
    randomized scenes that vary in backgrounds, lighting,
    clutter and table height.

    \item \textbf{VLABench}~\citep{vlabench} targets
    language-conditioned manipulation with tasks that require
    object grounding, commonsense reasoning and the understanding
    of complex instructions. We assess closed-loop task completion
    on five evaluation tracks, which are weighted equally.

    \item \textbf{DexJoCo-X}~\citep{jiang2026dexjoco} focuses on
    dexterous manipulation with seven simulated hand morphologies.
    Its six shared tasks involve tool use, fine-grained object
    manipulation and bimanual coordination, enabling comparisons
    across hand designs.
    \item \textbf{Real-World}. We conduct physical experiments on YAM and Piper robotic arms and on Wuji dexterous hands.
    
\end{benchmarklist}

\subsubsection{Training settings}

We train four OpenLAM models with AdamW, using 1,440 frame pairs per update at a resolution of $224\times224$. The learning rate peaks at $10^{-5}$ and drops to $5\times10^{-6}$ after 2,000 updates. We compare checkpoints at 10k and 50k updates, all with seven slots of width 1,024, and train the probes for 20 epochs with a batch size of 2,048. For Wan2.2, we fine-tune the full diffusion Transformer for 3,000 updates with 32 clips per batch and an initial learning rate of $10^{-5}$. Wan2.2, OpenWAM and YAM all use the 14B OpenLAM checkpoint at 50k updates. YAM and Wuji are trained with a batch size of 128 and an auxiliary weight of 0.1 for 3,000 and 5,000 updates, respectively. The full settings are given in Appendix~\ref{app:hyperparameters}.


\subsection{LAM evaluation and scaling}
\label{scale-section}

A latent action model should preserve the information needed to recover robot
actions and provide effective supervision for robot control. We therefore begin
by evaluating OpenLAM on LARYBench~\citep{lary}, and then study how model size
and pretraining duration affect both the latent action representations and
real-world manipulation performance. We also examine the slot layout and the form
of the latent action, and finally visualize where the encoder attends.

\topic{Metrics.}
We report Top-1 accuracy for semantic action classification. For continuous
control regression, we train probes to predict normalized absolute actions and
measure the mean squared error (MSE). Real-world control is evaluated by task
success rate on the YAM robot. All tasks are weighted equally within each metric.
We also assess image reconstruction on 72,000 fixed frame pairs.

\subsubsection{Main results}
\label{sec:lary-results}

We evaluate the frozen OpenLAM 14B encoder after 50k pretraining updates.
The regression and classification probes take the same latent actions as the
downstream models, obtained by concatenating the seven 1,024-dimensional
posterior means into a 7,168-dimensional vector per view.

We compare OpenLAM with twelve baselines. Among them,
DiLA~\citep{zhang2026dila} and DreamDojo~\citep{gao2026dreamdojo} learn latent
actions for world modeling, CLAP~\citep{zhang2026clap} uses contrastive learning
to align visual transitions with robot action tokens, and
MVP-LAM~\citep{lee2026mvplam} learns action-centric representations through
cross-viewpoint reconstruction. For these four methods, we use the
exported-action scores in \href{https://arxiv.org/html/2609.15870v1\#S5.T3}{Table~3}
of WLA$^3$~\citep{wla3}. We also include villa-X~\citep{chen2026villax},
LAPA~\citep{lapa}, and UniVLA~\citep{bu2025univla}, which use latent actions to
pretrain vision-language-action models. The scores of these three methods, four
LAPA variants, and the FLUX.2-dev encoder are taken from LARYBench~\citep{lary}.

\begin{figure}[!htbp]
  \centering
  \includegraphics[width=.993\linewidth]{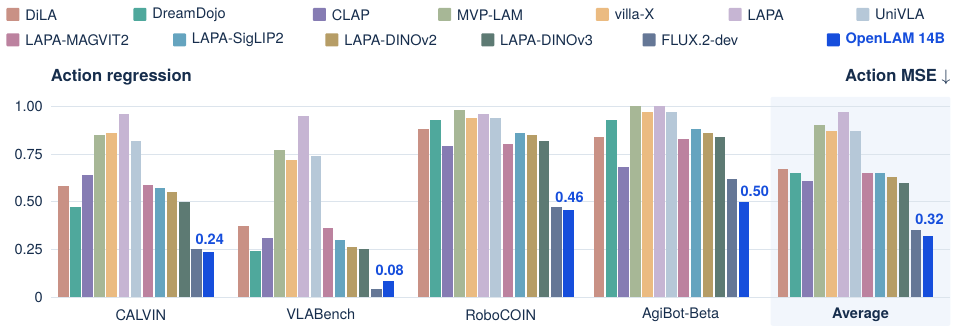}
  \caption{Action regression on LARYBench. The shaded group reports the normalized
  action MSE averaged over the four tasks. OpenLAM is evaluated on the seen
  validation splits of RoboCOIN and AgiBot-Beta. Note that feature dimensions and
  validation splits may differ across studies.}
  \label{fig:lary-comparison}
\end{figure}

\topic{Action regression.}
As shown in Figure~\ref{fig:lary-comparison}, OpenLAM attains the lowest average
MSE (0.32) among the compared methods, with the lowest error on CALVIN (0.24),
RoboCOIN (0.46), and AgiBot-Beta (0.50). On VLABench, it ranks second (0.08)
behind FLUX.2-dev (0.04).

\begin{figure}[!htbp]
  \centering
  \includegraphics[width=.993\linewidth]{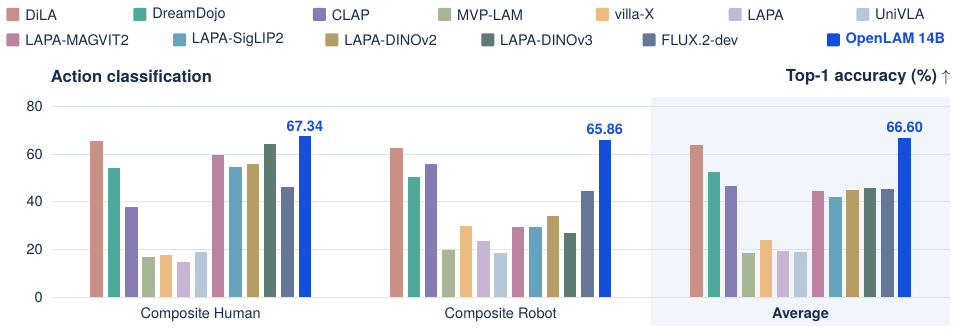}
  \caption{Action classification on LARYBench. The shaded group reports the Top-1
  accuracy averaged over the two composite tasks. Atomic Robot is excluded
  because OpenLAM was not evaluated on it.}
  \label{fig:lary-exported}
\end{figure}

\topic{Action classification.}
OpenLAM also achieves the highest Top-1 accuracy on both Composite Human
(67.34\%) and Composite Robot (65.86\%) among the methods in
Figure~\ref{fig:lary-exported}. It averages 66.60\% across the two, followed by
DiLA at 63.97\%.

\FloatBarrier

\providecommand{\topic}[1]{\par\smallskip\noindent\textbf{#1}\enspace\ignorespaces}
\subsubsection{Scaling for LAM}
\label{sec:lam-scale-study}

We next study how scaling OpenLAM affects the quality of its latent actions and
their value as supervision for robot policies. We train four models with 1B, 3B,
7B, and 14B parameters on the same sequence of frame pairs
(Appendix~\ref{app:lam-sampling}), and evaluate each after 10k and 50k optimizer
updates, corresponding to 14.4 million and 72 million frame pairs, respectively.
Each of the eight resulting encoders is frozen, evaluated on LARYBench, and used
to supervise \piFive{} on four real-world manipulation tasks. This allows us to
examine both the benefit of a larger model and how it changes with longer training.

\begin{figure}[!htbp]
  \centering
  \includegraphics[width=.995\linewidth]{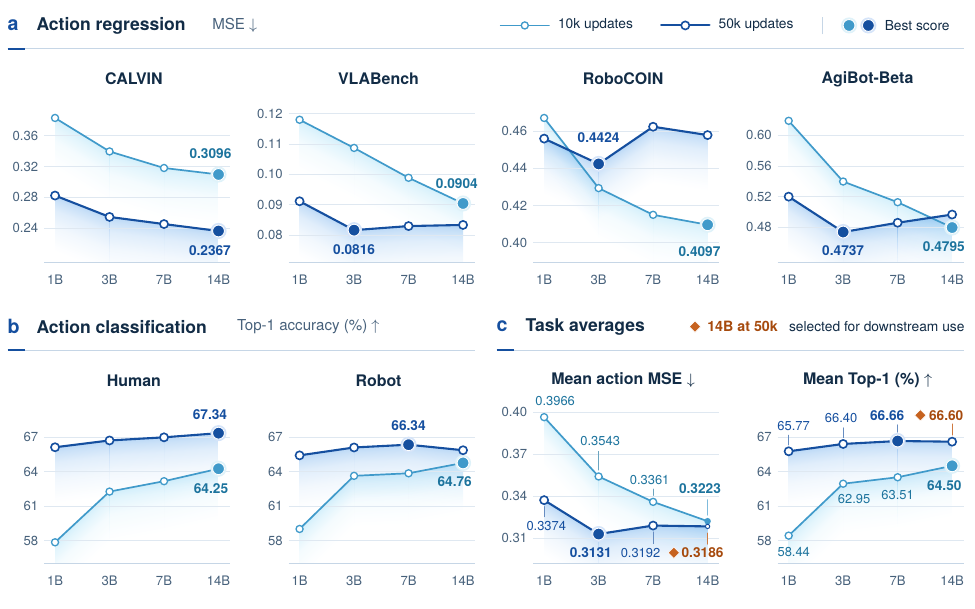}
  \caption{Action prediction across model sizes.
  Light and dark blue lines denote 10k and 50k updates, respectively.
  \textbf{a}, Action MSE on four regression tasks.
  \textbf{b}, Top-1 accuracy on two classification tasks.
  \textbf{c}, Mean scores of the four model sizes at both checkpoints.
  Filled circles mark the best score on each curve.
  In \textbf{c}, orange diamonds highlight the scores of the 14B encoder
  at 50k updates, which is used in our main downstream experiments.}
  \label{fig:lam-action-scaling}
  \label{scale-panels}
  \label{fig:lam-model-scaling-50k}
\end{figure}

\topic{Model size.}
We begin with the early stage of training. At 10k updates, performance on all six
action prediction tasks improves with every increase in model size
(Figure~\ref{fig:lam-action-scaling}a,b and Appendix Table~\ref{tab:lary-results}).
From 1B to 14B, the mean action MSE drops from 0.3966 to 0.3223, and the mean
Top-1 accuracy rises from 58.44\% to 64.50\%. At this stage, a larger model thus
learns more informative latent actions from the same data.

\topic{Effect of longer training.}
This advantage becomes less pronounced as training continues. All four models
improve on both mean scores from 10k to 50k updates, but the 1B model gains the
most (Figure~\ref{fig:lam-action-scaling}c). The gap between the 1B and 14B models
therefore shrinks from 0.0743 to 0.0188 in mean action MSE, and from 6.07 to 0.84
percentage points in mean Top-1 accuracy. The gains also differ across tasks.
For the 14B model, for instance, longer training lowers the error on CALVIN and
VLABench but raises it on RoboCOIN and AgiBot-Beta. By 50k updates, only CALVIN
and human action classification still improve with every increase in model size
(Appendix Table~\ref{tab:lary-results-50k}).

\topic{Scaling trends in real-world control.}
\label{sec:yam-scaling}
We next examine whether the gap between 1B and 14B also narrows in closed-loop
control. Following Section~\ref{sec:adapt-pi05}, we use each of the eight frozen
encoders in turn to supervise \piFive{}~\citep{pi05}. The policy is fine-tuned for
3{,}000 updates per task and evaluated on the YAM robot, with 20 trials on each of
the four tasks in Table~\ref{tab:yam-scaling}.

\begin{figure}[!htbp]
  \centering
  \includegraphics[width=0.7\linewidth]{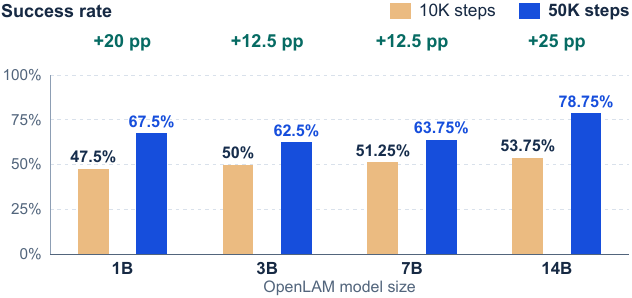}
  \caption{Scaling OpenLAM for real-world control on YAM.
  Each bar shows the success rate averaged equally over the four tasks in
  Table~\ref{tab:yam-scaling}. Numbers above each pair indicate the gain in
  percentage points (pp) from 10k to 50k pretraining updates.}
  \label{fig:yam-scaling}
\end{figure}

At 10k pretraining updates, the average success rate increases steadily with model
size, from 47.50\% for 1B to 53.75\% for 14B (Figure~\ref{fig:yam-scaling}).
Longer pretraining benefits all four models, with 14B gaining the most
(25 percentage points) and reaching 78.75\% at 50k updates. At this checkpoint,
1B also outperforms both 3B and 7B. The lead of 14B over 1B comes mainly from two
tasks: switching from the 1B to the 14B teacher raises the success rate from 60\% to 80\% on
test tube insertion, and from 30\% to 50\% on pen capping and placement.

\begin{table}[!htbp]
\centering
\caption{Task success rates (\%) on YAM, with 20 trials per task at each checkpoint.
10K and 50K denote OpenLAM pretraining updates, and the average weights all four
tasks equally. Bold marks the highest value in each row, including ties.}
\label{tab:yam-scaling}
\small
\setlength{\tabcolsep}{3pt}
\renewcommand{\arraystretch}{1.15}
\begin{tabular*}{0.8\linewidth}{@{\extracolsep{\fill}}l*{8}{c}@{}}
\toprule
\multirow{2}{*}{Task} & \multicolumn{2}{c}{1B} & \multicolumn{2}{c}{3B} & \multicolumn{2}{c}{7B} & \multicolumn{2}{c}{14B} \\
\cmidrule(lr){2-3}\cmidrule(lr){4-5}\cmidrule(lr){6-7}\cmidrule(lr){8-9}
& 10K & 50K & 10K & 50K & 10K & 50K & 10K & 50K \\
\midrule
Test tube insertion & 20 & 60 & 15 & 65 & 25 & 75 & 35 & \textbf{80} \\
Plug insertion & \textbf{85} & 80 & 75 & 65 & 80 & 70 & 60 & \textbf{85} \\
Carton folding & 60 & \textbf{100} & 85 & \textbf{100} & 80 & 90 & 90 & \textbf{100} \\
Pen capping and placement & 25 & 30 & 25 & 20 & 20 & 20 & 30 & \textbf{50} \\
\midrule
\textbf{Average} & 47.50 & 67.50 & 50.00 & 62.50 & 51.25 & 63.75 & 53.75 & \textbf{78.75} \\
\bottomrule
\end{tabular*}
\end{table}

\FloatBarrier

\topic{Encoder selection.}
Overall, the offline and real-world evaluations exhibit different scaling trends.
From 10k to 50k pretraining updates, the gap between the 1B and 14B models narrows
on both LARYBench metrics, whereas their gap in average success on YAM widens from
6.25 to 11.25 percentage points. This suggests that offline action prediction
metrics may not fully capture the benefit of scaling latent action models for
robot control.

At 50k updates, the 3B model has the lowest mean action MSE (0.3131), and the 7B
model the highest mean Top-1 accuracy (66.66\%). The 14B model ranks among the top
two on both metrics and achieves the highest average real-world success rate of
78.75\%. Balancing representation quality and control performance, we adopt the
14B encoder at 50k updates as the frozen teacher in our main downstream
experiments. Using one fixed encoder also allows us to test whether a single
latent action representation can support both world modeling and robot control.

\subsubsection{Slot ablations}
\label{sec:lam-data-slots}

In addition to model capacity, the shape of the latent action determines how much
motion it can carry. We therefore vary the number of slots $K$ and the slot width
$d$ on the 3B model at 10k updates (Table~\ref{scale-fixed-data}).

\topic{Number of slots.} With a width of 1,024, increasing $K$ from one to seven reduces the mean action MSE
from 0.4510 to 0.3543, with lower errors on all four tasks. Multiple slots remain
beneficial at a similar total size: the $7\times128$ layout (896 coordinates)
reaches 0.4018, compared with 0.4510 for the $1\times1024$ layout.

\topic{Slot width.} With seven slots, widening each slot from 128 to 256 and 1,024 further reduces the
mean action MSE from 0.4018 to 0.3753 and 0.3543. The trend varies across tasks:
RoboCOIN and AgiBot-Beta perform best at width 1,024, while CALVIN and VLABench
favor width 256. Since the $7\times1024$ layout gives the lowest mean error among
the compared layouts, we adopt it in our models.

\begin{table}[!htbp]
\centering
\footnotesize
\setlength{\tabcolsep}{4pt}
\renewcommand{\arraystretch}{1.15}
\caption{Slot layout ablation of OpenLAM 3B at 10k updates.
All variants are trained on the full recording pool. We report action MSE (lower is better) and mark the best score in each column in bold.}
\label{scale-fixed-data}
\begin{tabular*}{\linewidth}{@{\extracolsep{\fill}\hspace{2pt}}ccccccc@{\hspace{2pt}}}
\toprule
$K\times d$ & Coordinates & CALVIN & VLABench & RoboCOIN & AgiBot & Mean \\
\midrule
$1\times1024$ & 1,024 & 0.4317 & 0.1471 & 0.5559 & 0.6694 & 0.4510 \\
$7\times128$ & 896 & 0.3562 & 0.1227 & 0.5222 & 0.6062 & 0.4018 \\
$7\times256$ & 1,792 & \textbf{0.3257} & \textbf{0.1056} & 0.4942 & 0.5756 & 0.3753 \\
$7\times1024$  & 7,168 & 0.3394 & 0.1087 & \textbf{0.4294} & \textbf{0.5395} & \textbf{0.3543} \\
\bottomrule
\end{tabular*}
\end{table}
\FloatBarrier

\subsubsection{Continuous and vector-quantized actions}
\label{sec:lam-vq}

With the slot layout fixed at $7\times1024$, we further compare continuous latent
actions with vector-quantized (VQ) ones on the same 3B backbone. As shown in
Table~\ref{tab:lam-vq}, continuous latent actions achieve lower action MSE on all
four tasks. At 5k updates, where both models follow the same learning rate
schedule, they reduce the mean action MSE by 56.7\%, from 0.9349 to 0.4044. By 10k
updates, the error of the continuous model further drops to 0.3543, whereas that
of the VQ model remains at 0.9151. Note that the VQ run uses half the learning
rate of the continuous run after 5k updates, so the 10k results should be
interpreted with this difference in mind. Overall, the continuous representation
preserves considerably more action information, and we therefore adopt it.

\begin{table}[!htbp]
\centering
\small
\setlength{\tabcolsep}{4pt}
\renewcommand{\arraystretch}{1.2}
\caption{Continuous and vector-quantized latent actions
at 3B. Both models use seven action slots of width 1,024.
We report normalized action MSE on four LARYBench tasks,
where lower is better. Bold indicates the best result at each
training step.}
\label{tab:lam-vq}

\begin{tabular*}{\linewidth}{
    @{\extracolsep{\fill}\hspace{2pt}}
    ccccccc
    @{\hspace{2pt}}
}
\toprule
& & \multicolumn{5}{c}{Action MSE $\downarrow$} \\
\cmidrule(lr){3-7}
Step & Bottleneck & CALVIN & VLABench
& RoboCOIN & AgiBot & Mean \\
\midrule

\multirow{2}{*}{5k}
& VQ
& 0.8808 & 0.8765 & 0.9822 & 1.0000 & 0.9349 \\
& OpenLAM (continuous)
& \textbf{0.3891}
& \textbf{0.1388}
& \textbf{0.4704}
& \textbf{0.6191}
& \textbf{0.4044} \\

\midrule

\multirow{2}{*}{10k}
& VQ
& 0.8488 & 0.8359 & 0.9816 & 0.9942 & 0.9151 \\
& OpenLAM (continuous)
& \textbf{0.3394}
& \textbf{0.1087}
& \textbf{0.4294}
& \textbf{0.5395}
& \textbf{0.3543} \\

\bottomrule
\end{tabular*}
\end{table}
\FloatBarrier

\subsubsection{Spatial attention across model sizes and slots}
\label{sec:lam-attention}

The results above measure what can be recovered from the latent actions. To see
where the encoder looks when forming them, we further visualize its spatial
attention, first across model sizes and then across slots.

\begin{figure}[!htbp]
  \centering
  \includegraphics[width=\linewidth]{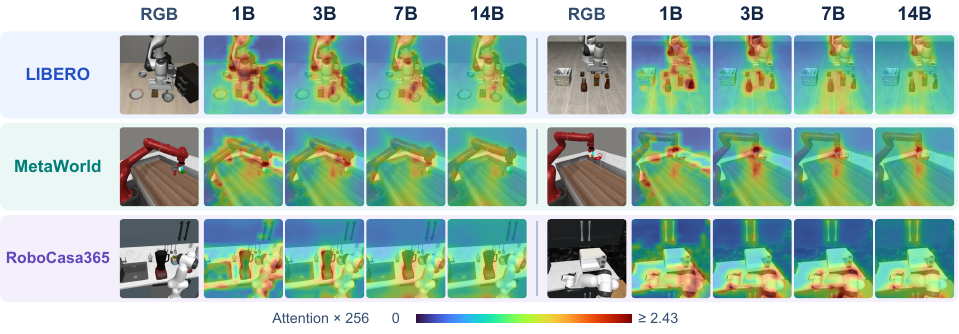}
  \caption{Spatial attention at 50k. Each row shows two scenes from one dataset, and all four encoders receive the same frame in each scene. For each encoder, we average the seven slots in its final block (11, 11, 12, and 15 in order of increasing size) and use a shared color scale.}
  \label{fig:encoder-attention}
\end{figure}

\topic{Model size.} Figure~\ref{fig:encoder-attention} compares the four encoders at 50k updates on the
same frames, with attention in the final block averaged over heads and action
slots. The maps highlight the gripper and nearby objects in the LIBERO scenes, and
parts of the robot arm and workspace in MetaWorld~\citep{yu2020meta}, suggesting
that the encoders focus on regions relevant to manipulation.

\begin{figure}[!ht]
  \includegraphics[width=\linewidth]{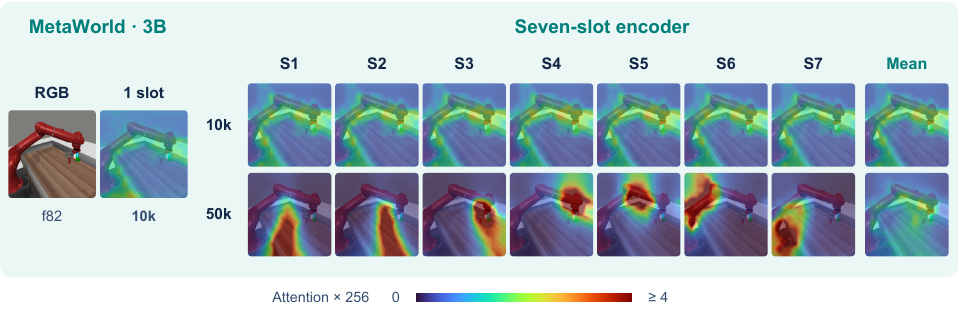}
  \caption{Slot specialization during training. Left: a separately trained single-slot 3B encoder at 10k. Right: the seven-slot 3B encoder at 10k and 50k on the same MetaWorld frame. S1--S7 denote individual slots, and Mean is the average of their maps.}
  \label{fig:slot-attention}
\end{figure}

\topic{Slot specialization.} Averaged maps cannot reveal whether the seven slots play different roles, so we
also examine them individually in the 3B encoder. For each slot, we select the 26
highest-weight patches and count those shared by each pair of slots. Averaged over
21 slot pairs and 54 frames from 18 recordings, this overlap drops from 23.54
patches at 10k to 1.03 at 50k, indicating that the slots attend to far more
distinct regions after longer training. In the MetaWorld example
(Figure~\ref{fig:slot-attention}), the slots at 50k highlight different parts of
the tabletop, wrist, and arm.

\begin{figure}[!htbp]
  \includegraphics[width=.99\linewidth,height=.875\textheight,keepaspectratio]{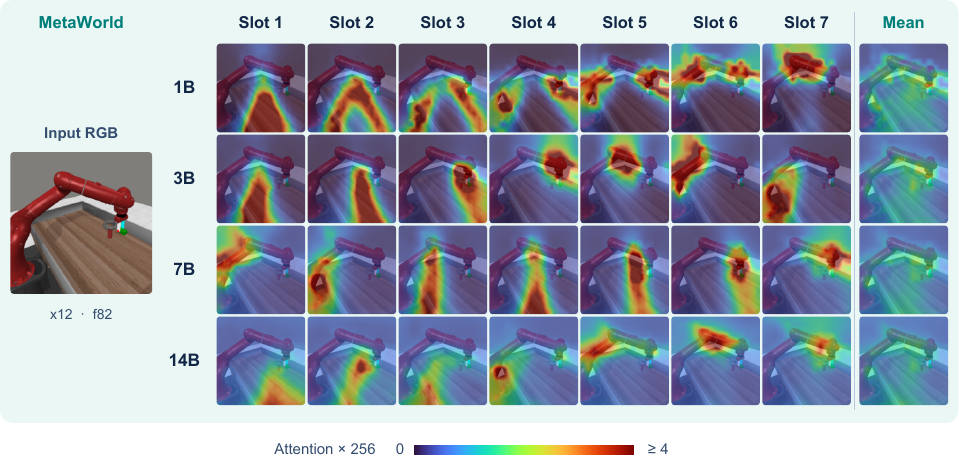}
  \caption{Spatial attention by slot at 50k.
  Each row shows the seven slot maps and their mean on a shared color scale. The $16\times16$ attention maps are bilinearly interpolated for display, while all statistics are computed from the original patch weights.}
  \label{fig:encoder-slots-top26}
\end{figure}

Figure~\ref{fig:encoder-slots-top26} further shows the spatial distribution of each
slot across the four model sizes. Slots are displayed in their native order within
each encoder, so matching indices across encoders do not imply matching functions.

\subsection{World model evaluation}
\label{wm-evaluation}

Following the adaptation architecture described in
Section~\ref{subsec:world-model-transfer}, we integrate
OpenLAM into Wan2.2 to investigate whether the learned
latent actions can support controllable video prediction
and generalize across scenes and domains.
We further quantify cross-scene motion transfer on
MIND~\citep{ye2026mind} by evaluating both visual
quality and the fidelity of transferred camera motion.
\subsubsection{Native-command prediction}
We evaluate the 80 predictions from recorded commands
generated by each model, comprising 40 held-out clips
from RT-1 and 40 from nuScenes.
Both models receive the same initial frames and
sequences of seven-dimensional RT-1 controls or
six-dimensional relative ego poses from nuScenes.
Video-derived actions are absent at test time.
Only the scorer sees the future RGB frames. The model receives the first frame and predicts
the next 16 frames of each clip. We measure agreement with the recorded future using PSNR~\citep{huynh2008scope},
SSIM~\citep{wang2004image}, and
LPIPS~\citep{zhang2018unreasonable}.

\begin{table}[!htbp]
\centering
\small
\setlength{\tabcolsep}{2pt}
\renewcommand{\arraystretch}{1.2}
\caption{\textbf{Native-command prediction.}
The first four rows reproduce \href{https://arxiv.org/html/2610.20160v1\#S4.T2}{Table~2 of OneLA}~\citep{onela}, ordered by RT-1 PSNR (dB).
Wan + OpenLAM is evaluated on 40 held-out clips per dataset.
LPIPS uses VGG features.
Bold indicates the best reported result for each metric.}
\label{wm-onela}
\begin{tabular*}{\linewidth}
{@{\extracolsep{\fill}\hspace{3pt}}ccccccc@{\hspace{3pt}}}
\toprule
& \multicolumn{3}{c}{\textbf{RT-1}}
& \multicolumn{3}{c}{\textbf{nuScenes}} \\
\cmidrule(lr){2-4}\cmidrule(lr){5-7}
Method
& PSNR $\uparrow$ & SSIM $\uparrow$ & LPIPS $\downarrow$
& PSNR $\uparrow$ & SSIM $\uparrow$ & LPIPS $\downarrow$ \\
\midrule
OLaF\citep{jiang2026olafworld}
& 18.78 & \textbf{0.785} & 0.321
& 15.92 & 0.601 & 0.525 \\
OneLA\citep{onela}
& 17.78 & 0.771 & 0.338
& 16.13 & \textbf{0.625} & 0.533 \\
DiLA\citep{zhang2026dila}
& 17.28 & 0.734 & 0.370
& 15.49 & 0.604 & 0.538 \\
AdaWorld\citep{adaworld}
& 17.16 & 0.743 & 0.367
& 10.08 & 0.208 & 0.801 \\
\midrule
Wan + \textbf{OpenLAM}
& \textbf{19.40} & 0.737 & \textbf{0.232}
& \textbf{21.00} & 0.589 & \textbf{0.310} \\
\bottomrule
\end{tabular*}
\end{table}

\topic{Comparison with published baselines.}
OpenLAM achieves higher reported PSNR and lower LPIPS
than all four published baselines on both RT-1 and
nuScenes (Table~\ref{wm-onela}).
Compared with the strongest published result for each
metric, PSNR is higher by $0.62$\,dB on RT-1 and
$4.87$\,dB on nuScenes, while LPIPS is lower by
$27.7\%$ and $41.0\%$, respectively.
SSIM remains below the strongest published baseline
on both datasets.

The four baselines reported in OneLA~\citep{onela}
are evaluated at the original video geometry, whereas
we score 16 predicted frames per clip at $256\times256$.
Both studies use 40 clips per dataset, but exact
correspondence in test recordings and prediction
horizons has not been established.

\FloatBarrier

\subsubsection{Effect of latent action inputs}

To isolate the contribution of latent action inputs,
we compare the full model with its masked counterpart
on the same 40 held-out clips per dataset
(Table~\ref{wm-latent-ablation}).

They differ only when the condition comes from video,
where Wan + OpenLAM receives the teacher slots (full) while
the masked control (masked) receives zeros.
Both retain the native command encoders, motion loss
and condition dropout.
This comparison therefore isolates the effect of the
input path, as both models receive teacher supervision.

\begin{table}[!htbp]
\centering
\small
\setlength{\tabcolsep}{2pt}
\renewcommand{\arraystretch}{1.2}
\caption{\textbf{Ablation of latent action inputs.}
The masked model receives zero inputs in place of
video-derived latent actions during training,
while the full model receives the teacher's latent actions.
Both models are evaluated using the same recorded commands
and initial frames.
Bold indicates the better result for each metric.}
\label{wm-latent-ablation}
\begin{tabular*}{\linewidth}
{@{\extracolsep{\fill}\hspace{3pt}}ccccccc@{\hspace{3pt}}}
\toprule
& \multicolumn{3}{c}{\textbf{RT-1}}
& \multicolumn{3}{c}{\textbf{nuScenes}} \\
\cmidrule(lr){2-4}\cmidrule(lr){5-7}
Method
& PSNR $\uparrow$ & SSIM $\uparrow$ & LPIPS $\downarrow$
& PSNR $\uparrow$ & SSIM $\uparrow$ & LPIPS $\downarrow$ \\
\midrule
Wan + \textbf{OpenLAM} (masked)
& 19.08 & 0.727 & 0.240
& 20.97 & 0.586 & \textbf{0.309} \\
Wan + \textbf{OpenLAM} (full)
& \textbf{19.40} & \textbf{0.737} & \textbf{0.232}
& \textbf{21.00} & \textbf{0.589} & 0.310 \\
\bottomrule
\end{tabular*}
\end{table}
\FloatBarrier
On RT-1, the full model improves PSNR by $0.32$\,dB
and SSIM by $0.010$, while reducing LPIPS by $0.008$
relative to the masked model.
On nuScenes, the full model gains $0.03$\,dB in PSNR
and $0.003$ in SSIM, while LPIPS increases by $0.001$.

Latent action conditioning yields clear improvements
across all three metrics on RT-1, while providing
marginal gains in PSNR and SSIM on nuScenes.

\topic{Comparison across prediction horizons.} 
To examine whether the benefits of latent action
conditioning persist over time, we reuse the same
80 native-command predictions per model from
Table~\ref{wm-latent-ablation} and compare the first four
and last four predicted frames
(Table~\ref{wm-horizon}).
\begin{table}[!htbp]
\centering
\small
\setlength{\tabcolsep}{4pt}
\renewcommand{\arraystretch}{1.18}
\caption{\textbf{Early and late predictions.} Frame indices start after the input image. Both windows use the full and masked predictions from Table~\ref{wm-latent-ablation}.}
\label{wm-horizon}
\begin{tabular*}{\linewidth}{@{\extracolsep{\fill}\hspace{5pt}}cccccc@{\hspace{5pt}}}
\toprule
\multicolumn{2}{c}{} & \multicolumn{2}{c}{RT-1} & \multicolumn{2}{c}{nuScenes} \\
\cmidrule(lr){3-4}\cmidrule(lr){5-6}
Method & Frames & PSNR$\uparrow$ & LPIPS$\downarrow$ & PSNR$\uparrow$ & LPIPS$\downarrow$ \\
\midrule
Wan + \textbf{OpenLAM} (masked)
& 1--4 & 21.64 & 0.1806 & \textbf{23.79} & \textbf{0.2128} \\
Wan + \textbf{OpenLAM} (masked)
& 13--16 & 18.15 & 0.2701 & 19.19 & \textbf{0.3734} \\
\midrule
Wan + \textbf{OpenLAM} (full)
& 1--4 & \textbf{21.99} & \textbf{0.1734} & 23.78 & 0.2166 \\
Wan + \textbf{OpenLAM} (full)
& 13--16 & \textbf{18.37} & \textbf{0.2616} & \textbf{19.22} & 0.3745 \\
\bottomrule
\end{tabular*}
\end{table}

On RT-1, the full model's PSNR gain decreases from
$0.35$\,dB in frames 1--4 to $0.22$\,dB in frames
13--16, while its reduction in LPIPS grows slightly
from $0.0072$ to $0.0085$.
Both models exhibit a PSNR decline of more than
$3$\,dB between the two windows. On nuScenes, the PSNR difference between the full and
masked models changes from $-0.01$ to $+0.03$\,dB,
with slightly higher LPIPS for the full model in
both windows.

These results indicate that the benefits of latent action
conditioning persist into later predictions on RT-1,
particularly in perceptual quality, while its benefits
on nuScenes remain limited across both prediction horizons.We additionally examine video quality across
fine-tuning checkpoints using VBench~\citep{vbench}
on a separate five-source training run.
Detailed results are provided in
Appendix~\ref{app:wm-vbench}.
\FloatBarrier
\subsubsection{Cross-scene transfer}

For cross-scene transfer, we pair source latent actions
with a new first frame and follow the inference procedure
described in Section~\ref{subsec:world-model-transfer}.
Since cross-scene transfer has no unique target video,
scoring against the source video would reward copying
its appearance. We therefore measure sensitivity to
source actions instead.

Specifically, we pair the 160 zero-input rollouts of the full
model with the corresponding source-conditioned videos among its
1,760 cross-scene transfers, yielding ten examples per transfer
direction. The model weights, target first frame and sampling
noise are held fixed, and only the latent action input is varied. We convert the saved 8-bit RGB frames to $[0,1]$ and
average the squared differences over pixels, channels
and the 16 future frames.
\begin{table}[!htbp]
\centering
\small
\setlength{\tabcolsep}{2pt}
\renewcommand{\arraystretch}{1.12}
\caption{\textbf{Sensitivity to source actions.} RGB MSE between the futures generated with source actions and with zero inputs. The model, first image and sampling noise are held fixed.}
\label{wm-transfer}
\begin{tabular*}{0.8\linewidth}{@{\extracolsep{\fill}}cccccc@{}}
\toprule
Setting & Within domain & Across robots & Navigation & Gameplay and other & All \\
\midrule
Pairs & 40 & 40 & 40 & 40 & 160 \\
Mean MSE & 0.00984 & 0.01129 & 0.05203 & 0.02271 & 0.02397 \\
Median MSE & 0.00840 & 0.00723 & 0.05328 & 0.01589 & 0.01415 \\
\bottomrule
\end{tabular*}
\end{table}

\begin{figure}[h]
\includegraphics[width=\linewidth,height=\textheight,keepaspectratio]{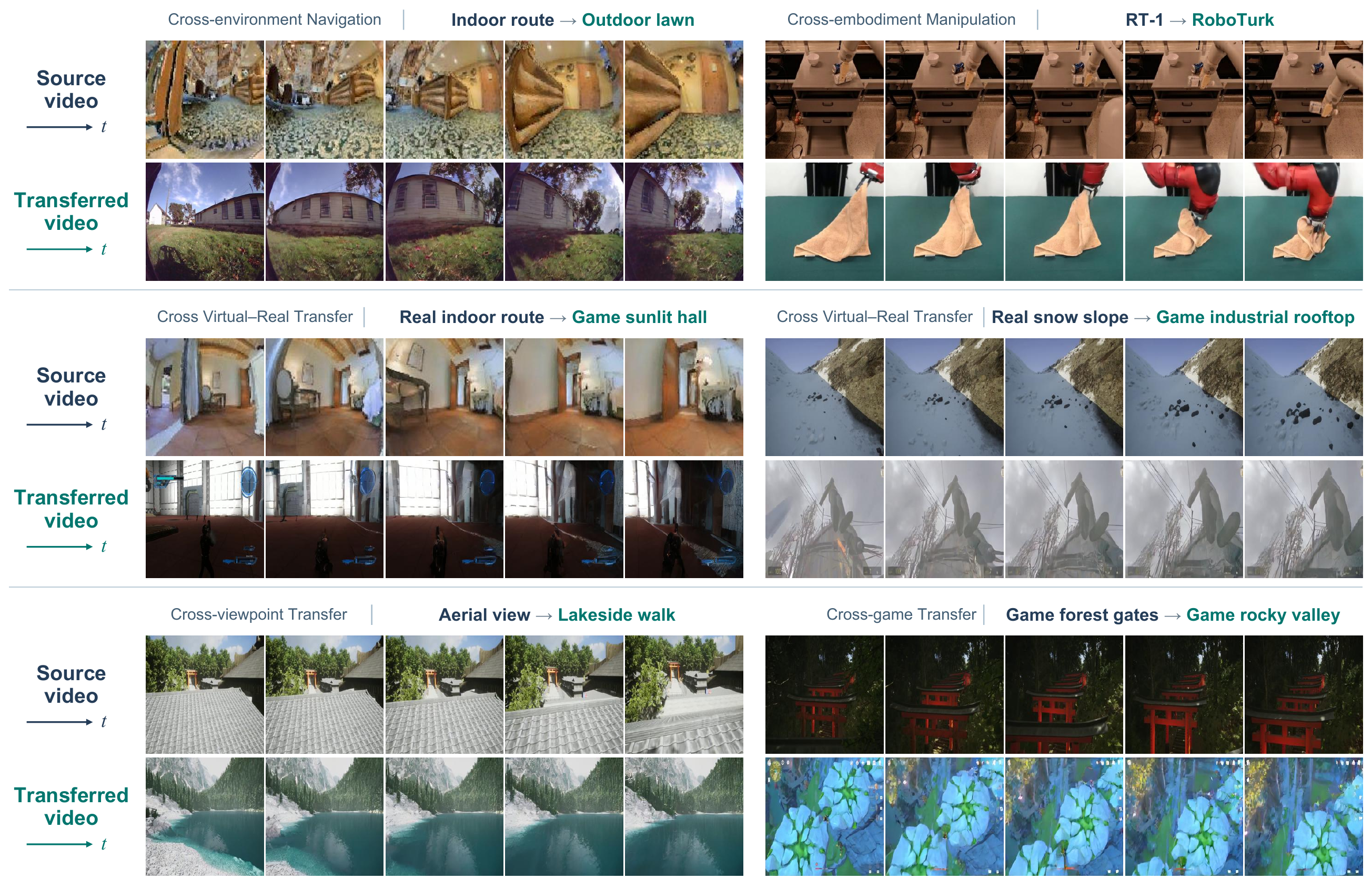}
\centering
\caption{\textbf{Action transfer across scenes.} Each example shows five time points of the source (top) and the target (bottom). Wan receives only the first target image, and the other four target frames are sampled from its generated future. The six examples span manipulation, navigation and changes in viewpoint and domain.}
\label{wm-transfer-examples}
\end{figure}

As shown in Table~\ref{wm-transfer}, replacing the source
actions with zeros leads to an overall mean MSE of
$0.02397$ across the 160 pairs.
Navigation exhibits the largest median difference
($0.05328$), which may reflect the large pixel displacement
induced by viewpoint changes.
These results show that the world model responds to latent
action conditioning across diverse domains. Pixel differences
alone, however, cannot establish that the actions are executed
correctly.
\topic{Transfer to held-out recordings}
Figures~\ref{wm-transfer-examples} and~\ref{wm-transfer-examples-d} show examples from the 1,760 transfers across 16 directions. 

In Figure~\ref{wm-transfer-examples} (top right), the target gripper approaches the cloth in the RT-1 to RoboTurk transfer. In Figure~\ref{wm-transfer-examples-d} (third row, left), forward motion brings the truck closer despite the change in road layout. These examples suggest that OpenLAM can transfer
motion patterns across scenes while preserving
the overall direction of movement despite changes
in scene layout and robot embodiment.
\FloatBarrier
\clearpage


\begin{figure}[p]
    \centering

    \includegraphics[
        width=\linewidth,
        height=0.88\textheight,
        keepaspectratio
    ]{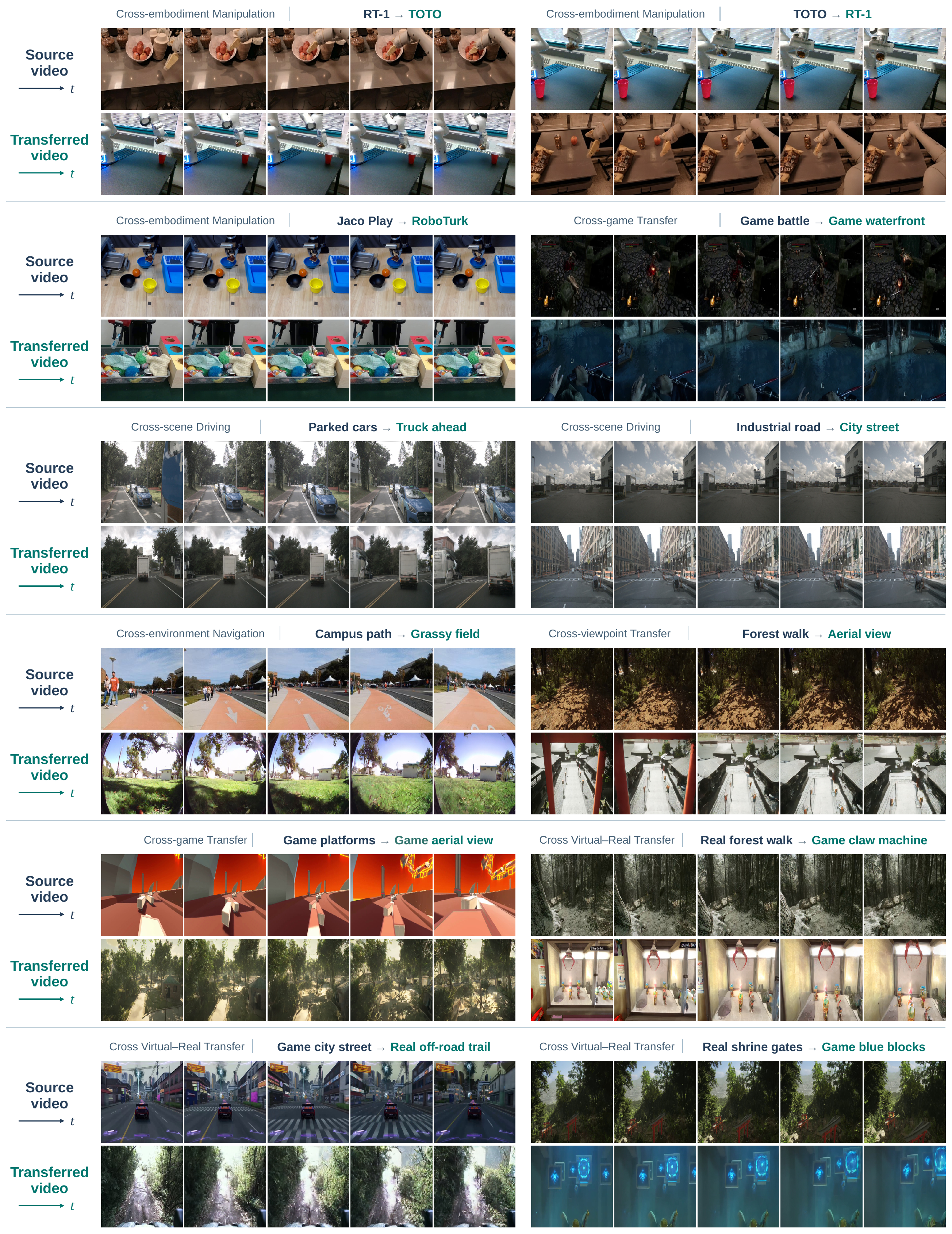}

    \caption{\textbf{Cross-scene motion transfer.}
    Each example shows five time points from the source
    (top) and the target (bottom).
    Wan receives only the first target image.
    The other four target frames sample its generated
    future.
    The 24 examples (12 per page) cover manipulation, driving,
    navigation and changes in viewpoint and domain.}

    \label{wm-transfer-examples-d}
\end{figure}

\clearpage


\begin{figure}[p]
    \ContinuedFloat
    \centering
    \captionsetup{labelformat=continued,list=false}

    \includegraphics[
        width=\linewidth,
        height=0.88\textheight,
        keepaspectratio
    ]{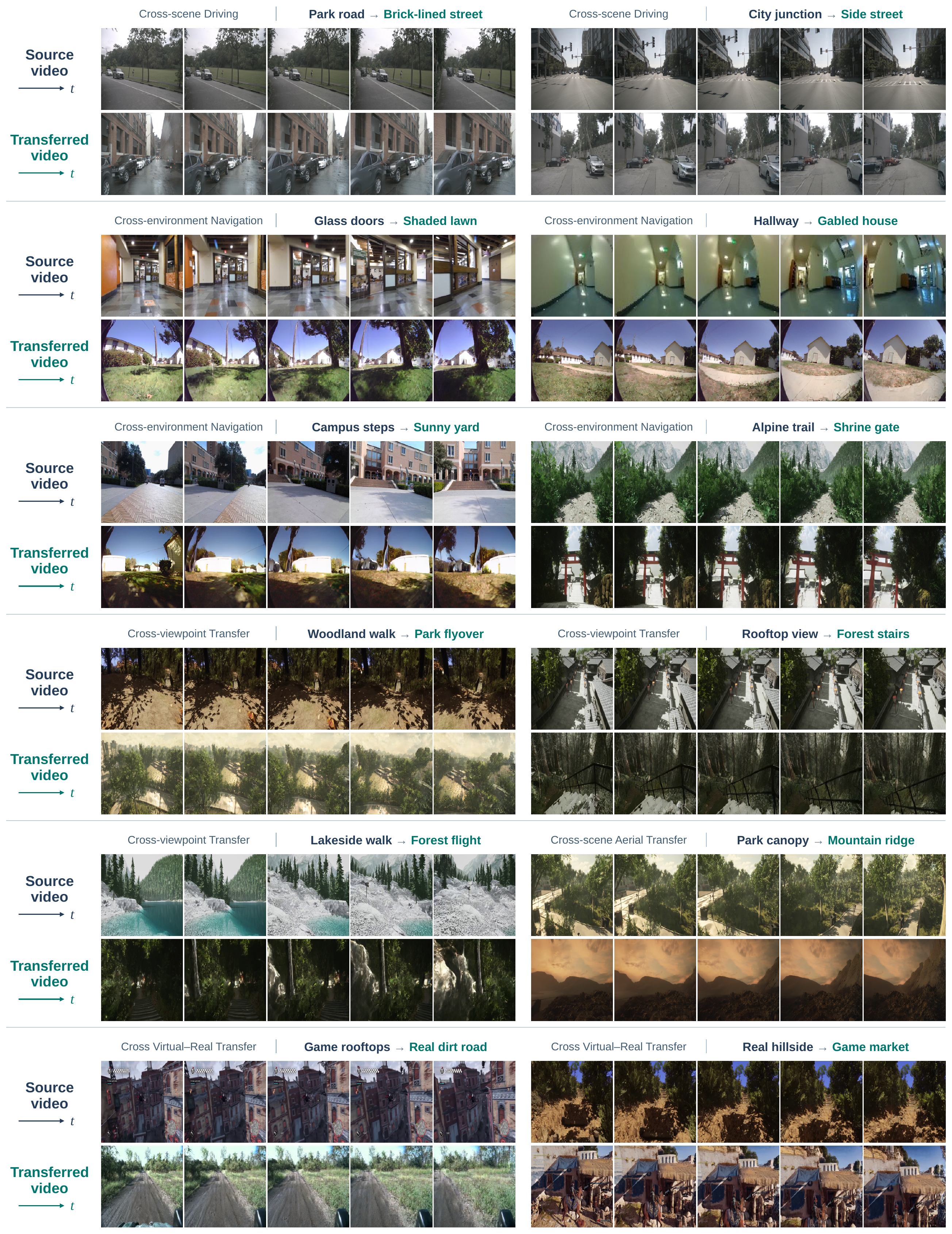}

    \caption{\textbf{Additional examples of cross-scene
    motion transfer.}
    Each panel shows the source video (top) and the
    transferred video (bottom).
    Starting from an initial target frame, the world
    model generates the subsequent frames conditioned
    on the latent actions that OpenLAM extracts from
    the source video.}

    \label{wm-transfer-examples-continued}
\end{figure}
\FloatBarrier
\subsubsection{Quantitative evaluation of cross-scene motion transfer}
\label{sec:wm-mind-transfer}

We compare Wan + OpenLAM after 500 fine-tuning steps with the
O$^{2}$LaF\citep{jiang2026o2laf} model
on the same 96 MIND\citep{ye2026mind}
pairs. We constructed this set because the list of 840 pairs from the
original study was unavailable.
For each viewpoint, we use all 48 combinations of 12 source videos
and four target scenes. Both models extract
latent actions from the source video and use them to generate a
clip from the target scene's first frame.

We generate 17 frames at $256\times256$ and 16\,fps with 50 denoising
steps, action guidance scale 3, and seed 42. We measure imaging quality
with VBench\citep{vbench} in
\textbf{custom\_input} mode with \textbf{longer} preprocessing.
For translation, we align the generated camera trajectory to the
source trajectory using $\mathrm{Sim}(3)$ and divide the position
RMSE by the root-mean-square radius of the source trajectory about
its centroid. Rotation RPE is the mean angular error in relative
rotation between consecutive frames.

\begin{table*}[!htbp]
\centering
\small
\ifdim\linewidth<370pt\footnotesize\fi
\setlength{\tabcolsep}{2pt}
\renewcommand{\arraystretch}{1.14}
\caption{\textbf{Cross-scene transfer on MIND.}
We compare the 500-step Wan + OpenLAM checkpoint with O$^{2}$LaF
on 48 first-person and 48 third-person pairs.
Imaging quality uses a 100-point scale.
All denotes the average across both viewpoints.
Bold indicates the best result in each column.}
\label{tab:wm-mind-transfer}
\begin{tabular*}{\linewidth}{@{\extracolsep{\fill}}lrrrrrrrrr@{}}
\toprule
& \multicolumn{3}{c}{Imaging quality $\uparrow$}
& \multicolumn{3}{c}{Trans.\ NRMSE $\downarrow$}
& \multicolumn{3}{c}{Rot.\ RPE ($^\circ$) $\downarrow$} \\
\cmidrule(lr){2-4}
\cmidrule(lr){5-7}
\cmidrule(l){8-10}
Model
& 1st & 3rd & All
& 1st & 3rd & All
& 1st & 3rd & All \\
\midrule
O$^{2}$LaF
& 49.02 & 58.62 & 53.82
& 0.641 & 0.402 & 0.521
& \textbf{2.353} & \textbf{0.807} & \textbf{1.580} \\

Wan + OpenLAM
& \textbf{61.34} & \textbf{61.18} & \textbf{61.26}
& \textbf{0.475} & \textbf{0.232} & \textbf{0.353}
& 3.478 & 0.932 & 2.205 \\
\bottomrule
\end{tabular*}
\end{table*}

As shown in Table~\ref{tab:wm-mind-transfer},
Wan + \textbf{OpenLAM} achieves higher imaging quality
than O$^{2}$LaF across both viewpoints, with the
overall score increasing from 53.82 to 61.26.
The improvement is particularly pronounced in
first-person scenes, where the score increases
from 49.02 to 61.34.

Wan + \textbf{OpenLAM} also reduces translation
NRMSE by 25.9\% and 42.2\% in first-person and
third-person scenes, respectively.
However, O$^{2}$LaF achieves lower rotation RPE
across both viewpoints.

Overall, these results suggest that OpenLAM
improves visual quality and the fidelity of
transferred camera trajectories across scenes
and viewpoints, while leaving room for improvement
in rotational accuracy.

\FloatBarrier
\subsection{WAM evaluation in simulation}
\label{sec:eval-openwam}
In this section, we investigate whether latent action supervision can
improve the closed-loop manipulation performance and
generalization capabilities of world action models.
Following the adaptation architecture described in
Section~\ref{sec:adapt-openwam}, we integrate OpenLAM
into OpenWAM~\citep{openwam}, which jointly predicts
video and robot controls.
We augment it with a third stream that predicts the
latent actions of the 14B teacher through modality-causal
attention.

We evaluate the resulting policy on six simulation
benchmarks: LIBERO, LIBERO-Plus, LIBERO-Pro, LIBERO-OOD,
RoboTwin~2.0 and VLABench.
These benchmarks cover in-distribution manipulation,
robustness to environmental perturbations, compositional
generalization, bimanual manipulation and
language-conditioned task execution.

For a fair comparison, both policies are initialized
from the same pretrained weights and share the same
demonstrations and control horizon.
Each local baseline is evaluated on the same initial
states as its OpenLAM counterpart.
Here, OpenWAM-$\alpha$ denotes the published checkpoint.

\subsubsection{Evaluation results on LIBERO}

\label{sec:lib-reported}
We first evaluate in-distribution manipulation performance
on the 40 tasks across the four standard suites of
LIBERO~\citep{libero}.

\begin{table}[!htbp]
\centering
\small
\setlength{\tabcolsep}{2pt}
\renewcommand{\arraystretch}{1.17}
\caption{\textbf{{LIBERO}.}
Success rates (\%) by model type. Long denotes LIBERO-10. We use published
\href{https://github.com/OpenWAM-Official/OpenWAM/blob/main/benchmarks/libero/README.md}{scores for GR00T-N1.6 and OpenWAM-$\alpha$}.
Here and in Tables~\ref{pub-plus} and~\ref{pub-robotwin}, Qwen-RobotManip denotes the base model without interaction history.
Bold marks column maxima, including ties.}
\label{pub-lib}
\begin{tabular*}{\linewidth}{@{\extracolsep{\fill}\hspace{3pt}}ccccccc@{\hspace{3pt}}}
\toprule
Method & Type & Spatial & Object & Goal & Long & Avg. $\uparrow$ \\
\midrule

OpenVLA~\citep{openvla} & VLA & 84.7 & 88.4 & 79.2 & 53.7 & 76.5 \\
$\pi_0$\citep{black2025pi0} & VLA & 98.0 & 96.8 & 94.4 & 88.4 & 94.4 \\
StarVLA\citep{community2026starvla}  & VLA & 97.8 & 98.6 & 96.2 & 93.8 & 96.6 \\
$\pi_{0.5}$~\citep{pi05}& VLA & 98.8 & 98.2 & 98.0 & 92.4 & 96.9 \\
GR00T-N1.6\citep{nvidia2025gr00tn1}  & VLA & 97.7 & 98.5 & 97.5 & 94.4 & 97.0 \\
OpenVLA-OFT\citep{kim2025fine}  & VLA & 97.6 & 98.4 & 97.9 & 94.5 & 97.1 \\
X-VLA\citep{zheng2026xvla}  & VLA & 98.2 & 98.6 & 97.8 & 97.6 & 98.1 \\
ALAM\citep{alam}  & VLA & 99.2 & 99.6 & 99.0 & 94.4 & 98.1 \\
ABot-M0\citep{yang2026abot}  & VLA & 98.8 & 99.8 & 99.0 & 96.6 & 98.6 \\
Being-H0.5\citep{luo2026beingh05}  & VLA & 99.2 & 99.6 & 99.4 & 97.4 & 98.9 \\
Qwen-RobotManip\citep{qwenrobotmanip}  & VLA & - & - & - & - & 99.1 \\

\midrule

Fast-WAM\citep{yuan2026fast}  & WAM & 98.2 & \textbf{100.0} & 97.0 & 95.2 & 97.6 \\
Motus\citep{bi2026motus}  & WAM & 96.8 & 99.8 & 96.6 & 97.6 & 97.7 \\
ImageWAM\citep{zhang2026imagewam}  & WAM & 97.2 & 99.2 & 98.8 & 98.4 & 98.4 \\
LingBot-VA\citep{li2026causal}  & WAM & 98.5 & 99.6 & 97.2 & \textbf{98.5} & 98.5 \\
DiT4DiT\citep{ma2026dit4dit}  & WAM & - & - & - & - & 98.6 \\
Being-H0.7\citep{luo2026beingh07}  & WAM & - & - & - & - & 99.2 \\
\textbf{OpenWAM-$\alpha$}\citep{openwam}  & WAM & 99.6 & 99.6 & \textbf{99.8} & 98.2 & 99.3 \\
ABot-M0.5\citep{chen2026abot}  & WAM & \textbf{100.0} & 99.8 & 99.4 & 98.4 & \textbf{99.4} \\

\midrule

\textbf{OpenWAM + OpenLAM} & WAM
& 99.8 & \textbf{100.0} & 99.2 & 98.4 & \textbf{99.4} \\

\bottomrule
\end{tabular*}
\end{table}

On LIBERO (Table~\ref{pub-lib}), OpenWAM + \textbf{OpenLAM}
achieves an average success rate of 99.4\%, matching the highest
reported result of ABot-M0.5 and surpassing OpenWAM-$\alpha$
by 0.1 percentage points. Despite the near-saturated performance
on this benchmark, OpenLAM improves success rates on three of
the four suites, with gains of 0.2, 0.4 and 0.2 percentage
points on Spatial, Object and Long, respectively. 
These results demonstrate that latent action supervision
maintains state-of-the-art in-distribution manipulation
performance while yielding modest improvements across
multiple task suites.

\subsubsection{Robustness and compositional generalization on LIBERO }
The near-saturated performance on standard LIBERO
leaves limited room to distinguish the generalization
capabilities of different policies.
We therefore extend the evaluation to LIBERO-Plus,
LIBERO-Pro and LIBERO-OOD to examine robustness
under distribution shifts and generalization to
unseen task configurations.

\topic{Evaluation results on LIBERO-Plus.}LIBERO-Plus~\citep{liberoplus} introduces seven types
of perturbations to the standard LIBERO tasks.
We evaluate the policies trained on standard LIBERO
under these perturbations without additional
fine-tuning and report success rates for each
perturbation category.
\begin{table}[!htbp]
\centering
\small
\setlength{\tabcolsep}{1.6pt}
\renewcommand{\arraystretch}{1.18}
\caption{\textbf{LIBERO-Plus}.
Success rates (\%) by perturbation. Robot varies the initial robot state and Layout varies object placement.
Baseline averages are as published. For Being-H0.7, only the zero-shot average is available under this protocol.
Bold marks column maxima.}
\label{pub-plus}
\begin{tabular*}{\linewidth}{@{\extracolsep{\fill}\hspace{3pt}}cccccccccc@{\hspace{3pt}}}
\toprule
Method & Type & Camera & Robot & Language & Light
& Background & Noise & Layout & Avg. $\uparrow$ \\
\midrule

$\pi_0$\citep{black2025pi0}  & VLA
& 13.8 & 6.0 & 58.8 & 85.0
& 81.4 & 79.0 & 68.9 & 53.6 \\
OpenVLA-OFT\citep{kim2025fine}  & VLA
& 56.4 & 31.9 & 79.5 & 88.7
& 93.3 & 75.8 & 74.2 & 69.6 \\
StarVLA\citep{community2026starvla}  & VLA
& 52.5 & 49.8 & 88.5 & 95.7
& 95.7 & 73.0 & 76.9 & 74.1 \\
ABot-M0\citep{yang2026abot}  & VLA
& 60.4 & 67.9 & 86.4 & 96.2
& 91.6 & 86.4 & 82.6 & 80.5 \\
$\pi_{0.5}$\citep{pi05}  & VLA
& 78.4 & 73.6 & 80.8 & 96.2
& 94.1 & 89.0 & 84.5 & 84.4 \\
ACoT-VLA\citep{zhong2026acot}  & VLA
& 72.6 & 82.6 & 87.5 & 97.7
& 96.5 & 87.8 & \textbf{88.1} & 86.6 \\
Qwen-RobotManip\citep{qwenrobotmanip}  & VLA
& \textbf{87.2} & 75.5 & 85.6 & 96.6
& \textbf{97.7} & \textbf{97.7} & 87.3 & \textbf{89.0} \\

\midrule

Fast-WAM\citep{yuan2026fast}  & WAM
& 16.4 & 44.5 & 68.9 & 78.2
& 53.7 & 37.7 & 60.7 & 51.5 \\
\textbf{OpenWAM-$\alpha$}\citep{openwam}  & WAM
& 33.8 & 76.1 & 88.0 & 97.0
& 87.1 & 39.8 & 77.5 & 69.2 \\
Being-H0.7\citep{luo2026beingh07}  & WAM
& -- & -- & -- & -- & -- & -- & -- & 82.1 \\
Cosmos-Policy\citep{kim2026cosmos} & WAM
& 75.8 & 63.3 & 81.7 & 96.5
& 88.9 & 92.7 & 82.2 & 82.2 \\
ImageWAM\citep{zhang2026imagewam}  & WAM
& 80.8 & 50.3 & \textbf{91.4} & \textbf{98.1}
& 85.5 & 93.8 & 80.5 & 83.1 \\
ABot-M0.5\citep{chen2026abot}  & WAM
& 70.5 & \textbf{87.4} & 88.6 & 94.0
& 89.7 & 75.5 & 85.2 & 83.4 \\

\midrule

\textbf{OpenWAM + OpenLAM} & WAM
& 37.1 & 82.3 & 88.0 & 97.4
& 90.4 & 39.9 & 76.9 & 71.0 \\

\bottomrule
\end{tabular*}
\end{table}

On LIBERO-Plus (Table~\ref{pub-plus}), OpenWAM + \textbf{OpenLAM}
achieves an average success rate of 71.0\%, outperforming
OpenWAM-$\alpha$ by 1.8 percentage points. The largest improvement
occurs under variations in robot initial states (+6.2 points),
followed by changes in camera viewpoints and background textures
(+3.3 points each). These gains suggest that latent action
supervision improves robustness to variations in initial robot
configurations and visual context. 

\FloatBarrier
\topic{Evaluation results on LIBERO-Pro and LIBERO-OOD.}Following VPP2~\citep{vpp2}, we fine-tune the policy
exclusively on the four standard LIBERO suites and evaluate
them on LIBERO-Pro~\citep{liberopro} and LIBERO-OOD without
additional training.
LIBERO-Pro tests generalization to object position swaps
and instruction redirection, while LIBERO-OOD evaluates
compositional generalization to unseen combinations of
familiar objects, layouts, and goals.

On LIBERO-Pro and LIBERO-OOD (Table~\ref{vpp2-ood}),
OpenWAM + \textbf{OpenLAM} improves overall success rates by
0.75 and 4.7 percentage points, respectively, while achieving
a 99.4\% success rate on LIBERO-ID (Table~\ref{pub-lib}).
On LIBERO-Pro, the improvement is driven by a 3.0-point gain
under position perturbations. On LIBERO-OOD, the most substantial
gain occurs on the Goal suite, where success increases from
34.8\% to 50.8\%. These results suggest that latent action
supervision particularly benefits generalization to novel
goal compositions.

\label{sec:vpp2}
\begin{table}[!htbp]
\centering
\small
\setlength{\tabcolsep}{2pt}
\renewcommand{\arraystretch}{1.13}
\caption{\textbf{LIBERO-Pro and LIBERO-OOD.}
On LIBERO-Pro, OpenWAM and OpenWAM + OpenLAM succeed in 183 and 189 of the same 800 trials, respectively.
On LIBERO-OOD, we evaluate both policies at training
step 10{,}690 on the same 4{,}500 episodes. Dashes indicate unavailable scores.}
\label{vpp2-ood}
\begin{tabular*}{0.8\linewidth}{@{\extracolsep{\fill}}lccccccc@{}}
\toprule
& \multicolumn{3}{c}{\textbf{LIBERO-Pro}}
& \multicolumn{4}{c}{\textbf{LIBERO-OOD}} \\
\cmidrule(lr){2-4}\cmidrule(l){5-8}
\textbf{Method}
& \textbf{Position} & \textbf{Task} & \textbf{Overall}
& \textbf{Spatial} & \textbf{Object} & \textbf{Goal} & \textbf{Overall} \\
\midrule

$\pi_0$\citep{black2025pi0} 
& 0.5 & 0.0 & 0.3
& 0.7 & 0.3 & 4.3 & 1.7 \\
MolmoAct\citep{lee2026molmoact} 
& 1.5 & 1.5 & 1.5
& -- & -- & -- & -- \\
X-VLA\citep{zheng2026xvla} 
& 0.8 & 6.8 & 3.8
& -- & -- & -- & -- \\
AtomVLA\citep{sun2026atomvla} 
& 7.3 & 5.3 & 6.3
& -- & -- & -- & -- \\
$\pi_{0.5}$\citep{pi05} 
& 20.8 & 1.3 & 11.0
& \textbf{36.7} & \textbf{2.3} & 41.7 & \textbf{26.8} \\

\midrule

DiT4DiT\citep{ma2026dit4dit} 
& -- & -- & --
& 9.0 & 0.0 & 10.3 & 6.4 \\
Fast-WAM\citep{yuan2026fast} 
& -- & -- & --
& 12.7 & 0.0 & 15.7 & 9.4 \\
Cosmos-Policy\citep{kim2026cosmos} 
& -- & -- & --
& 30.7 & 0.3 & 0.7 & 10.5 \\
\midrule

\textbf{OpenWAM}\citep{openwam}
& 21.8 & \textbf{24.0} & 22.9
& 12.1 & 0.5 & 34.8 & 15.8 \\
\textbf{OpenWAM + OpenLAM}
& \textbf{24.8} & 22.5 & \textbf{23.6}
& 8.5 & \textbf{2.3} & \textbf{50.8} & 20.5 \\

\bottomrule
\end{tabular*}
\end{table}

\subsubsection{Evaluation results on RoboTwin}
We further investigate whether the benefits of latent
action supervision extend to bimanual manipulation
under environmental variations using
RoboTwin~2.0~\citep{robotwin2}.
The Clean2Random protocol tests the same policy on clean and randomized environments after training on clean demonstrations. We use Clean2Random for the OpenWAM comparison.

\begin{table}[!htbp]
\centering
\small
\setlength{\tabcolsep}{2pt}
\renewcommand{\arraystretch}{1.26}
\caption{\textbf{\href{https://github.com/OpenWAM-Official/OpenWAM/blob/main/benchmarks/robotwin/README.md\#4-results}{RoboTwin 2.0}.}
Clean2Random success rates (\%). GR00T-N1.7 scores follow the linked benchmark.
Qwen-RobotManip uses the base model~\citep[Table~5]{qwenrobotmanip}.
Bold indicates the highest score in each column.}
\label{pub-robotwin}
\begin{tabular*}{0.8\linewidth}{@{\extracolsep{\fill}\hspace{3pt}}ccccc@{\hspace{3pt}}}
\toprule
Method & Type & Clean & Randomized & Avg. $\uparrow$ \\
\midrule
\multicolumn{5}{c}{\itshape Clean2Random, trained on clean demonstrations only} \\
\addlinespace[1pt]

StarVLA\citep{community2026starvla}  & VLA & 46.5 & 3.2 & 24.9 \\
GR00T-N1.7\citep{nvidia2025gr00tn1}  & VLA & 43.6 & 20.7 & 32.2 \\
X-VLA\citep{zheng2026xvla}  & VLA & 68.0 & 20.9 & 44.5 \\
Spatial Forcing\citep{li2026spatial}  & VLA & 77.2 & 26.7 & 52.0 \\
ABot-M0\citep{yang2026abot}  & VLA & 70.7 & 36.0 & 53.4 \\
$\pi_{0.5}$\citep{pi05}  & VLA & 70.7 & 46.0 & 58.4 \\
GigaBrain-0.7\citep{team2026gigabrain}  & VLA & 66.8 & \textbf{67.9} & 67.4 \\
Qwen-RobotManip\citep{qwenrobotmanip} & VLA & 73.2 & 62.6 & 67.9 \\

\midrule

AHA-WAM\citep{cai2026aha}  & WAM & 64.3 & 3.2 & 33.8 \\
Fast-WAM \citep{yuan2026fast} & WAM & 77.8 & 1.9 & 39.9 \\
X-WAM \citep{guo2026unified} & WAM & 70.0 & 25.8 & 47.9 \\
4D-WAM\citep{yang20264dwam}  & WAM & 81.5 & 41.8 & 61.7 \\
\textbf{OpenWAM-$\alpha$}\citep{openwam}  & WAM & \textbf{89.4} & 48.7 & 69.0 \\

\midrule

\textbf{OpenWAM + OpenLAM} & WAM & 89.1 & 51.0 & \textbf{70.1} \\

\bottomrule
\end{tabular*}
\end{table}
\FloatBarrier
On RoboTwin~2.0 (Table~\ref{pub-robotwin}), OpenWAM +
\textbf{OpenLAM} achieves the highest average success rate
among the listed methods (70.1\%) under Clean2Random, surpassing
OpenWAM-$\alpha$ by 1.1 percentage points. While maintaining
comparable performance in clean environments (89.1\% vs.\ 89.4\%),
OpenLAM improves the success rate in randomized environments
from 48.7\% to 51.0\%.
These results suggest that latent action supervision enhances
the robustness of bimanual manipulation policies to unseen
environmental variations, when training exclusively on
clean demonstrations.
\subsubsection{Evaluation results on VLABench}

Finally, we evaluate language-conditioned manipulation
on VLABench~\citep{vlabench} to examine whether latent
action supervision improves task execution under
semantic and visual variations.

In the LARY evaluation~\citep{lary}, we use recorded
VLABench~\citep{vlabench} transitions to measure how
accurately robot actions can be decoded from OpenLAM
representations.
Here, we further investigate whether latent action
supervision improves OpenWAM's task success rate
in closed-loop interaction with the VLABench simulator.
\begin{table}[!htbp]
\centering
\small
\setlength{\tabcolsep}{2pt}
\renewcommand{\arraystretch}{1.18}
\caption{\textbf{\href{https://github.com/OpenWAM-Official/OpenWAM/blob/main/benchmarks/vlabench/README.md\#4-results}{Interactive VLABench}.}
Success rates (\%) on in-distribution tasks (ID),
new categories (Cat.), common sense (CS),
semantic instructions (Ins.) and new textures (Tex.).
The LoHo-Manip average is the published score of 0.39 expressed as a percentage.
Bold indicates the highest score in each column.}
\label{pub-vlabench}
\begin{tabular*}{\linewidth}{@{\extracolsep{\fill}\hspace{3pt}}cccccccc@{\hspace{3pt}}}
\toprule
Method & Type & ID & Cat. & CS & Ins. & Tex. & Avg. $\uparrow$ \\
\midrule

$\pi_0$\citep{black2025pi0}  & VLA
& 47.0 & 21.2 & 29.1 & 17.3 & 32.2 & 29.4 \\
LoHo-Manip\citep{liu2026lohomanip}  & VLA
& 54.0 & 23.0 & 36.0 & 42.0 & 39.0 & 39.0 \\
$\pi_{0.5}$\citep{pi05}  & VLA
& 65.4 & 38.2 & 43.9 & 48.2 & 44.9 & 48.1 \\
ERVLA\citep{sun2026revisiting}  & VLA
& 69.7 & 47.0 & 44.0 & 58.0 & 47.4 & 53.2 \\
Xiaomi-Robotics-1\citep{team2026xiaomi}  & VLA
& 75.6 & \textbf{53.0} & 48.4 & 55.8 & \textbf{62.6} & 59.1 \\

\midrule

Bridge-WA\citep{bai2026bridge}  & WAM
& 78.0 & 23.0 & 51.1 & \textbf{67.0} & 45.0 & 52.8 \\
\textbf{OpenWAM-$\alpha$}\citep{openwam}  & WAM
& 83.4 & 38.1 & \textbf{58.0} & 53.8 & 61.4 & 58.9 \\

\midrule

\textbf{OpenWAM + OpenLAM} & WAM
& \textbf{85.2} & 42.0 & 55.6 & 65.2 & 58.6 & \textbf{61.3} \\

\bottomrule
\end{tabular*}
\end{table}

On Interactive VLABench (Table~\ref{pub-vlabench}), OpenWAM +
\textbf{OpenLAM} achieves the highest average success rate of
61.3\%, outperforming OpenWAM-$\alpha$ and Xiaomi-Robotics-1
by 2.4 and 2.2 percentage points, respectively. The largest
improvement over OpenWAM-$\alpha$ occurs on semantic instructions,
where success increases from 53.8\% to 65.2\%, followed by gains
of 3.9 points on new categories and 1.8 points on
in-distribution tasks. These results suggest that latent action
supervision facilitates the grounding of complex language
instructions in executable manipulation behaviors.

\Needspace{6\baselineskip}
\subsection{VLA evaluation on real robots}
To investigate whether latent action supervision also
benefits vision-language-action (VLA) models without
video prediction in real world, we integrate OpenLAM into
\piFive{}~\citep{pi05} following the adaptation
architecture described in Section~\ref{sec:adapt-pi05}.
We compare both policies on the YAM and Piper platforms
to evaluate manipulation performance in standard scenes
and generalization to out-of-distribution (OOD) scenes.
\label{sec:eval-pi05}

\subsubsection{Manipulation in standard scenes}
\label{real-section}\label{sec:yam-real}\label{sec:piper-ood}

Across the YAM and Piper tasks shown in Figure~\ref{real-task-sequences}, \piFive{} succeeds in 65 of 120 trials (54.2\%) and \piFive{} + \textbf{OpenLAM} in 94 of 120 (78.3\%), a difference of 24.2 percentage points (Figure~\ref{real-platform-figure}). The largest gain occurs on tube insertion (25\% to 80\%), while both policies achieve 85\% on plug insertion.

The two insertion tasks also inform our choice of projection and loss weight (Section~\ref{sec:pi05-ablation}). On the remaining tasks shown, average success increases from 53.8\% to 76.3\%. The largest gains in this group occur on block stacking (+35 points) and pen capping (+30 points). Both tasks require precise alignment across successive steps. An off-center block can destabilize the next placement, and the grippers must seat the cap on the pen before releasing it into the holder.
\par\smallskip
\noindent\begin{minipage}{\linewidth}
\centering
\captionsetup{type=figure}
\includegraphics[page=2,width=\linewidth]{figures/gripper_standard_v46.pdf}
\caption{\textbf{Standard scenes.} Each policy ran 20 trials per task. The average gives equal weight to the tasks shown. We compute differences in percentage points (pp) before rounding.}
\label{real-platform-figure}\label{fig:piper-stacking}
\end{minipage}\par

\par\smallskip
\noindent\begin{minipage}{\linewidth}
\centering
\captionsetup{type=figure}
\includegraphics[page=1,width=\linewidth]{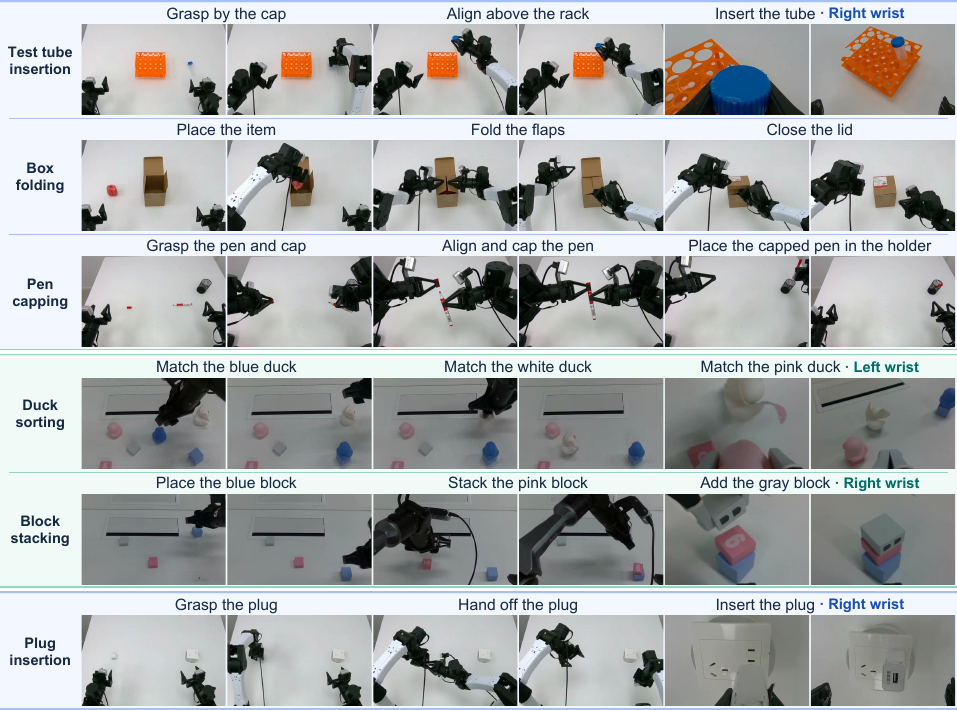}
\caption{\textbf{Gripper manipulation.} Each pair shows one stage. Unmarked views are overhead. Appendix~\ref{app:yam-execution} details training settings, success criteria and the 1{,}000-second limit per Piper trial.}
\label{real-task-sequences}
\end{minipage}\par
\smallskip

\subsubsection{Out-of-distribution scenes}
\label{sec:robot-ood}

\begin{figure}[!ht]
\centering
\includegraphics[page=3,width=\linewidth]{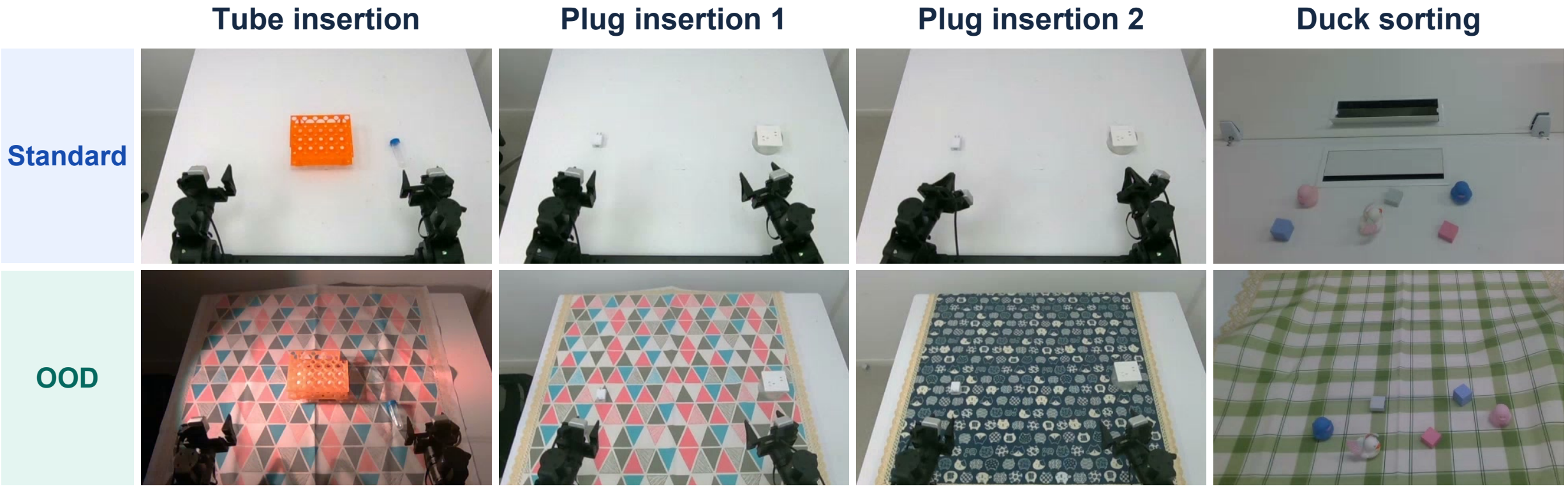}
\caption{\textbf{Standard and OOD scenes.} Tube insertion and plug insertion (OOD 1) use the
triangular pattern, plug insertion (OOD 2) the cat
print, and duck sorting the green checks.
Tube insertion additionally uses a single yellow
lamp in place of the standard ambient lighting.
Initial poses and surface friction may also vary.}
\label{real-ood}
\end{figure}

\begin{figure}[!ht]
\centering
\includegraphics[width=\linewidth]{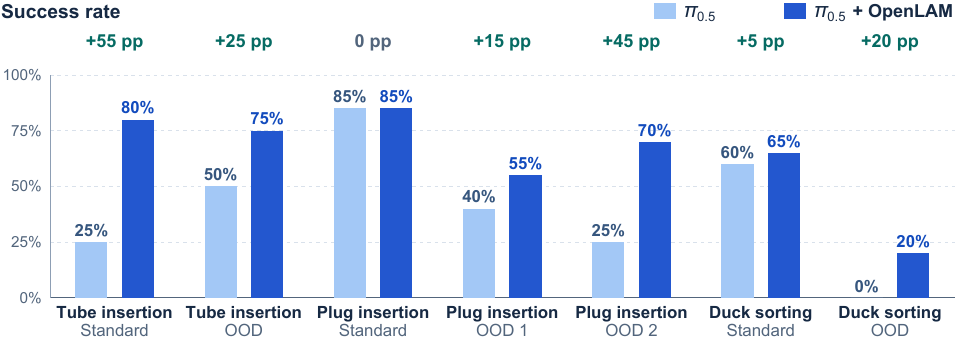}
\caption{\textbf{Success under scene changes.} Figure~\ref{real-ood} shows the corresponding scenes. For plug insertion, OOD~1 uses the triangular pattern and OOD~2 the cat print. We run 20 trials per policy per OOD scene. Standard rates come from Figure~\ref{real-platform-figure}. We average the two plug conditions first, then weight the three tasks equally.}
\label{fig:yam_real_world}\label{real-core}
\end{figure}

We keep the task goals fixed and change the work surface for tube insertion, plug insertion, and duck sorting (Figure~\ref{real-ood}). For tube insertion, we also change the lighting. Across these three tasks, \piFive{} + \textbf{OpenLAM} raises average success from 56.7\% to 76.7\% in standard scenes and from 27.5\% to 52.5\% in OOD scenes (Figure~\ref{real-core}).

\FloatBarrier
On plug insertion, both policies achieve 85\% in the standard scene. OpenLAM raises success from 40\% to 55\% on the triangular pattern and from 25\% to 70\% on the cat print. On tube insertion, the gain narrows from 55 to 25 percentage points. Duck sorting remains challenging for both policies (0\% vs.\ 20\%).

The advantage across all four OOD scenes suggests that latent action supervision helps VLA policies transfer manipulation skills across changes in the work surface and lighting.

\FloatBarrier

\subsection{Dexterous hand evaluation}
\label{sec:wuji-real}

Following the approach described in
Section~\ref{sec:adapt-dexterous}, we adapt OpenWAM
to different hand embodiments to investigate whether
latent action supervision improves dexterous manipulation.
We evaluate OpenWAM with and without OpenLAM on seven
simulated hands in DexJoCo-X~\citep{jiang2026dexjoco}
and on the physical Wuji platform.

\topic{DexJoCo-X.}
We evaluate six manipulation tasks across seven
simulated dexterous hands.
As shown in Table~\ref{tab:dexterity},
OpenWAM + \textbf{OpenLAM} achieves the highest average
success rate of 71.67\% among the evaluated methods,
compared with 70.95\% for OpenWAM.
Performance improves on Hammer, Bucket, and Hanoi,
with the largest gain of 8.57 percentage points on
Bucket.

Overall, latent action supervision yields a modest
improvement in average success rate, with gains
varying across tasks.

\begin{table}[!htbp]
\centering
\small
\setlength{\tabcolsep}{2pt}
\renewcommand{\arraystretch}{1.14}
\caption{\textbf{Dexterous manipulation in simulation.} DexJoCo-X success rates (\%) average over seven hands. The first four rows use rounded per-hand scores from \citet[Table~I]{jiang2026dexjoco} ($3\times50$ trials per hand and task). Both OpenWAM rows use 20. The three Being-H0.5~\citep{luo2026beingh05} rows vary the action representation.}
\label{tab:dexterity}
\begin{tabular*}{\linewidth}
{@{\extracolsep{\fill}\hspace{3pt}}lccccccc@{\hspace{3pt}}}
\toprule
\multicolumn{8}{c}{\textit{DexJoCo-X simulation}}\\
\cmidrule(lr){1-8}
Method & Microwave & Photo & Unlock & Hammer & Bucket & Hanoi & Average \\
\midrule

$\pi_{0.5}$  + Ego-Pi\citep{kim2026egopi}  (Native)
& 37.57 & 19.71 & 12.29 & 32.71 & 47.57 & 14.00 & 27.31 \\

Being-H0.5  (DexLatent)
& 28.57 & 40.00 & 8.14 & 36.43 & 73.00 & 12.29 & 33.07 \\

Being-H0.5 (Native)
& 36.00 & 51.43 & 22.57 & 57.14 & 77.43 & 37.14 & 46.95 \\

Being-H0.5  (FAAS)
& 33.86 & 56.71 & 32.29 & 52.14 & 80.00 & 31.00 & 47.67 \\

\midrule
\textbf{OpenWAM}
& \best{75.00} & \best{75.00} & \best{55.71} & 61.43
& 87.86 & 70.71 & 70.95 \\

\textbf{OpenWAM + OpenLAM}
& 67.86 & 69.29 & 54.29 & \best{65.71}
& \best{96.43} & \best{76.43} & \best{71.67} \\

\bottomrule
\end{tabular*}
\end{table}

\begin{figure}[!htbp]
\centering
\includegraphics[page=2,width=\linewidth]
{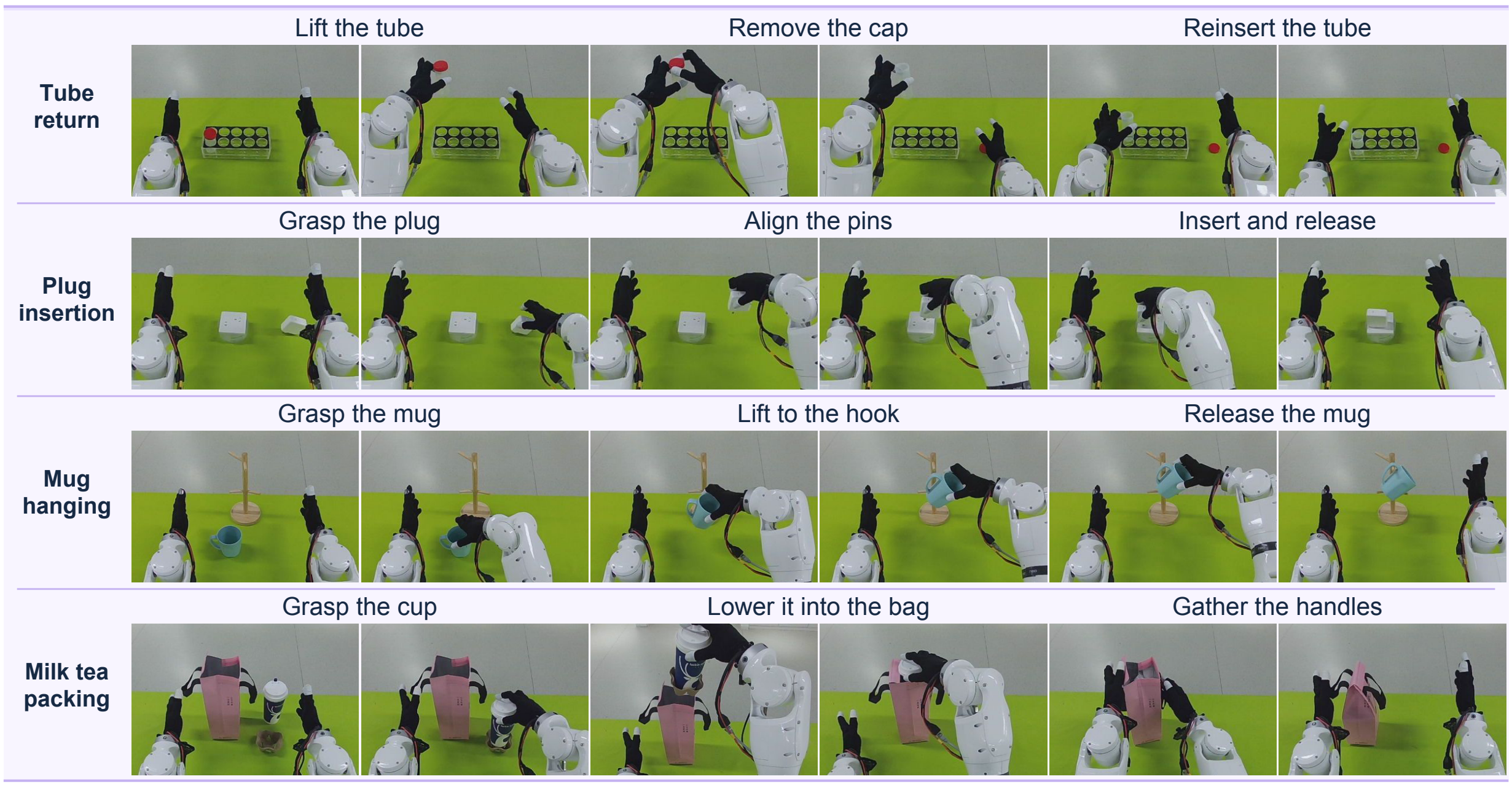}
\caption{\textbf{Dexterous manipulation on Wuji.}
Example sequences for tube return, plug insertion,
mug hanging, and milk tea packing.}
\label{real-wuji-sequences}
\end{figure}

\begin{figure}[!htbp]
\centering
\includegraphics[width=0.66\linewidth]{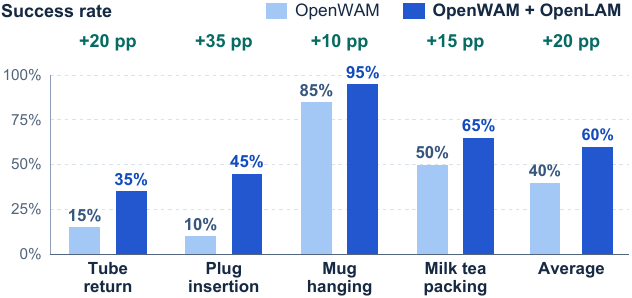}
\caption{\textbf{Success rates on Wuji.} We run 20 trials per task and policy.
Gaps are in percentage points (pp).
OpenLAM adds latent action supervision and changes attention from mutual to modality-causal (Section~\ref{sec:adapt-openwam}).}
\label{real-wuji-rates}
\end{figure}

\topic{Physical manipulation.}
To assess whether these benefits extend to physical
manipulation, we evaluate both policies on four
real-world tasks using Wuji dexterous hands
(Figure~\ref{real-wuji-sequences}).
OpenWAM + \textbf{OpenLAM} improves performance
across all four tasks, raising the average success
rate from 40\% to 60\%
(Figure~\ref{real-wuji-rates}).

\FloatBarrier

On Wuji, the largest gains occur on plug insertion (+35 points)
and tube return (+20 points). Both require the hand
to maintain a stable grasp while guiding the object
into a narrow opening. This pattern suggests that
motion cues between sampled video frames may help
coordinate grasp and alignment.

Taken together, the simulation and real-world results
suggest that OpenLAM provides a shared motion
representation across diverse hand embodiments.
Despite differences in joint configurations, actuation
mechanisms, and action spaces, the same latent action
supervision can be applied across seven simulated hand
models and the physical Wuji platform.
These findings highlight the potential of OpenLAM
to facilitate cross-embodiment transfer by capturing
motion patterns shared across different dexterous hands.
\Needspace{6\baselineskip}
\subsection{Ablation studies}
\label{abl-section}
\subsubsection{Adapting OpenWAM on DexJoCo-X}
\label{sec:dex-ablation}

\begin{figure}[!htbp]
\centering
\graphicspath{{draw/ablation/dexjoco/export/}{../draw/ablation/dexjoco/export/}%
              {review/draw/ablation/dexjoco/export/}{figures/}}
\includegraphics[width=\linewidth]{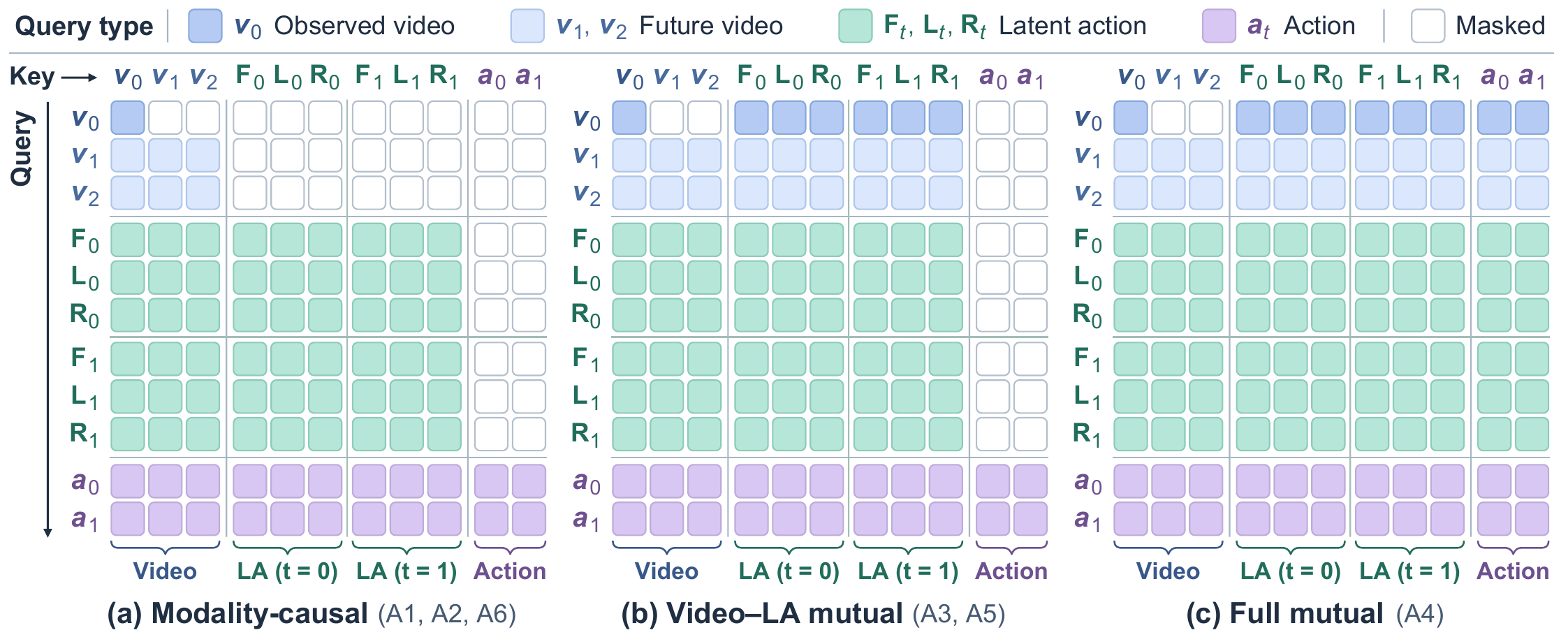}
\caption{\textbf{Joint attention masks on DexJoCo-X.}
Allowed query--key pairs are colored by query type, and white cells are masked. Each $v_i$ groups the spatial tokens of one latent frame. Here $v_0$ cannot attend directly to $v_1$ or $v_2$, while LA tokens attend across views and time. For the first two of the 32 action steps, we show the front ($\mathrm{F}_t$), left-wrist ($\mathrm{L}_t$) and right-wrist ($\mathrm{R}_t$) LA tokens and the action token $a_t$.}
\label{abl-attn}
\end{figure}

We study six variants of the OpenLAM interface to OpenWAM on DexJoCo-X.
Before encoding each video frame, we tile the front view above the two wrist views. The LA branch uses one token per view at each action step, with view-specific input and output projections.
We vary the joint attention mask (Figure~\ref{abl-attn}), the LA branch width, and the LA loss weight $\lambda$ in Eq.~\eqref{eq:openwam-la-objective}.
We define the LA width as the hidden dimension of the LA transformer branch. Each view has its own linear projections that map the original \(7\times1024\)-dimensional features to the branch width (2048 or 4096) and back to the original space for velocity prediction. The joint attention dimension remains fixed at 3072 in both settings.
We train all six LA variants for 10{,}000 updates with the same OpenLAM labels and a global batch size of 512.

\begin{table}[!htbp]
\centering
\small
\setlength{\tabcolsep}{1.5pt}
\renewcommand{\arraystretch}{1.10}
\setlength{\abovecaptionskip}{0pt}
\caption{\textbf{OpenWAM ablations on DexJoCo-X.}
A1--A6 follow the numbering in Figure~\ref{abl-attn}. The mean
gives each task equal weight. Bold marks column maxima, including ties.}
\label{tab:dex-ablation}
\smallskip
\begin{tabular*}{\linewidth}{@{\extracolsep{\fill}}lcccccccccc@{}}
\toprule
\multicolumn{4}{c}{Policy configuration} & \multicolumn{7}{c}{Success rate (\%)} \\
\cmidrule(lr){1-4}\cmidrule(lr){5-11}
Setting & LA width & Attention mask & $\lambda$ & Microwave & Photo & Unlock & Hammer & Bucket & Hanoi & Average \\
\midrule
A1 & 2048 & Modality-causal & 0.1 & 66.43 & 68.57 & 50.71 & 60.71 & 88.57 & \best{76.43} & 68.57 \\
A2 (main) & 4096 & Modality-causal & 0.1 & \best{67.86} & \best{69.29} & 54.29 & \best{65.71} & \best{96.43} & \best{76.43} & \best{71.67} \\
A3 & 4096 & Video--LA mutual & 0.1 & 60.71 & 65.71 & \best{59.29} & 63.57 & 87.14 & 67.14 & 67.26 \\
A4 & 4096 & Full mutual & 0.1 & 61.43 & 66.43 & 52.86 & 57.14 & 95.00 & 67.86 & 66.79 \\
\midrule
A5 & 4096 & Video--LA mutual & 1.0 & 62.86 & 67.14 & 47.86 & 65.00 & 84.29 & 72.14 & 66.55 \\
A6 & 4096 & Modality-causal & 1.0 & 67.14 & \best{69.29} & 50.71 & 65.00 & 88.57 & 75.71 & 69.40 \\
\bottomrule
\end{tabular*}
\end{table}

\topic{Main result.}
As shown in Table~\ref{tab:dex-ablation}, A2 achieves the highest
mean success rate of 71.67\% across the six configurations,
ranking first or tying for first on five of the six tasks.
A2 combines a 4096-dimensional LA branch with modality-causal
attention and a loss weight of $\lambda=0.1$. We adopt this
configuration as our default across all simulation benchmarks.

\topic{Width and attention.}
With modality-causal attention and $\lambda=0.1$, widening the
LA branch from 2048 to 4096 raises mean success from 68.57\% (A1)
to 71.67\% (A2), with the largest gain on Bucket (+7.86 percentage
points). At the same width and loss weight, letting video tokens
attend to LA tokens lowers mean success to 67.26\% (A3), and full
mutual attention lowers it further to 66.79\% (A4). These results
suggest that keeping the information flow directional, from video
to latent actions and then to robot actions, supports more
effective policy learning.

\topic{Loss weight.}
Raising $\lambda$ from 0.1 to 1.0 reduces mean success under both
attention masks: from 71.67\% to 69.40\% with modality-causal
attention (A2 vs.\ A6), and from 67.26\% to 66.55\% with
Video--LA mutual attention (A3 vs.\ A5). The consistency of this
trend suggests that a moderate weight on latent action supervision
strikes a better balance between learning latent action
representations and optimizing downstream control.

\subsubsection{Ablations on \texorpdfstring{\piFive{}}{pi 0.5} adaptation}
\label{sec:pi05-ablation}

\begin{figure}[!htbp]
\centering
\begingroup
\sffamily
\definecolor{pInk}{HTML}{304057}
\definecolor{pBlue}{HTML}{286FAB}
\definecolor{pGreen}{HTML}{23805A}
\definecolor{pPurple}{HTML}{9055AE}
\definecolor{pShared}{HTML}{637184}
\definecolor{pBlueMark}{HTML}{56ADF0}
\definecolor{pGreenMark}{HTML}{52C795}
\definecolor{pPurpleMark}{HTML}{BA87DF}
\definecolor{pSharedMark}{HTML}{92A0B2}
\def\pView#1#2#3#4{%
  \begin{scope}[shift={(#1,0)}]
    \node[cam,text=#2,anchor=base] at (0,24.1) {#4};
    \foreach \k in {-3,...,3}
      \path[fill=#2Mark!68!white,rounded corners=.7bp] ({7*\k-3},29.1) rectangle ++(6,6.3);
    \path[fill=#2Mark!61!white,rounded corners=1bp] (-4.3,88.5) rectangle (4.3,97.1);
    \node[anchor=west,text=#2,math] at (7.8,92.8) {\scalebox{.8}{$z_t^{(#3)}$}};
  \end{scope}}
\def\pLayer#1#2#3{%
  \begin{scope}[shift={(#1,62)}]
    \foreach \i in {-15,-5,5,15}
      \foreach \j in {-11,0,11}
        \draw[#2Mark!68!white,line width=.44bp] (\i,-8.4) -- (\j,8.4);
    \foreach \i in {-15,-5,5,15}
      \draw[draw=#2Mark!94!white,fill=#2Mark!15!white,line width=.68bp] (\i,-8.4) circle (2.35bp);
    \foreach \j in {-11,0,11}
      \fill[#2Mark!95!white] (\j,8.4) circle (2.5bp);
    \node[math,anchor=west,text=#2] at (21.5,0) {\scalebox{.8}{$#3$}};
  \end{scope}}
\resizebox{\linewidth}{!}{%
\begin{tikzpicture}[x=1bp,y=-1bp,inner sep=0pt,outer sep=0pt,text=pInk,
    cam/.style={font=\fontsize{8.5bp}{10bp}\selectfont\bfseries},
    head/.style={font=\fontsize{10bp}{12bp}\selectfont\bfseries},
    math/.style={font=\fontsize{10}{12}\selectfont},
    flow/.style={draw=#1Mark!83!white,line width=.63bp,-{Stealth[length=3.15bp,width=3.05bp]}}]
\path[use as bounding box] (0,0) rectangle (459.2,99.5);
\foreach \off/\heading in {108/{(a)~~Shared projection},351.2/{(b)~~Independent projections}} {
  \begin{scope}[shift={(\off,0)}]
    \node[head] at (0,6.5) {\heading};
    \pView{-70}{pBlue}{O}{Overhead}
    \pView{0}{pGreen}{R}{Right wrist}
    \pView{70}{pPurple}{L}{Left wrist}
  \end{scope}
}
\begin{scope}[shift={(108,0)}]
  \foreach \cx/\port/\cc in {-70/-14/pBlue,0/0/pGreen,70/14/pPurple} {
    \draw[flow=\cc] (\cx,37.6) .. controls (\cx,44.6) and (\port,41.8) .. (\port,49);
    \draw[flow=\cc] ({\port*11/14},75) .. controls ({\port*11/14},82.2) and (\cx,79.4) .. (\cx,86.4);
  }
  \pLayer{0}{pShared}{G}
\end{scope}
\begin{scope}[shift={(351.2,0)}]
  \foreach \cx/\cc/\channel in {-70/pBlue/O,0/pGreen/R,70/pPurple/L} {
    \draw[flow=\cc] (\cx,37.6) -- (\cx,49);
    \pLayer{\cx}{\cc}{G_{\channel}}
    \draw[flow=\cc] (\cx,75) -- (\cx,86.4);
  }
\end{scope}
\end{tikzpicture}}%
\endgroup
\caption{\textbf{Shared and independent target projections.} At each step, we concatenate seven 1{,}024-dimensional slots per view and project them to 2{,}048 dimensions. We use (a) one linear map for all views or (b) three maps initialized identically. The latter adds 29.4 million parameters. The LA input and output heads remain view-specific in both cases.}
\label{fig:yam-projection-ablation}
\end{figure}
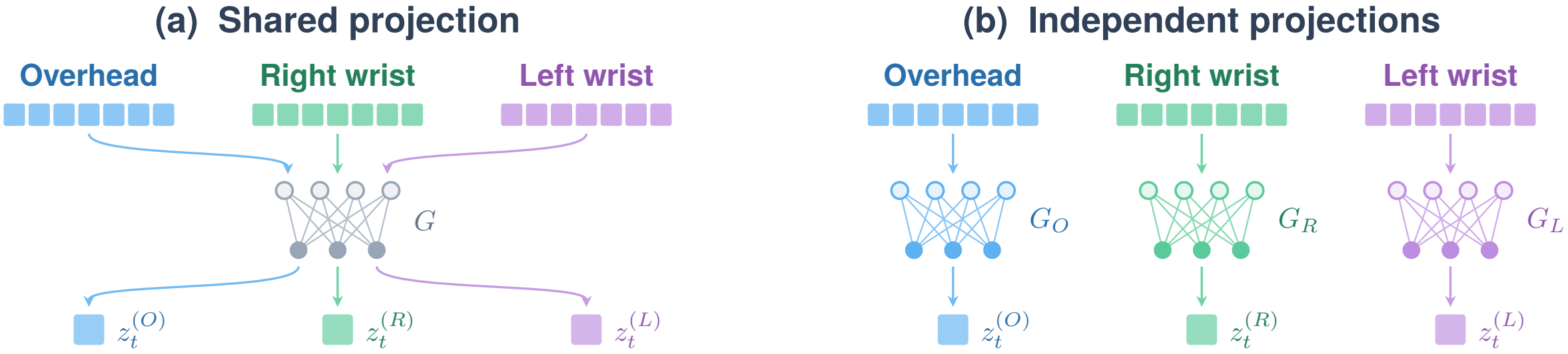

We further investigate how the weight on latent action supervision interacts with the projection scheme in \piFive{}. Since the wrist cameras move with the grippers, the same action induces different motion patterns in the wrist and overhead views. We therefore compare shared and independent target projections (Figure~\ref{fig:yam-projection-ablation}) at three values of $\lambda$ in Eq.~\eqref{eq:pi05-la-objective}. We evaluate all six configurations on both insertion tasks after 3{,}000 updates on YAM with modality-causal attention.

\begin{table}[!htbp]
\centering
\small
\setlength{\tabcolsep}{2pt}
\renewcommand{\arraystretch}{1.14}
\caption{\textbf{Ablations on \piFive{} adaptation.} B0 is \piFive{} alone. B1--B6 add OpenLAM. B0 and B2 correspond to the insertion results in Figure~\ref{real-platform-figure}. Min.\ is the lower of the two success rates. Bold marks column maxima.}
\label{tab:yam-projection-ablation}
\begin{tabular*}{0.9\linewidth}{@{\extracolsep{\fill}\hspace{4pt}}lcccccc@{\hspace{4pt}}}
\toprule
\multicolumn{3}{c}{Policy configuration} & \multicolumn{4}{c}{Success rate (20 trials per task)} \\
\cmidrule(lr){1-3}\cmidrule(lr){4-7}
Setting & Projection & $\lambda$ & Tube insertion & Plug insertion & Min. & Average $\uparrow$ \\
\midrule
B0 & --- & --- & 25\% & 85\% & 25\% & 55.0\% \\
\midrule
B1 & Shared & 0.1 & 40\% & \best{90\%} & 40\% & 65.0\% \\
B2 (main) & Independent & 0.1 & 80\% & 85\% & \best{80\%} & \best{82.5\%} \\
\midrule
B3 & Shared & 0.5 & 75\% & 45\% & 45\% & 60.0\% \\
B4 & Independent & 0.5 & 40\% & 65\% & 40\% & 52.5\% \\
\midrule
B5 & Shared & 1.0 & 80\% & 70\% & 70\% & 75.0\% \\
B6 & Independent & 1.0 & \best{90\%} & 50\% & 50\% & 70.0\% \\
\bottomrule
\end{tabular*}
\end{table}

As shown in Table~\ref{tab:yam-projection-ablation}, independent projections improve average success by 17.5 percentage points at $\lambda=0.1$ (B1 vs.\ B2), while shared projections perform better at both higher weights (B3 vs.\ B4 and B5 vs.\ B6). B2 matches the best shared configuration (B5) on tube insertion at 80\% and improves plug insertion from 70\% to 85\%. Increasing $\lambda$ to 1.0 with independent projections (B6) further improves tube insertion to 90\% but reduces plug insertion to 50\%. These results suggest that a moderate loss weight allows the shared action expert to benefit from view-specific motion cues across both tasks. We adopt \textbf{independent projections with $\lambda=0.1$} (B2), the only setting to reach at least 80\% on both tasks and the best on average (82.5\%).
\FloatBarrier

\Needspace{6\baselineskip}
\section{Related Work}
\label{sec:related-work}

\subsection{Latent Action Models}
\label{sec:related-lam}

Latent action models (LAMs) draw on inverse dynamics and representation
learning~\citep{pathak2017curiosity,oord2017neural} to infer actions from video
without action annotations. They typically reconstruct future frames from
current observations and compact representations of visual
transitions~\citep{genie,lapa,adaworld,gao2026dreamdojo}. A key challenge is to
distinguish controllable motion from unrelated changes in the
scene~\citep{zhang2026latent,lary,lee2026why}. To this end, recent work explores
contrastive alignment, cross-view reconstruction and consistency, representation
disentanglement, and visual feature
differences~\citep{zhang2026clap,lee2026mvplam,wan2026mucola,zhang2026dila,cui2026dola}.
Other approaches impose geometric and temporal
constraints~\citep{li2026rotvla,alam,tang2026dlam} or use pretrained video
models and shared action decoders to improve transfer across environments and
embodiments~\citep{kim2026dreamx,jiang2026o2laf,lu2026laxe}. In video prediction, learned registers can carry motion information between
inverse and forward dynamics within a shared pretrained
transformer~\citep{li2026world}. Latent actions inferred from adjacent frames
can also guide recurrent prediction of future visual
features~\citep{praveen2026relap}. For policy learning, flow matching can
help preserve multimodal latent action distributions~\citep{lyu2026lafp}. We
study how model size (1B to 14B), pretraining duration, and representation
design affect latent action quality and real-world robot control.

\subsection{World Models}
\label{sec:related-wm}

World models support planning and policy learning by predicting future states
from current observations and actions~\citep{ha2018world,hafner2020dreamer}.
Advances in video generation have made simulations of physical interactions more
realistic and controllable~\citep{genie,wan22,adaworld,gao2026dreamdojo,onela}.
However, scarce action labels and diverse control interfaces make it difficult
to scale action-conditioned world models. Latent actions provide a common
conditioning space that helps models adapt to new embodiments and control
interfaces in manipulation and
navigation~\citep{huang2026lacwm,zhao2026rynnworld,nie2026opennwm}. In visual
navigation, for example, relative transitions can be composed across successive
viewpoints~\citep{zhou2026learning}. World models can learn latent actions and dynamics jointly from unlabeled video
or alternate between learning forward and inverse dynamics from state
sequences~\citep{wang2026colaworld,garrido2026wild,qiu2026swirl}. With labeled
data, models can combine action supervision with feature prediction conditioned
on short action sequences~\citep{yang2026roll}. The choice of representation also shapes what can be transferred. Some
approaches assign separate latent actions to different scene factors or derive
them from changes in visual features~\citep{wang2026flam,zhang2026rlawm}.
Separating motion from appearance makes it easier to control video generation
and transfer motion across
scenes~\citep{jiang2026olafworld,zhang2026dila,kim2026dreamx,zhao2026rynnworld}.
Distinguishing body motion from camera motion further helps adapt movements to a
new scene and embodiment~\citep{lv2026mobridge}. We use latent actions both to
condition a pretrained video model~\citep{wan22} and to provide auxiliary motion
supervision. We evaluate how well this supports native-command prediction and
cross-scene motion transfer across domains.

\subsection{World Action Models}
\label{sec:related-wam}

Early work on visual planning used predicted observations to evaluate candidate
actions or recover executable commands from video
plans~\citep{finn2017foresight,du2023unipi}. World action models (WAMs) combine
visual dynamics modeling and robot action generation in a single
architecture~\citep{bi2026motus,ma2026dit4dit,li2026causal,chen2026abot,luo2026beingh07,openwam,guo2026cuebridge}.
Some studies explore intermediate visual features, spatiotemporal
representations, and multiple prediction horizons to improve
control~\citep{yang20264dwam,guo2026unified,bai2026bridge,wang2026hilowam}.
Others vary how the model predicts the future to improve inference
efficiency~\citep{zhang2026imagewam,yuan2026fast,vpp2}. To model how actions change the scene, some WAMs use feature differences or
learned latent actions as additional
supervision~\citep{wla3,zhang2026diffwam,wang2026memewam,xie2026drawam}. Latent
actions predicted alongside future observations can also be decoded into
robot-specific control sequences~\citep{routray2026vipra}. Since a robot may
execute several commands between sampled video frames, we add a dedicated latent
action stream to a WAM~\citep{openwam}. This allows us to supervise motion in
each view at every control step.

\subsection{Vision-Language-Action Models}
\label{sec:related-vla}

Vision-language-action (VLA) models extend the semantic understanding of
pretrained vision-language models to embodied
control~\citep{brohan2022rt,driess2023palme,zitkovich2023rt2,openvla}.
Large-scale training on diverse robot demonstrations improves
language-conditioned manipulation and generalization across
embodiments~\citep{o2024open,black2025pi0,pi05,zheng2026xvla,team2026xiaomi,qwenrobotmanip}.
Recent work explores richer action representations, spatial reasoning,
intermediate planning, and active
perception~\citep{yang2026abot,li2026spatial,lee2026molmoact,zhong2026acot,sun2026revisiting,liu2026lohomanip,you2026pogd}.
Some policies predict robot actions alongside one visual token per retained
camera view at each future step~\citep{tang2026one}. At deployment, retrieving
past actions and their observed effects can also guide a frozen
policy~\citep{chen2026zeva}. Latent action pretraining reduces the need for labeled demonstrations by
enabling VLA models to learn transferable skills from human and robot
videos~\citep{lapa,bu2025univla,chen2026villax,cai2026exe,zhao2026rynnvla,luo2026jala}.
Recent studies examine how to align latent actions with VLA features and how the
choice of supervision affects different tasks~\citep{liu2026lara,lin2026pixels}.
Some models jointly predict latent actions and executable
commands~\citep{li2026rotvla,alam,tang2026dlam,wla3} using motion
representations that span multiple time scales or remain consistent across
views~\citep{liang2026freshvla,lee2026gla}. We ask whether the same
representation used for world modeling and WAM adaptation can improve a VLA
policy~\citep{pi05} without video prediction. We test this in real-world
manipulation tasks as environmental conditions change.

\subsection{Dexterous Hand Manipulation}
\label{sec:related-dexterous}

Dexterous manipulation requires precise coordination of finger and wrist
movements. Early studies used reinforcement learning, human demonstrations, and
domain randomization to train dexterous
policies~\citep{rajeswaran2018dapg,andrychowicz2020dactyl}. More recently,
large-scale pretraining on egocentric video has helped transfer skills from
humans to robotic hands~\citep{banerjee2025hot3d,kim2026egopi,zheng2026egoscale,luo2026beingh05,zhao2026dexwam}.
Differences in hand morphology, degrees of freedom, and mechanical coupling
complicate this transfer. Prior work addresses these differences through
functionally aligned joint representations, shared latent action spaces, and
embodiment-specific decoders that translate common manipulation patterns into
joint trajectories~\citep{luo2026beingh05,jiang2026dexjoco,jiao2026unihand2rob,fan2026ego2dex}. We learn a shared representation of the visual effects of actions from video.
This lets us use one frozen encoder to supervise motion across hands while
preserving each hand's control interface. We evaluate this approach on seven
simulated hand models~\citep{jiang2026dexjoco} and physical robotic hands.

\section{Conclusion and Future Work}
\label{sec:conclusion}

We have presented \lam{}, a family of latent action foundation models that learn a unified action space from egocentric human videos, robot demonstrations and simulated interactions, without relying on any action labels. Although the models receive no command supervision during pretraining, the representations they learn still retain information about robot commands, which can be recovered through simple probes. Our scaling experiments further show that, in the early stage of pretraining, larger models consistently achieve better results in both action regression and action classification. As training continues for longer, the performance gap between models becomes narrower, and the best results on these two metrics are achieved by models of different sizes. On the robot, however, the gap in average success rates between the largest and smallest models widens in favor of the largest. In addition, a single frozen encoder is able to provide motion supervision for both world modeling and robot control. The latent actions it produces make it possible to transfer motion across different scenes, improve the quality of command-conditioned video prediction, and increase the average success rate of policies both in simulation and on physical robots, while also showing encouraging initial results in dexterous manipulation. Moreover, since all videos are annotated offline, the policies do not require any additional encoder at deployment.

While our findings suggest that latent action models can benefit from scaling, there are still cases in which similar motions correspond to different task objectives, and these are difficult to distinguish from visual observations alone. Incorporating language into the model could help to resolve this kind of ambiguity, and could further turn the gains obtained from scaling into better generalization across different tasks. Another promising direction for future work is to develop agent harnesses that are tailored to latent action foundation models, so that agents are able to use latent actions for planning their behavior, monitoring how a task is being executed, and adapting what they do according to the feedback they receive.

\clearpage

\section{Author Contributions}
\label{sec:contributions}

\begingroup
\raggedright
\setlength{\parindent}{0pt}
\setlength{\parskip}{0pt}

\subsection*{Core Author}

Zuojin~Tang$^{1,2,\dagger}$, Yunchuan~Peng$^{1,3,\ast}$, Jingzhou~You$^{1,4,\ast}$, Zeyu~Guo$^{1,4,\ast}$, Yechi~Liu$^{5,\ast}$, Renwen~Cui$^{5,\ast}$, Xinyuan~Chang$^{1,\ddagger}$, Zhiheng~Ma$^{1,6,\ddagger}$, Gang~Pan$^{2,\ddagger}$\par

\subsection*{Author}

Siyi~Lang$^{1,7}$, Feifan~Luo$^{2}$, Haisen~He$^{1,8}$, Tiancai~Jiao$^{1}$, Yifan~Bai$^{1}$, Xizhou~Bu$^{9}$, Bin~Liu$^{10}$, De~Ma$^{2}$, Zhengqin~Lai$^{1,11}$, Xinpan~Meng$^{1,5}$, Haoyun~Liu$^{1,12}$, Zihao~Liu$^{1,7}$, Songlin~Dong$^{6}$, De~Cheng$^{3}$, Zhijie~Kang$^{1}$, Hanqi~Zhang$^{1}$, Chunsen~Huang$^{1}$, Gangcheng~Zhang$^{1}$\par

\vspace{8pt}

{\small
$^{\dagger}$\,Project leader\qquad
$^{\ast}$\,Equal contribution\qquad
$^{\ddagger}$\,Corresponding authors\par}

\subsection*{Affiliations}

{\small
\setlength{\baselineskip}{15pt}
\newcommand{\OLaffil}[2]{\mbox{$^{#1}$\,#2}}

\OLaffil{1}{Primotion}\quad \OLaffil{2}{Zhejiang University}\quad \OLaffil{3}{Xidian University}\quad \OLaffil{4}{Xi'an Jiaotong University}\quad \OLaffil{5}{Institute of Automation, Chinese Academy of Sciences}\quad \OLaffil{6}{Shenzhen University of Advanced Technology}\quad \OLaffil{7}{Northwestern Polytechnical University}\quad \OLaffil{8}{Southern University of Science and Technology}\quad \OLaffil{9}{Fudan University}\quad \OLaffil{10}{Zhongguancun Academy}\quad \OLaffil{11}{Harbin Institute of Technology}\quad \OLaffil{12}{Nanjing University}\par}

\endgroup

\clearpage
\phantomsection
\addcontentsline{toc}{section}{\refname}
\begingroup
\setlength{\bibsep}{6pt plus 1pt minus 1pt}
\renewcommand{\bibfont}{\fontsize{10pt}{12.7pt}\selectfont\raggedright}
\urlstyle{same}
\let\reporturl\url
\renewcommand{\url}[1]{\mbox{\reporturl{#1}}}
\bibliographystyle{colm2024_conference}
\bibliography{v3/references}
\endgroup

\clearpage
\appendix
\addtocontents{toc}{\protect\setcounter{tocdepth}{1}}
\section{Hyperparameters and Training Configuration}
\label{app:hyperparameters}
\subsection{OpenLAM pretraining and probes on frozen features}

Parameter totals cover the encoder, posterior heads, projections, and reconstruction decoder. Table~\ref{tab:model-family} lists the depth of each stack. The backbone comparison shares one label size, whereas the width and quantization studies in Section~\ref{scale-section} vary the bottleneck separately.

\begin{table}[!htbp]
\centering
\small
\setlength{\tabcolsep}{4pt}
\renewcommand{\arraystretch}{1.18}
\caption{\textbf{Backbone configurations.} Each attention head has dimension 64. Feedforward layers have width $4w$.}
\label{tab:model-family}
\begin{tabular*}{\linewidth}{@{\extracolsep{\fill}\hspace{5pt}}cccccc@{\hspace{5pt}}}
\toprule
Model & Parameters & Width $w$ & Heads & Depth per stack & Slots \(\times\) width \\
\midrule
1B & 1,001,425,912 & 1,792 & 28 & 11 & $7\times1024$ \\
3B & 2,931,761,912 & 3,072 & 48 & 11 & $7\times1024$ \\
7B & 7,179,354,872 & 4,608 & 72 & 12 & $7\times1024$ \\
14B & 13,997,677,688 & 5,760 & 90 & 15 & $7\times1024$ \\
\bottomrule
\end{tabular*}
\end{table}

\begin{table}[!htbp]
\centering
\small
\setlength{\tabcolsep}{4pt}
\renewcommand{\arraystretch}{1.18}
\caption{\textbf{Shared pretraining recipe.} The learning rate increases linearly over the first 125 updates. Update numbers are cumulative across restarts.}
\label{tab:implementation-settings}
\begin{tabularx}{\linewidth}{@{}cXcX@{}}
\toprule
Setting & Value & Setting & Value \\
\midrule
Image size (px) & $224\times224$ & Patch size (px) & $14\times14$ \\
Target interval & 0.4 s & RGB range & $[0,1]$ \\
Optimizer & AdamW & Weight decay & $10^{-4}$ \\
Peak rate & $10^{-5}$ & Last peak update & 2,000 \\
Rate after peak & $5\times10^{-6}$ & Gradient norm cap & 1.0 \\
KL weight $\beta$ & $2\times10^{-4}$ & Log variance & $[-8,8]$ \\
Shuffle seed & 20261007 & Checkpoint period & 1,000 updates \\
Model precision & BF16 & Loss precision & FP32 \\
\bottomrule
\end{tabularx}
\end{table}

\begin{table}[!htbp]
\centering
\small
\setlength{\tabcolsep}{2pt}
\renewcommand{\arraystretch}{1.19}
\caption{\textbf{Training and probe budgets.} For pretraining, FSDP shards each model across B200 GPUs, and we clip gradients after accumulation. The batch counts image pairs for pretraining and examples for probes.}
\label{tab:lam-gpu-layout}
\begin{tabular*}{\linewidth}{@{\extracolsep{\fill}\hspace{3pt}}ccccccc@{\hspace{3pt}}}
\toprule
Model or probe & Schedule & GPUs & Per GPU & Accum. & Total batch & Rate \\
\midrule
14B & Updates 1--2,000 & 48 & 5 & 6 & 1,440 & Warmup and peak \\
14B & Updates 2,001--50,000 & 48 & 30 & 1 & 1,440 & $5\times10^{-6}$ \\
7B, 3B, 1B & Updates 1--50,000 & 48 & 30 & 1 & 1,440 & Full schedule \\
\midrule
Regression & 20 epochs & 8 & 256 & 1 & 2,048
& $10^{-4}$ peak \\
Classification & 20 epochs & 8 & 256 & 1 & 2,048
& Five settings \\
\bottomrule
\end{tabular*}
\end{table}

\topic{Quantization control.}
The continuous and vector-quantized (VQ) 3B models share the same learning rate schedule through update 5,000, and the VQ model uses a 256-entry codebook. From update 5,001 to 10,000, we resume the VQ model at $2.5\times10^{-6}$ while the continuous model stays at $5\times10^{-6}$. As a result, the 10k comparison varies both the bottleneck and the learning rate.

\topic{Probe training and selection.}
Probes use AdamW and all slots in order. For normalized absolute actions, the MLP uses Huber loss ($\delta=1$), $10^{-4}$ weight decay and a constant rate after 10\% warmup. We report the lowest validation MSE in 20 epochs (seen splits where applicable).

Five parallel classification probes use cosine decay and cross-entropy with $0.1$ label smoothing. The (peak learning rate, weight decay) pairs are $(0.005,0.01)$, $(0.003,0.1)$, $(0.001,0.4)$, $(0.0003,0.8)$ and $(0.0001,0.01)$. We report the best validation Top-1 per dataset at epoch 20. We score only full batches of 2,048, covering 194,560 of 195,690 indexed Human examples and 159,744 of 161,527 Robot examples.

\subsection{Action prediction at 10k and 50k updates}
\label{app:scaling-tables}

We use the same probing protocol for all four frozen encoders.
Each produces seven slots of width 1,024. Action MSE is computed on normalized actions.
We use the \emph{seen} validation splits for RoboCOIN and AgiBot-Beta (AgiBot).
We weight tasks equally within each metric and compute all means and
differences before rounding.

\begin{table}[!htbp]
\centering
\footnotesize
\setlength{\tabcolsep}{1.6pt}
\renewcommand{\arraystretch}{1.22}
\caption{\textbf{OpenLAM at 10k updates.} Each model has processed 14.4 million frame pairs. Bold marks the best score in each column.}
\label{scale-family}
\label{tab:lary-results}
\begin{tabular*}{\linewidth}{@{\extracolsep{\fill}\hspace{2pt}}cccccccccc@{\hspace{2pt}}}
\toprule
\multicolumn{2}{c}{\textbf{OpenLAM}} & \multicolumn{5}{c}{Action MSE $\downarrow$} & \multicolumn{3}{c}{Top-1 (\%) $\uparrow$} \\
\cmidrule(lr){1-2}\cmidrule(lr){3-7}\cmidrule(lr){8-10}
Step & Size & CALVIN & VLABench & RoboCOIN & AgiBot & Mean & Human & Robot & Mean \\
\midrule
\multirow{4}{*}{10k} & 1B & 0.3826 & 0.1180 & 0.4671 & 0.6187 & 0.3966 & 57.86 & 59.01 & 58.44 \\
    & 3B & 0.3394 & 0.1087 & 0.4294 & 0.5395 & 0.3543 & 62.27 & 63.63 & 62.95 \\
    & 7B & 0.3180 & 0.0989 & 0.4150 & 0.5126 & 0.3361 & 63.17 & 63.86 & 63.51 \\
    & 14B & \textbf{0.3096} & \textbf{0.0904} & \textbf{0.4097} & \textbf{0.4795} & \textbf{0.3223} & \textbf{64.25} & \textbf{64.76} & \textbf{64.50} \\
\bottomrule
\end{tabular*}
\end{table}

\begin{table}[!htbp]
\centering
\footnotesize
\setlength{\tabcolsep}{1.6pt}
\renewcommand{\arraystretch}{1.22}
\caption{\textbf{OpenLAM at 50k updates.} Each model has processed 72 million frame pairs. Bold marks the best score in each column.}
\label{tab:lary-results-50k}
\begin{tabular*}{\linewidth}{@{\extracolsep{\fill}\hspace{2pt}}cccccccccc@{\hspace{2pt}}}
\toprule
\multicolumn{2}{c}{\textbf{OpenLAM}} & \multicolumn{5}{c}{Action MSE $\downarrow$} & \multicolumn{3}{c}{Top-1 (\%) $\uparrow$} \\
\cmidrule(lr){1-2}\cmidrule(lr){3-7}\cmidrule(lr){8-10}
Step & Size & CALVIN & VLABench & RoboCOIN & AgiBot & Mean & Human & Robot & Mean \\
\midrule
\multirow{4}{*}{50k} & 1B & 0.2824 & 0.0911 & 0.4560 & 0.5198 & 0.3374 & 66.12 & 65.41 & 65.77 \\
    & 3B & 0.2548 & \textbf{0.0816} & \textbf{0.4424} & \textbf{0.4737} & \textbf{0.3131} & 66.71 & 66.10 & 66.40 \\
    & 7B & 0.2456 & 0.0830 & 0.4624 & 0.4858 & 0.3192 & 66.98 & \textbf{66.34} & \textbf{66.66} \\
    & 14B & \textbf{0.2367} & 0.0833 & 0.4579 & 0.4965 & 0.3186 & \textbf{67.34} & 65.86 & 66.60 \\
\bottomrule
\end{tabular*}
\end{table}
\FloatBarrier

\subsection{Data sampling}
\label{app:lam-sampling}

\topic{Model scaling.}
We shuffle the full pool of frame pairs with a fixed seed and draw 1,440 pairs per update without replacement. For each source, the cumulative share of pairs changes by less than 0.01 percentage points between 10k and 50k updates.

\subsection{World model configuration}
\label{app:wan}

Both variants start from Wan2.2-TI2V-5B and use the frozen OpenLAM 14B encoder at update 50,000. Sampling proceeds in three stages: we draw a source, then a recording within that source, and then a contiguous window. Each run consumes 96,000 windows, sampled with replacement.

\begin{table}[!htbp]
\centering
\small
\setlength{\tabcolsep}{4pt}
\renewcommand{\arraystretch}{1.18}
\caption{\textbf{World model data.} Counts come from the seven-source training catalog. Sampling probabilities are set per window. A held-out row can supply several evaluation clips.}
\label{wm-settings}
\begin{tabular*}{\linewidth}{@{\extracolsep{\fill}\hspace{5pt}}cccc@{\hspace{5pt}}}
\toprule
Source & Training rows & Held-out rows & Sampling probability \\
\midrule
OXE & 4,618 & 240 & 24\% \\
RT-1 & 67,918 & 16,930 & 16\% \\
nuScenes & 686 & 164 & 12\% \\
Sekai & 1,920 & 630 & 12\% \\
MiraData & 10,381 & 2,627 & 12\% \\
Gameplay & 906 & 218 & 12\% \\
Navigation & 2,554 & 1,538 & 12\% \\
\midrule
\textbf{Total} & \textbf{88,983} & \textbf{22,347} & \textbf{100\%} \\
\bottomrule
\end{tabular*}
\end{table}

\begin{table}[!htbp]
\centering
\small
\setlength{\tabcolsep}{4pt}
\renewcommand{\arraystretch}{1.18}
\caption{\textbf{Wan optimization and inference.} Both models update the entire DiT, action projection, command encoders and motion head. The two variants differ only in the routing of video actions.}
\label{tab:interface-parameters}
\begin{tabularx}{\linewidth}{@{}cXcX@{}}
\toprule
Setting & Value & Setting & Value \\
\midrule
Window length & 17 frames & Video size (px) & $256\times256$ \\
Teacher size (px) & $224\times224$ & Latent positions & $1+4$ \\
Actions per group & 4 & Context tokens & 28 \\
Optimizer & AdamW & Adam moments & 0.9, 0.99 \\
Initial rate & $10^{-5}$ & Schedule & Cosine \\
Weight decay & 0.01 & Gradient norm cap & 1.0 \\
Training updates & 3,000 & Save period & 500 updates \\
GPUs & 16 & Batch per GPU & 2 \\
Global batch & 32 & Training seed & 42 \\
Native probability & 0.20 & Condition dropout & 0.10 \\
Motion weight $\lambda$ & 0.05 & Cosine weight $\gamma$ & 0.10 \\
Euler steps & 50 & Guidance $w$ & 3 \\
Sampling seed & 42 & Scored frames & 16 \\
\bottomrule
\end{tabularx}
\end{table}

\topic{Conditioning.} On RT-1 and nuScenes, the command encoder maps a control signal or a relative pose into seven slots. The native input probability applies only to samples that have a command. Dropout is applied independently to the selected input. The masked variant additionally zeros every non-native input. Both variants use the same unmasked teacher target for the motion head.

\topic{VBench.} On RT-1 and nuScenes, we score all 17 frames, including the conditioning image, with VBench 0.1.5 in \texttt{custom\_input} mode and \texttt{longer} preprocessing for imaging quality. The matched native-command runs use 50 denoising steps, guidance 3, and seed 42.

\topic{Motion head.} Four learned queries attend to each pair of adjacent DiT time positions, and a linear map decodes each query into one transition with seven slots. The head uses 256 hidden coordinates and four attention heads. It is used only during training.

\subsection{WAM configuration in simulation (OpenWAM)}

Each policy is initialized from OpenWAM Foundation. A frozen OpenLAM-14B teacher at 50k updates labels consecutive frame pairs independently for each camera. Each view has its own input and output projections into the shared 4,096-dimensional latent action (LA) stream. The OpenWAM video and action losses keep unit weights. For each example, the LA velocity loss is averaged over valid transition--view pairs and weighted by $0.1$.

We train with AdamW, $(\beta_1,\beta_2)=(0.9,0.95)$, weight decay $0.01$, and gradient norm clipping at $1.0$. The learning rate warms up linearly to $10^{-4}$ over the first 5\% of updates and then follows a cosine decay to $10^{-6}$. All runs use BF16 mixed precision.

\begin{table}[!htbp]
\small
\setlength{\tabcolsep}{3pt}
\renewcommand{\arraystretch}{1.10}
\caption{\textbf{OpenWAM fine-tuning settings.}
LIBERO, LIBERO-OOD, LIBERO-PRO and LIBERO-Plus share a single LIBERO training run.
The prediction horizon counts robot actions per training window.}
\label{tab:policy-run-settings}
\begin{tabular*}{\linewidth}{@{\extracolsep{\fill}}lccc@{}}
\toprule
Setting & LIBERO & RoboTwin & VLABench \\
\midrule
GPUs(\textit{H20}) & 16 & 32 & 4 \\
Batch per GPU & 16 & 8 & 49 \\
Global batch & 256 & 256 & 196 \\
Peak learning rate & $10^{-4}$ & $10^{-4}$ & $10^{-4}$ \\
Warmup updates & 535 & 534 & 300 \\
Optimizer updates & 10,690 & 10,675 & 6,000 \\
\midrule
Action prediction horizon & 32 & 32 & 32 \\
Camera views & 2 & 3 & 3 \\
LA tokens per window & 64 & 96 & 96 \\
LA loss weight & 0.1 & 0.1 & 0.1 \\
\bottomrule
\end{tabular*}
\end{table}

\subsection{VLA configuration on real robots (\texorpdfstring{\piFive{}}{pi 0.5})}

A frozen 14B teacher at step 50{,}000 provides targets offline, and each camera has a $7{,}168\!\to\!2{,}048$ target projection. We use the \href{https://github.com/primotion-ai/OpenLAM/blob/main/docs/REAL_ROBOT.md\#L146}{training settings for each policy} and evaluate both policies after 3{,}000 fine-tuning updates on YAM and 6{,}000 on Piper.

\begin{table}[!htbp]
\centering
\small
\setlength{\tabcolsep}{3pt}
\renewcommand{\arraystretch}{1.07}
\caption{\textbf{Physical \piFive{} settings.} Training settings refer to the selected OpenLAM configuration.}
\label{tab:deployment-settings}
\begin{tabular*}{\linewidth}{@{\extracolsep{\fill}\hspace{5pt}}ccc@{\hspace{5pt}}}
\toprule
Setting & YAM & Piper \\
\midrule
Evaluation checkpoint (updates) & 3,000 & 6,000 \\
Global batch & 128 & 128 \\
Peak learning rate & $2\times10^{-5}$ & $2\times10^{-5}$ \\
Warmup steps & 500 & 500 \\
EMA decay & 0.99 & 0.99 \\
LA weight & 0.1 & 0.1 \\
Camera views & 3 & 3 \\
Predicted commands & 50 & 50 \\
Gripper target & $[0,1]$ & $[0,0.1]$ m \\
\bottomrule
\end{tabular*}
\end{table}

\subsection{Dexterous hand configuration}

Both OpenWAM policies predict 32 actions per window. The video stream samples every fourth control step, and the frozen OpenLAM-14B teacher at step 50,000 labels adjacent frames independently for each camera. The auxiliary loss applies only to valid transition--view pairs. In DexJoCo-X, the simulator executes the first eight actions before replanning.

\begin{table}[!htbp]
\small
\setlength{\tabcolsep}{3pt}
\renewcommand{\arraystretch}{1.06}
\caption{\textbf{Dexterous hand settings.}
Training updates count optimizer steps.
The Wuji denoising count comes from the exported
policy configuration.}
\label{tab:dex-settings}
\begin{tabular*}{\linewidth}{@{\extracolsep{\fill}}lcc@{}}
\toprule
Setting & DexJoCo-X simulation & Wuji hardware \\
\midrule
Policy & OpenWAM & OpenWAM \\
Global batch & 512 & 128 \\
Optimizer updates & 10,000 & 5,000 \\
LA loss weight & 0.1 & 0.1 \\
Camera slots & 3 & 3 \\
\midrule
Prediction steps & 32 & 32 \\
Execution steps per replan & 8 & 32 \\
Denoising steps & 10 & 20 \\
\bottomrule
\end{tabular*}
\end{table}
\section{Evaluation Protocols}
\label{app:protocols}

\subsection{Prediction and transfer}

\topic{Native-command prediction.}
The native-command evaluation uses 40 RT-1 recordings
and 40 nuScenes recordings.
The full and masked models are evaluated on the same
source windows and reference videos, producing 80
predictions per model and 160 predictions in total.
The first image conditions generation and is excluded
from scoring.
For each clip, we average frame-level PSNR, SSIM and
VGG-based LPIPS over frames 1--16.
Each clip then contributes equally to the dataset mean.
The prediction-horizon analysis reuses these predictions
and evaluates frames 1--4 and 13--16 separately.

\topic{Cross-scene action transfer.}
The transfer evaluation pairs a reference action
sequence with a different starting image.
Of the 16 transfer directions, four stay within a
single domain and twelve cross a domain or dataset
boundary.
The full model generates 110 transfers per direction,
yielding 1,760 source-conditioned videos in total
(Table~\ref{tab:transfer-coverage}).

\topic{Matched controls.}
The matched subset consists of the first ten pairs
in each direction, yielding 160 matched pairs.
For each pair, both the full and masked models
generate an additional rollout with zero latent
action inputs, producing 320 zero-input videos.
The sensitivity analysis compares the full model's
source-conditioned and zero-input predictions while
holding the model weights, target image and sampling
noise fixed.

\topic{Evaluation coverage.}
In total, the two seven-source models generate
2,240 videos, comprising 160 native-command predictions,
1,760 source-conditioned transfers and 320 zero-input
rollouts.
The full model accounts for 2,000 videos and the
masked model for 240.
\begin{table}[!htbp]
\centering
\small
\setlength{\tabcolsep}{4pt}
\renewcommand{\arraystretch}{1.18}
\caption{\textbf{Transfer coverage.} A double arrow counts both directions. Each matched pair has three outputs, one with reference actions and two zero-input controls.}
\label{tab:transfer-coverage}
\begin{tabular*}{\linewidth}{@{\extracolsep{\fill}\hspace{5pt}}cccc@{\hspace{5pt}}}
\toprule
Source and target & Directions & Pairs & Matched pairs \\
\midrule
Within nuScenes, RT-1, Sekai or gameplay & 4 & 440 & 40 \\
OXE $\leftrightarrow$ RT-1 & 2 & 220 & 20 \\
Jaco Play $\leftrightarrow$ RoboTurk & 2 & 220 & 20 \\
Go Stanford $\leftrightarrow$ RECON & 2 & 220 & 20 \\
SCAND $\leftrightarrow$ RECON & 2 & 220 & 20 \\
Gameplay $\leftrightarrow$ Sekai & 2 & 220 & 20 \\
Gameplay $\leftrightarrow$ navigation & 2 & 220 & 20 \\
\midrule
\textbf{Total} & 16 & 1,760 & 160 \\
\bottomrule
\end{tabular*}
\end{table}

\subsection{Closed-loop control}
Each policy is evaluated using only the task instruction and the observations available at execution time. During fine-tuning, the 14B OpenLAM checkpoint at 50{,}000 updates provides latent action targets. At inference, the policy predicts latent actions jointly with video and controls, without access to the teacher or to future observations. Each planning cycle uses 10 denoising steps to predict 32 actions. The policy executes the prefix specified in Table~\ref{tab:sim-protocols} before replanning from the latest observation. Success is determined by each simulator's native criterion, and we report success rates as percentages.

\begin{table}[!htbp]
\centering
\small
\setlength{\tabcolsep}{3pt}
\renewcommand{\arraystretch}{1.12}
\caption{\textbf{Simulation evaluation settings.}
BS and Step identify the OpenWAM + OpenLAM checkpoint by global
fine-tuning batch size and optimizer update.
\emph{Episodes} gives the scheduled trial count per policy and run.
\emph{Execute} gives the number of actions per planning cycle.}
\label{tab:sim-protocols}
\begin{tabular*}{\linewidth}{@{\extracolsep{\fill}}lrrrr@{}}
\toprule
Benchmark & BS & Step & Episodes & Execute \\
\midrule
LIBERO            & 256 & 10,690 &  2,000 & 10  \\
LIBERO-Plus       & 256 & 10,690 & 10,030 & 10  \\
LIBERO-Pro        & 256 & 10,690 &    800 & 10  \\
Modified LIBERO-OOD & 256 & 10,690 & 4,500 & 10  \\
\midrule
RoboTwin 2.0      & 256 & 10,675 & 10,000 & 32  \\
Interactive VLABench & 196 & 6,000 & 2,460 & 32  \\
DexJoCo-X         & 512 & 10,000 &    840 &  8 \\
\bottomrule
\end{tabular*}
\end{table}

\subsubsection{LIBERO and its variants}
\label{app:libero-protocols}

We use the same LIBERO checkpoint for all four evaluations, with no further fine-tuning. Standard LIBERO, LIBERO-Pro, and Modified LIBERO-OOD follow the
\href{https://github.com/roboterax/video-prediction-policy-2/blob/a103a1e1784d3e45014549a82238894d3ed85959/docs/libero.md}{VPP2 evaluation protocols}.
We retain OpenWAM's two camera views, action normalization, and end-effector control interface. The step limits below exclude the initial no-op actions that let the simulation settle.

\paragraph{Standard LIBERO.}
Spatial, Object, Goal, and Long (LIBERO-10) each contain 10 tasks.
For each task, we evaluate the 50 official initial states in order
(indices 0--49), yielding 2{,}000 episodes per run.
After 30 no-op actions,
we allow up to 400 control steps for Spatial, Object and Goal and
700 for Long. We average the four suite success rates equally.

\paragraph{LIBERO-Plus.}
We run one trial for each of the 10{,}030 task variants, which span seven perturbations: camera viewpoint, initial robot state, language instruction, lighting, background texture, sensor noise, and object layout. We use 30 no-op actions and allow 600 control steps for the first three suites and 700 for Long. We report each perturbation separately. The overall success rate is the fraction of successful trials across all variants, so each perturbation is weighted by its number of trials.

\paragraph{LIBERO-Pro.}
We evaluate position swaps (Position) and instruction changes (Task) on all 40 tasks. Each variant uses initial-state indices 1--10 per task, giving 400 trials per variant. After 15 no-op actions, the step limits are 220, 280, 300, and 520 for Spatial, Object, Goal, and Long, respectively. Position and Task receive equal weight in the average.

\paragraph{Modified LIBERO-OOD.}
We evaluate 10 tasks per suite in Spatial, Object, and Goal.
For each task, we run three sets of 50 random resets following the VPP2 protocol, so both policies start from the same 4{,}500 initial states. After 10 no-op actions, the control limits are
330 steps for Spatial, 420 for Object, and 450 for Goal.
We report the unweighted mean of the three suite success rates.

\subsubsection{RoboTwin, VLABench and DexJoCo-X}
\label{app:other-sim-protocols}

\paragraph{RoboTwin 2.0.}
Under Clean2Random, we fine-tune on clean demonstrations only.
We evaluate the same 50 tasks in Clean and Randomized environments,
with 100 episodes per task and condition. Randomization varies
backgrounds, lighting, clutter, and table height. Each policy uses the head and two wrist cameras, unseen instructions, and the native task time limits. We average the 50 task success rates within each condition and give Clean and Randomized equal weight.

\paragraph{Interactive VLABench.}
We evaluate tracks 1, 2, 3, 4, and 6, which cover in-distribution tasks, new object categories, common sense, semantic instructions, and unseen textures. Each track contains 10 tasks, and each task has 50 configurations, except flower insertion in the new-category track, which has 10. We use camera indices $(2,3,0)$, in that order. For each task, we compute the success rate over valid episodes, then average the 10 task scores within each track. The five tracks contribute equally to the overall score.

\paragraph{DexJoCo-X.}
We evaluate six tasks across seven hand morphologies, with 20 trials per task and hand, giving 140 trials per task. The six tasks receive equal weight. The control limits for Microwave, Photo, Unlock, Hammer, Bucket, and Hanoi are 1{,}100, 1{,}000, 1{,}200, 1{,}000, 1{,}200, and 2{,}000 steps, respectively.
All six ablations use the same scenes and initial states.
Our main configuration uses a latent action branch of width 4{,}096, modality-causal attention, and a loss weight of 0.1.

\subsubsection{Baseline comparisons and reporting}
\label{app:sim-comparisons}

We use published OpenWAM-$\alpha$ scores for standard LIBERO,
LIBERO-Plus, RoboTwin 2.0, and Interactive VLABench.
For LIBERO-Pro and Modified LIBERO-OOD, we evaluate the released
OpenWAM LIBERO checkpoint locally on the same initial states as
OpenWAM + OpenLAM.

\subsection{Physical robot trials}
\label{app:yam-execution}

\topic{Evaluation protocol.} Each trial has a single binary outcome. We allow 1{,}000 seconds per Piper trial, including replanning and retries. We count timeouts as failures and record equipment faults separately. On YAM, success requires the tube to remain in the rack after release, both plug pins to seat after the handoff, or the box to close with the item inside and the flaps folded. For pen capping, the robot must fit the cap onto the pen and release the capped pen into the upright holder. On Piper, the robot must match all three ducks to their bases or build a stable three-block stack, depending on the task. On Wuji, we check that the tube is back in the rack, the plug stays seated, the mug hangs by its handle, or the drink stays in the bag after release.

\topic{Policy comparisons.} For each task, we train both policies on the same demonstrations and evaluate them after the same number of updates (Tables~\ref{tab:deployment-settings} and~\ref{tab:dex-settings}). We evaluate \piFive{} with and without OpenLAM after 3{,}000 updates on YAM and 6{,}000 on Piper. On Wuji, both OpenWAM policies start from the same weights and train for 5{,}000 updates.
Figures~\ref{real-task-sequences} and~\ref{real-wuji-sequences} illustrate the key stages of the manipulation tasks evaluated on the three robotic platforms.

\section{Inference latency with OpenLAM}
\label{sec:openlam-inference-latency}

Joint denoising accounts for nearly all of the inference overhead
of OpenLAM in both architectures. On a single NVIDIA H20, adding
OpenLAM to OpenWAM increases mean latency per action chunk by
$34.49\%$ on LIBERO and $30.83\%$ on DexJoCo-X. For $\pi_{0.5}$ on
YAM, mean latency rises from $68.95$ to $80.83$\,ms ($+17.23\%$)
(Table~\ref{tab:openlam-inference-latency}).

\begin{table*}[!htbp]
\centering
\small
\setlength{\tabcolsep}{3pt}
\renewcommand{\arraystretch}{1.18}
\caption{\textbf{Inference latency on H20.}
Each $\Delta$ denotes the increase over the corresponding
baseline. We time the full model call directly and profile
the ten denoising steps separately.}
\label{tab:openlam-inference-latency}
\smallskip

\begin{tabular*}{0.8\linewidth}
{@{\extracolsep{\fill}}lcccc@{}}
\toprule
Setting & Baseline (ms) & + OpenLAM (ms)
& $\Delta$ (ms) & $\Delta$ (\%) \\
\midrule

\multicolumn{5}{@{}l@{}}
{\emph{WAM, OpenWAM, 32 actions per chunk}} \\
\addlinespace[2pt]

LIBERO
& 683.51 & 919.23 & 235.72 & 34.49 \\
DexJoCo-X
& 907.34 & 1{,}187.08 & 279.74 & 30.83 \\

\midrule

\multicolumn{5}{@{}l@{}}
{\emph{VLA, $\pi_{0.5}$, 50 actions per chunk}} \\
\addlinespace[2pt]

YAM pen task
& 68.95 & 80.83 & 11.88 & 17.23 \\

\bottomrule
\end{tabular*}
\end{table*}

\paragraph{Timing protocol.}
We use BF16, a batch size of one, and ten denoising steps.
After warm-up, we time each model call with inputs already on the GPU
and synchronize when the full action chunk is ready.
We exclude external preprocessing, input and output transfers,
action decoding, and robot execution. We replay the same observations
for each pair of models, with six calls per observation per model. For OpenWAM, we replay one initial observation per LIBERO task
(40 tasks, 240 calls per model) and per DexJoCo-X task--hand pair
(42 pairs, 252 calls per model).  For $\pi_{0.5}$, we replay
20 observations of YAM capping a pen and placing it in a holder
(120 calls per model). 

\paragraph{Denoising overhead.}
For OpenWAM, the increase in denoising time accounts for over
$99\%$ of the additional latency on both benchmarks. The mean time
spent in each visual or language encoder changes by less than $0.2$\,ms.
On YAM, denoising time rises from $21.74$ to $33.60$\,ms.
It accounts for $98.0\%$ of the summed stage increases on YAM.

\section{Video quality across fine-tuning checkpoints}
\label{app:wm-vbench}

A separate Wan run was trained on OXE, RT-1, nuScenes, Sekai and MiraData. We apply \href{https://github.com/Vchitect/VBench}{VBench} to all 17 frames, including the conditioning image. VBench scores are not available for the seven-source runs in Table~\ref{wm-latent-ablation}.

\begin{table}[!htbp]
\centering
\small
\setlength{\tabcolsep}{2pt}
\renewcommand{\arraystretch}{1.15}
\caption{\textbf{VBench on the five-source run.} Each dataset is evaluated on 40 fixed clips. Subject and background denote their consistency, and Dynamic is the fraction of clips that contain motion.}
\label{wm-vbench}
\begin{tabular*}{\linewidth}{@{\extracolsep{\fill}\hspace{3pt}}cccccccc@{\hspace{3pt}}}
\toprule
Dataset & Step & Imaging & Aesthetic & Subject & Background & Smoothness & Dynamic \\
\midrule
RT-1 & 500
& \textbf{0.7023} & 0.4642 & 0.9393
& 0.8985 & 0.9889 & \textbf{1.0000} \\
RT-1 & 1,000
& 0.6995 & 0.4692 & \textbf{0.9481}
& \textbf{0.9015} & 0.9890 & 0.8500 \\
RT-1 & 3,000
& \textbf{0.7023} & \textbf{0.4788} & 0.9414
& 0.8983 & \textbf{0.9894} & 0.9500 \\

\midrule
nuScenes & 500
& \textbf{0.5669} & \textbf{0.5102} & 0.9522
& 0.9482 & 0.9884 & \textbf{0.9500} \\
nuScenes & 1,000
& 0.5639 & 0.5089 & \textbf{0.9617}
& \textbf{0.9566} & \textbf{0.9906} & 0.8000 \\
nuScenes & 3,000
& 0.5658 & 0.5075 & 0.9572
& 0.9549 & 0.9890 & 0.8000 \\
\bottomrule
\end{tabular*}
\end{table}

On both RT-1 and nuScenes, subject and background consistency
peak at 1,000 steps, while the fraction of dynamic videos drops.
With further fine-tuning, RT-1 shows slight gains in aesthetic
quality and motion smoothness, and its fraction of dynamic videos
recovers from $0.85$ to $0.95$. On nuScenes, by contrast, motion
dynamics remain stable after 1,000 steps. These results suggest a
potential trade-off between temporal consistency and motion
diversity.

\section{Temporal Sampling Interval}
\label{app:temporal-sampling}
\begin{figure}[!htbp]
    \centering
    \includegraphics[width=\linewidth]{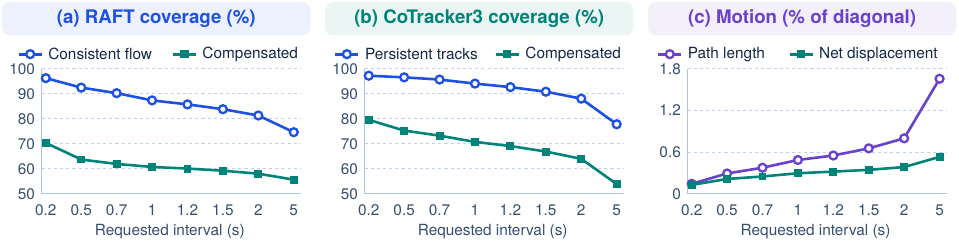}
    \caption{\textbf{Effect of temporal sampling intervals on motion estimation.}
    (a) Optical flow consistency and (b) point tracking coverage across 5,000 sampled anchors. (c) Trajectory length and endpoint displacement normalized by the image diagonal, measured on 2,694 anchors with reliable tracks across all intervals.}
    \label{fig:temporal-motion}
\end{figure}

The temporal interval between two frames determines how much motion a latent action must represent. We examine eight intervals ranging from 0.2 to 5\,s across seven pretraining sources using RAFT~\citep{teed2020raft} and CoTracker3~\citep{karaev2025cotracker3}. As shown in Figure~\ref{fig:temporal-motion}, increasing the interval from 0.5 to 5\,s reduces optical flow consistency from 92.5\% to 74.6\% and compensated tracking coverage from 75.3\% to 53.9\%. Over the same interval, trajectory length increases by $5.7\times$, while endpoint displacement increases by only $2.5\times$, indicating that two distant frames capture less of the intervening motion. These trends motivate our choice of a \textbf{fixed interval of 0.4\,s} for pretraining, which lies between the measured intervals of 0.2 and 0.5\,s. This corresponds to 4, 6, and 12 frames at 10, 15, and 30\,Hz, respectively, ensuring a consistent temporal scale across heterogeneous video sources.

\FloatBarrier
\clearpage
\end{document}